\documentclass{article}

\usepackage[main,final]{neurips_2026}

\usepackage[utf8]{inputenc}
\usepackage[T1]{fontenc}
\usepackage{microtype}
\usepackage{graphicx}
\usepackage{subcaption}
\usepackage{booktabs}
\usepackage{hyperref}
\usepackage{url}
\usepackage{nicefrac}
\usepackage{amsmath}
\usepackage{amssymb}
\usepackage{mathtools}
\usepackage{amsthm}
\usepackage{amsfonts,bm}
\usepackage[table]{xcolor}   
\usepackage{tcolorbox}
\usepackage{enumitem}
\usepackage{tikz}
\usepackage{multirow}
\usepackage[export]{adjustbox}
\usepackage{comment}
\usepackage[capitalize,noabbrev]{cleveref}
\usepackage[textsize=tiny]{todonotes}
\definecolor{citationblue}{RGB}{0,70,140}
\hypersetup{
    colorlinks=true,
    citecolor=citationblue,
    linkcolor=black,
    urlcolor=black
}
\usepackage{algorithm}
\usepackage{algorithmic}

\definecolor{neural_color}{RGB}{200, 30, 30}
\definecolor{behavior_color}{RGB}{30, 30, 200}
\definecolor{state_color}{RGB}{30, 100, 100}
\definecolor{shared_color}{RGB}{30, 200, 30}
\definecolor{backward_state_color}{RGB}{0, 0, 139} 

\newcommand{\cneural}[1]{\begingroup\color{neural_color}#1\endgroup}
\newcommand{\cbehavior}[1]{\begingroup\color{behavior_color}#1\endgroup}
\newcommand{\cstate}[1]{\textcolor{state_color}{#1}}

\newcommand{\bstate}[1]{\textcolor{backward_state_color}{#1}}

\newcommand{\vect}[1]{\bm{#1}}

\newcommand{\ve}{\vect{e}}
\newcommand{\veps}{\vect{\epsilon}}
\newcommand{\vv}{\vect{v}}
\newcommand{\vw}{\vect{w}}
\newcommand{\vx}{\vect{x}}
\newcommand{\vy}{\vect{y}}
\newcommand{\vz}{\vect{z}}

\newcommand{\veca}{\vect{a}}
\newcommand{\vecb}{\vect{b}}

\newcommand{\vmua}{\vect{\mu}_{a}}
\newcommand{\vmub}{\vect{\mu}_{b}}

\newcommand{\ek}{\ve{}_{k}}
\newcommand{\vt}[1]{\vv{}_{#1}}
\newcommand{\epst}[1]{\veps{}_{#1}}
\newcommand{\w}[1]{\vw{}_{#1}}
\newcommand{\x}[1]{\cstate{\vx{}_{#1}}}
\newcommand{\xs}[1]{\cstate{\vx{}^{s}_{#1}}}
\newcommand{\y}[1]{\cneural{\vy{}_{#1}}}
\newcommand{\z}[1]{\cbehavior{\vz{}_{#1}}}

\newcommand{\vb}[1]{\vv{}^{b}_{#1}}
\newcommand{\wb}[1]{\vw{}^{b}_{#1}}
\newcommand{\xb}[1]{\cstate{\vx{}^{b}_{#1}}}

\newcommand{\wh}[1]{\hat{\vw{}}_{#1}}
\newcommand{\xh}[1]{\cstate{\hat{\vx{}}_{#1}}}
\newcommand{\yh}[1]{\cneural{\hat{\vy{}}_{#1}}}
\newcommand{\zh}[1]{\cbehavior{\hat{\vz{}}_{#1}}}
\newcommand{\xhb}[1]{\bstate{\hat{\vx{}}_{#1}^b}}

\newcommand{\ytilde}[1]{\cneural{\tilde{\vy{}}_{#1}}}
\newcommand{\ztilde}[1]{\cbehavior{\tilde{\vz{}}_{#1}}}
\newcommand{\ztildehat}[1]{\cbehavior{\hat{\tilde{\vz{}}}_{#1}}}
\newcommand{\xtilde}[1]{\bstate{\tilde{\vx{}}_{#1}}}

\newcommand{\Ytilde}[1]{\cneural{\tilde{Y}_{#1}}}
\newcommand{\Ztilde}[1]{\cbehavior{\tilde{Z}_{#1}}}

\newcommand{\ztildetilde}[1]{\cbehavior{\overset{\approx}{\vz{}}}_{#1}}

\newcommand{\xk}{\x{k}}
\newcommand{\xksup}[1]{\cstate{\hat{\vx{}}_{k}^{(#1)}}}

\newcommand{\xknext}{\x{k+1}}
\newcommand{\xknextsup}[1]{\cstate{\hat{\vx{}}_{k+1}^{(#1)}}}

\newcommand{\wk}{\w{k}}
\newcommand{\wksup}[1]{\wk^{(#1)}}

\newcommand{\epsk}{\epst{k}}
\newcommand{\vk}{\vt{k}}

\newcommand{\wbk}{\wb{k}}
\newcommand{\vbk}{\vb{k}}
\newcommand{\epsbk}{\veps{}_k^b}

\newcommand{\yk}{\y{k}}
\newcommand{\zk}{\z{k}}

\newcommand{\abvec}{\begin{bmatrix}
    \veca{} \\ \vecb{}
\end{bmatrix}}
\newcommand{\muabvec}{\begin{bmatrix}
    \vmua{} \\ \vmub{}
\end{bmatrix}}

\newcommand{\xkfwd}{\cstate{\vx{}_{k}^{fwd}}}
\newcommand{\xkbwd}{\cstate{\vx{}_{k}^{bwd}}}
\newcommand{\xksmooth}{\cstate{\vx{}_{k}^{smooth}}}

\newcommand{\Pt}{\tilde{P}}
\newcommand{\Nt}{\tilde{N}}

\newcommand{\Pxerr}[1]{P_{#1}}
\newcommand{\Px}[1]{\Pt_{#1}}

\newcommand{\PxRev}[1]{\Nt_{#1}}

\newcommand{\CovXs}{\Sigma_{x}}
\newcommand{\CovY}{\Sigma_{y}}
\newcommand{\CovXsY}{G_{y}}
\newcommand{\CovE}{\Sigma_{e}}
\newcommand{\CovXsZ}{G_{z}}

\newcommand{\ySpan}[1]{\cneural{\mathcal{Y}_{#1}}}
\newcommand{\yTildeSpan}[1]{\cneural{\mathcal{\tilde{Y}}_{#1}}}

\newcommand{\E}[1]{\mathbb{E}\! \left\{#1\right\}}
\newcommand{\ELin}[1]{\mathbb{E}^{*}\! \left\{#1\right\}}

\newcommand{\Rsup}[1]{\mathbb{R}^{#1}}
\newcommand{\inR}[1]{\in \mathbb{R}^{#1}}

\newtcolorbox{revisionbadge}[1][New]{
  colback=yellow!12,
  colframe=yellow!12,
  boxrule=0pt,
  arc=0pt,
  left=0pt, right=0pt, top=0pt, bottom=0pt,
  boxsep=0pt,
  before upper={\colorbox{yellow!70}{\sffamily\tiny\bfseries #1}\;\,}
}

\theoremstyle{plain}
\newtheorem{theorem}{Theorem}
\newtheorem{lemma}{Lemma}

\theoremstyle{definition}

\theoremstyle{remark}

\newcommand{\sstar}{\textsuperscript{*}}

\title{Preferential dynamic modeling with forward-backward smoothing}

\author{%
  Omid G. Sani\textsuperscript{1,\dag} \quad
  Mohammad Hosseini\textsuperscript{1,\dag} \quad
  Trisha Jha\textsuperscript{1,\dag} \quad
  Maryam M. Shanechi\textsuperscript{1,2,3,*} \\
  \textsuperscript{1}Ming Hsieh Department of Electrical and Computer Engineering \\
  \textsuperscript{2}Thomas Lord Department of Computer Science \\
  \textsuperscript{3}Alfred E. Mann Department of Biomedical Engineering \\
  Viterbi School of Engineering, University of Southern California, Los Angeles, CA, USA 
}

\begin{document}

\maketitle
\begingroup
\renewcommand{\thefootnote}{\dag}
\footnotetext{These authors contributed equally (see Author Contributions).}
\renewcommand{\thefootnote}{*}
\footnotetext{Corresponding author: \texttt{shanechi@usc.edu}}
\endgroup
\setcounter{footnote}{0}
\begin{abstract}
Estimating a secondary signal (e.g., behavior) from neural activity is central to both causal online decoding and non-causal offline inference. These involve three distinct estimation problems (one-step-ahead prediction, filtering, and smoothing) that differ in which observations are available for the estimation of each time step. However, existing two-signal latent state-space models typically target only a subset; e.g., Preferential Subspace Identification (PSID) targets one-step-ahead prediction. Here, we analytically extend PSID beyond causal prediction to support optimal filtering and smoothing of the secondary signal.
We show that the presence of a secondary signal in PSID increases identifiability, allowing us to uniquely learn the quantities needed for the optimal Kalman update via reduced-rank regression, yielding our first contribution, \textit{PSID with filtering}. 
We next design a forward-backward construction for smoothing, yielding our second contribution, \textit{PSID with smoothing}. 
In simulations, we validate that both PSID with filtering and smoothing reach ideal performance. 
In non-human primate motor cortex data, PSID with smoothing consistently improves over PSID with filtering, which improves over one-step-ahead prediction with standard PSID. 
Finally, we show that the connection between PSID and its RNN-based nonlinear counterpart DPAD extends naturally to smoothing: applying our forward-backward formulation to DPAD yields \textit{DPAD with smoothing}, which achieves competitive performance with leading methods on the Neural Latents Benchmark (NLB) in behavior decoding, held-out neural prediction, and forecasting across three datasets. 
Overall, this work provides a family of methods for prediction, filtering, 
and smoothing in the two-signal setting, spanning causal online decoding to offline inference, with theoretical grounding in linear and empirical validation in nonlinear settings.

\end{abstract}

\section{Introduction}

Understanding the relationship between neural activity and behavior is a critical goal in neuroscience and neurotechnology. A key challenge is accurate estimation of a secondary signal, such as behavior, from neural activity over time. While system identification methods provide principled approaches to model the temporal dynamics of neural signals, estimating a secondary signal from neural observations presents unique challenges that depend on the temporal information available. Specifically, one-step-ahead prediction estimates the secondary signal at time $k$ given neural observations up to time $k-1$, filtering estimates it given observations up to the current time $k$, and smoothing estimates it given observations over an entire time window up to some future time $N$ (Appendix~\ref{app:estimation_definitions}). While these three estimation problems have well-established solutions for directly observable states, extending them to latent variable models with a secondary signal is nontrivial and has received limited attention.

There are fundamental differences between filtering and smoothing in two-signal system identification compared to one-signal scenarios. In the one-signal scenario, which is tackled by methods such as subspace identification (SID) \citep{vanoverscheeSubspaceIdentificationLinear1996}, filtered or smoothed predictions of the observed signal itself are not of interest, because the sample to be predicted is already observed, making the observation its own optimal estimate (under standard Gaussian state space model assumptions). When such smoothed predictions are of interest in the one-signal setting, e.g., in LFADS \citep{pandarinathInferringSingletrialNeural2018}, they often rely on inductive biases that aim to estimate an underlying latent process rather than the specific observed signal. In contrast, in two-signal settings where a secondary signal such as behavior or held-out neural activity must be estimated from primary neural observations (tackled by methods such as PSID \citep{saniModelingBehaviorallyRelevant2021}, DPAD \citep{saniDissociativePrioritizedModeling2024}, TNDM \citep{hurwitzTargetedNeuralDynamical2021a}, or Ctrl-TNDM \citep{kudryashovaBANDBehaviorAlignedNeural2025}), filtering and smoothing become interesting even at the level of predicting the exact realized secondary signal. However, none of these methods aims to address all three types of estimation problems in the two-signal setting.  

While PSID \citep{saniModelingBehaviorallyRelevant2021} and subsequently DPAD \citep{saniDissociativePrioritizedModeling2024} have aimed to achieve optimal causal prediction of the secondary signal (i.e., one-step-ahead prediction), neither aims to support optimal filtering (same-step prediction) or smoothing (all-time prediction). On the other hand, while TNDM \citep{hurwitzTargetedNeuralDynamical2021a} and Ctrl-TNDM (or BAND) \citep{kudryashovaBANDBehaviorAlignedNeural2025} address the smoothing problem, they are based on sequential autoencoders, which rely on observing the data for a trial to estimate the initial latent state for that trial, and thus do not, as formulated, support causal one-step-ahead prediction or same-step filtering within the samples of their observed trial data. Our work bridges this gap within the PSID--DPAD framework by: (i) analytically extending PSID to derive optimal filtering and smoothing estimators for the secondary signal, and (ii) demonstrating that the same forward-backward principle transfers to the nonlinear setting via an application to DPAD.

To enable filtering, we derive a Kalman-style update step yielding the optimal filtered estimate through a new gain parameter learned via reduced-rank regression. Building upon this filtering framework, we extend PSID to support smoothing via a forward-backward design in which the backward model captures the residual of the secondary signal not predicted by the forward model. To illustrate that the same principle applies beyond linear models, using a bidirectional RNN architecture, we apply the forward-backward design to DPAD, a nonlinear extension of PSID that uses numerical optimization and effectively recovers the PSID solution in the special case of linear models. We discuss how these extensions relate to existing methods in Section \ref{sec:related_work}.

We provide derivations for the extensions of PSID and empirically validate them through extensive simulations and in real data. In simulations, our extended PSID method reaches ideal filtering and smoothing performance, matching that of the true model parameters. We further evaluate extended PSID on real non-human primate motor cortical data \citep{odohertyNonhumanPrimateReaching2020}, where again filtering and smoothing yield substantial improvements in behavior decoding accuracy. Finally, we apply the forward-backward principle to DPAD and evaluate on the Neural Latents Benchmark (NLB), where it achieves competitive performance with leading nonlinear methods, illustrating that the principle transfers to the nonlinear deep learning setting (Section~\ref{sec:results_dpad_nlb}).

In summary, our contributions are: \textit{(i)} We prove that the two-signal setting increases the identifiability of the Kalman gain $K_f$, enabling learning of the readout $C_z K_f$ needed for optimal filtering of the secondary signal (Section~\ref{sec:psid_with_filtering}). \textit{(ii)} Building on this, we derive \textit{PSID with filtering}, with a formal optimality proof (Theorem~\ref{theorem:PSID_with_filtering}). \textit{(iii)} We develop \textit{PSID with smoothing}, a forward-backward construction proven to yield optimal smoothed estimates (Theorem~\ref{theorem:PSID_with_smoothing}, Section~\ref{sec:smoothing_with_psid}). \textit{(iv)} We show that the connection between PSID and DPAD has a natural 
parallel in our smoothing extensions of both methods: \textit{DPAD with smoothing} 
relates to \textit{PSID with smoothing} in the same way that DPAD relates to PSID, and applying the same forward-backward principle to DPAD achieves competitive benchmark performance (Section~\ref{subsec:smoothing_dpad}).

\section{Related work}
\label{sec:related_work}

Our work addresses the intersection of several methodological challenges, making it partially related to multiple prior methods: 
\textit{1)} PSID \citep{saniModelingBehaviorallyRelevant2021}: addresses prioritized learning for two-signal system identification but only targets one-step-ahead prediction; the same holds for PGLDM, which extends PSID to generalized linear processes \citep{oganesian2024neurips}. By extending PSID to include filtering and smoothing, we address this limitation.
\textit{2)} DPAD \citep{saniDissociativePrioritizedModeling2024}: extends PSID's dissociation and prioritization of shared dynamics to nonlinear modeling, but only targets prediction. We apply the forward-backward principle to DPAD to show that the PSID–DPAD connection extends naturally to the smoothing setting.
\textit{3)} IPSID and BRAID \citep{vahidi2024modeling,vahidi2025braid}: extensions of PSID and DPAD, respectively, that learn intrinsic behaviorally relevant dynamics in the presence of measured external inputs.
\textit{4)} SBIND \citep{hosseini2025dynamical}: extension of DPAD to learning behaviorally relevant spatiotemporal dynamics from neural imaging and behavioral data, targeting causal prediction.
\textit{5)} Linear NDM: traditional one-signal neural dynamic modeling (NDM) methods such as subspace identification \citep{vanoverscheeSubspaceIdentificationLinear1996}, which are a special case of PSID and a baseline for it in \citet{saniModelingBehaviorallyRelevant2021}.
\textit{6)} LFADS \citep{pandarinathInferringSingletrialNeural2018}: a one-signal non-causal method based on a sequential autoencoder that aims to infer single-trial latent neural state evolutions.
\textit{7)} AutoLFADS \citep{keshtkaranLargescaleNeuralNetwork2022a}: an extension of LFADS that uses population-based training \citep{jaderbergPopulationBasedTraining2017} for hyperparameter optimization, leading to better results.
\textit{8)} TNDM \citep{hurwitzTargetedNeuralDynamical2021a}: a two-signal extension of LFADS that dissociates behaviorally relevant dynamics into separate latent states.
\textit{9)} Ctrl-TNDM (or BAND) \citep{kudryashovaBANDBehaviorAlignedNeural2025}: a two-signal extension of TNDM that aligns behavior and neural dynamics via a prior over the behavior latent state. \textit{10)} DFINE \citep{abbaspourazad2024dfine}: jointly learns nonlinear manifold embeddings and linear latent dynamics and thus supports prediction, filtering, and smoothing, but does not dissociate and prioritize the dynamics relevant to a secondary signal in a dedicated first stage as done in PSID and DPAD.
Other related works study cross-population neural dynamics by separating shared from population-specific activity or characterizing interactions across regions \citep{jhaPrioritizedLearningCrosspopulation2025,jha2026prioritized,soroushmojdehi2025spire,asadi2025bace}.

\section{Methods}

\subsection{Model formulation for linear methods}
\label{sec:model_formulation}

We model the temporal dynamics of two time series $\yk{} \in \Rsup{n_y}$ and $\zk{} \inR{n_z}$ in terms of the latent state $\xs{k} \inR{n_x}$ as:
\vspace{-1.8em} 

\begin{equation}
   \label{eq:stochastic_form}
   \left\{
   \begin{array}{cccccc}
       \xs{k+1} & = & A   & \xs{k} &+& \wk{}
       \\
       \yk{}    & = &  C_y & \xs{k} &+& \vk{}
       \\
       \zk{}    & = & C_z & \xs{k} &+& \epsk{}
   \end{array}
   \right.
\end{equation}

where $\wk{} \inR{n_x}$ and $\vk{} \inR{n_y}$ are white Gaussian noises with the following cross-correlation: 
\vspace{-1.2em} 

\begin{equation}
   \label{eq:def_qrs}
   \E{ 
    \begin{bmatrix} \wk{} \\ \vk{} \end{bmatrix}
    \begin{bmatrix} \wk{} \\ \vk{} \end{bmatrix}^T
    } = 
    \begin{bmatrix} 
        Q   & S \\ 
        S^T & R 
    \end{bmatrix}.
\end{equation}
$\epsk{} \inR{n_z}$ is a general random process representing the dynamics of $\zk{}$ that are not encoded in $\yk{}$. As such, we only assume that $\epsk{}$ is zero-mean and independent of $\xs{k}$ and the other noises ($\wk{}$ and $\vk{}$). 
This is known as the stochastic form formulation for a latent state space model (Appendix ~\ref{app:stochastic_vs_predictor}). 

\subsection{Kalman filtering and the predictor form}
\label{sec:kalman_filter_and_predictor_form}

Given $(A,C_y,Q,R,S)$, the Kalman filter computes the minimum-variance state estimates using a causal prediction-update recursion. For a thorough formulation of the Kalman filter, please see Appendix~\ref{app:kalman_filter} (equations~\ref{eq:Kalman_state}-\ref{eq:Kalman_gain_defs}). At steady state, a compact recursive formulation that combines the prediction and update steps can be written as:
\vspace{-1.5em} 

\begin{equation}
    \label{eq:Kalman_state_prediction_compact}
    \xh{k+1|k} = (A - K C_y) \xh{k|k-1} + K \y{k}
\end{equation}

\vspace{-0.2em} 

where $K$ is the Kalman gain, and $\xh{k|k-1}$ is the Kalman predicted state at time $k$, given all prior observations $\y{0:k-1}$. It is important to note that the total Kalman gain $K$ is a combination of two different gains for the prediction and update steps, i.e., $K \triangleq A K_f + K_v$. As long as only the one-step ahead prediction $\xh{k|k-1}$ is of interest, we do not need to know the individual gains $K_f$ and $K_v$, as can be seen from equation \ref{eq:Kalman_state_prediction_compact}. However, if filtering ($\xh{k|k}$) is of interest, we need to know the individual gains $K_f$ and $K_v$, which as we will explain has ramifications in terms of system identification. 

This formulation is also the basis for an alternative but equivalent formulation for the state-space model from equation \ref{eq:stochastic_form}, known as the predictor form, which is given by:

\vspace{-1em} 

\begin{equation}
    \label{eq:predictor_form}
    \left\{
    \begin{array}{ccrcl}
        \x{k+1} &=& A \hspace{1mm} \x{k} &+& K (\yk - C_y \x{k}) \\
        \yk &=& C_y \x{k} &+& \ek{}
    \end{array}
    \right.
\end{equation}

\vspace{-0.7em} 

where $\x{k} \triangleq \xh{k|k-1}$.
Next, we will briefly review the key concepts related to our derivation; for details see Appendix~\ref{app:stochastic_vs_predictor}, 
\citet{vanoverscheeSubspaceIdentificationLinear1996}, and \citet{katayamaSubspaceMethodsSystem2006}. 

The mapping from stochastic to predictor form is unique (up to a similarity transform) and can be obtained via the Kalman filter; the reverse mapping is non-unique due to redundancy of $(Q,R,S)$ (see Faurre's theorem in Appendix~\ref{app:stochastic_vs_predictor}). Practically, this implies $(A,C_y,K,\Sigma_e)$ are uniquely identifiable from $\y{}$, while $(Q,R,S)$ are not. Critically, this is not a limitation of system identification, but rather a fundamental characteristic of the latent state-space model. That is, $(A,C_y,K,\Sigma_e)$ are all external characteristics of the system in the sense that they affect its measurable properties (e.g., 2nd order statistics of $\y{}$), but $(Q,R,S)$ are internal characteristics meaning that they do not uniquely affect the behavior of the system (see Appendix \ref{app:system_identification}). Of note, the total Kalman gain $K$ is uniquely identifiable, while the individual gains $K_f$ and $K_v$ are not. This has major implications for model identifiability and the distinction between optimal prediction and optimal filtering/smoothing. 

\subsection{Kalman smoothing}
\label{sec:kalman_smoothing_main}
Kalman smoothing is the optimal estimation of the latent state $\xs{k}$ given \emph{all} observations up to $N$ (Appendix~\ref{app:kalman_smoother}). Two equivalent formulations are relevant: (i) the RTS smoother (equations~\ref{eq:RTS_smoother}-\ref{eq:RTS_smoother_final_state}), which updates $\xh{k|k}$ directly using a backward recursion (equation~\ref{eq:RTS_smoother}); and (ii) the forward-backward two-filter formulation (equations~\ref{eq:two-filter_backwards_init}-\ref{eq:forward_backward_smoother}), which runs a filter on the observations $\y{}$ in the reverse direction (from $N$ to $1$) and fuses its states with those of the standard forward Kalman filter via a weighted average. Our formulation of PSID with smoothing is motivated by the forward-backward two-filter formulation.
Critically, in both Kalman smoothing formulations, the smoother relies on the $K_f$ parameter, which as discussed in the previous section, is not uniquely identifiable in the one-signal setting. As we will discuss below, the identifiability changes when two signals are present, which forms the basis of our extensions of PSID for filtering and smoothing. 

\subsection{Extending PSID}
\label{sec:extending_psid}

\subsubsection{A review of PSID}
\label{sec:review_psid}

Preferential Subspace Identification (PSID) is a system identification method designed to model the dynamics of two time series, $\yk{} \in \mathbb{R}^{n_y}$ and $\zk{} \in \mathbb{R}^{n_z}$, where $\zk{}$ is not expected to be measured during inference. PSID models the dynamics of the primary signal $\yk{}$ while prioritizing and dissociating dynamics that are relevant to the secondary signal $\zk{}$. The formulation of PSID is similar to equation \ref{eq:stochastic_form} (or its predictor form equivalent \ref{eq:predictor_form}), except that the latent state is split into two parts: $\xk{} = [\xksup{1}; \xksup{2}]$. PSID operates in two stages. In the first stage, dynamics that are shared between the two time series (i.e., captured by $\xksup{1}$) are extracted via a projection of future behavior $\z{k}$ onto corresponding past neural activity $\y{k}$. Any residual neural dynamics are explained using additional latent states  $\xksup{2}$ in an optional second stage (details in Appendix \ref{app:psid_main}).

The identifiability logic underlying both of our extensions can be summarized in four steps (Appendix~\ref{app:system_identification}): (1) in the one-signal setting, the predictor-form parameters $(A, C_y, K, \Sigma_e)$ are uniquely identifiable, whereas $K_f$ is not because $\y{}$ depends only on the total gain $K = A K_f + K_v$; (2) optimal filtering and smoothing require $K_f$ rather than only $K$, which is why one-signal subspace identification and standard PSID do not provide optimal filtering or smoothing; (3) once a secondary signal $\z{}$ is present, models that are equivalent for $\y{}$ are no longer equivalent for $\z{}$, as they differ in $K_f$ and in $C_z K_f$, which determines the filtered estimate of $\z{}$; and (4) consequently, $C_z K_f$ is identifiable from $(\y{}, \z{})$ and can be learned directly from data, even though $K_f$ itself and $(Q,R,S)$ remain non-identifiable in general.

\subsubsection{PSID with filtering}
\label{sec:psid_with_filtering}

To derive PSID with optimal filtering, our key idea is to select the parameter $K_f$ among all possible solutions of system identification that yields the best filtered estimate of the secondary time series $\z{k}$. In other words, we want to solve the following error minimization over all training samples
\begin{equation}
\label{eq:filtering_optimization}
\arg\min_{K_f} \sum_{k} \| \zk{} - \zh{k} \|_2^2,
\end{equation}
where $\zh{k} = C_z \xh{k|k}$, and $\xh{k|k}$ is computed using $K_f$. 
Critically, obtaining $C_z K_f$ is sufficient for implementing the optimal filter for predicting $\zk{}$ from $\yk{}$, without the need to learn $K_f$ separately:
\begin{equation}
\label{eq:filtered_z_function_of_CzKf}
\begin{split}
    \zh{k|k} = C_z \xh{k|k} 
             = C_z (\xh{k|k-1} + K_f (\y{k} - C_y \xh{k|k-1})) 
             = \zh{k|k-1} + C_z K_f (\y{k} - \yh{k|k-1}).
\end{split}
\end{equation}
Thus, we can instead solve for (see Theorem~\ref{theorem:PSID_with_filtering}; proof in Appendix~\ref{app:proof_PSID_with_filtering})
\begin{equation}
\label{eq:filtering_optimization_expanded_RRR}
\begin{aligned}
    \arg\min_{C_z K_f} \sum_{k}
        \left\| \ztilde{k|k-1} - C_z K_f \ytilde{k|k-1} \right\|_2^2, 
    \quad \text{s.t.} \quad  \operatorname{rank}(C_z K_f) \le \min(n_x, n_y, n_z)
\end{aligned}
\end{equation}
where $\ztilde{k|k-1} \triangleq \zk{} - \zh{k|k-1}$ and $\ytilde{k|k-1} \triangleq \y{k} - \yh{k|k-1}$ are the one-step-ahead prediction errors. Of note, we use reduced rank regression or RRR \citep{izenmanReducedrankRegressionMultivariate1975a} to solve the above optimization, subject to the provided rank condition, because it can be shown that the rank of $C_z K_f$ can at most be $\min(n_x, n_y, n_z)$ (Figure \ref{fig:method}a). We discuss a more general version of this optimization in Appendix \ref{app:general_solution_for_czkf} and the exact learning of $K_f$ itself in Appendix~\ref{app:exact_solution_for_kf}. As a cautionary baseline, simply shifting $\z{}$ in time during training is not equivalent to optimal filtering when $S \neq 0$ (Appendix~\ref{sec:appendix_note_shifting}).

\begin{samepage}
\begin{theorem}[PSID with filtering]
\label{theorem:PSID_with_filtering}
Consider the model of equation~\ref{eq:stochastic_form} and its associated Kalman predictor, and let $C_zK_f$ be the asymptotic solution of equation~\ref{eq:filtering_optimization_expanded_RRR} or its general form in Appendix~\ref{app:general_solution_for_czkf}. Then equation~\ref{eq:filtered_z_function_of_CzKf} gives the linear minimum variance unbiased estimate of $\z{k}$ given $\y{0:k}$. If $\epsk{}$ is Gaussian, it is also the minimum variance unbiased estimate.
\end{theorem}
\noindent\textit{Proof sketch.}
The Kalman innovation is uncorrelated with the predicted state, so the optimal filtered estimate splits into the predicted estimate plus a regression of the secondary-signal prediction error onto the primary innovation. The sample covariances in equation~\ref{eq:filtering_optimization_expanded_RRR} converge to the corresponding population covariances, yielding the optimal update gain (Appendix~\ref{app:proof_PSID_with_filtering}).
\end{samepage}

\subsubsection{PSID with Smoothing}
\label{sec:smoothing_with_psid}

Inspired by the two-filter formulation for Kalman smoothers, we recognize that PSID learns the optimal filter in one direction. To apply a smoother, we further need to learn the optimal filter to predict residual data in the opposite direction. In effect, we are learning the forward and backward filters of the forward-backward smoother separately and directly from data. It should be noted that the backward model learned in PSID smoothing is \textit{different} from the backward representation of the stochastic model (equation \ref{eq:stochastic_box}), which is explained in Appendix \ref{sec:appendix_note_backward_stochastic_model}.

\begin{figure*}[ht]
    \centering
    \tikzset{
        box/.style={rectangle, draw, thick, minimum width=3.2cm, minimum height=0.7cm, inner sep=1pt, text centered, fill=white},
        outerbox/.style={rectangle, draw, thick, minimum width=4.2cm, minimum height=8.6cm, inner sep=1.5pt, rounded corners, fill=green!20},
        signal/.style={text centered, text width=3.6cm},
        io/.style={text centered, text width=4.5cm},
        sum/.style={circle, draw, inner sep=0pt, minimum size=0.5cm}
    }
    \begin{subfigure}[b]{0.8\textwidth}
        \centering
        \begin{tikzpicture}[
            scale=0.95,
            transform shape,
            node distance=2.2cm, 
            auto
        ]
         \useasboundingbox (-4, -2.5) rectangle (6.5, 1.5);
    
         \node at (-5, 1.45) {\textbf{a}};
         \node[outerbox, minimum height=4.0cm] (outer) at (0, -0.65) {};
         \node[anchor=north, yshift=-4pt] at (outer.north) {\textbf{PSID with filtering}};
    
         \node[box] (psid) at (0, 0.2) {\textbf{PSID}};
        \node[box] (kalman) at (0, -0.9) {\textbf{Kalman Predictor}};
        \node[box] (rrr) at (0, -2.0) {\textbf{RRR}};
   
          \node[signal, text=neural_color] (neural) at (-5.25, 0.75) {Primary \\ signals};
          \node[signal, text=behavior_color] (behavior) at (-3.75, 0.75) {Secondary \\ signals};
    
         \node[signal] (psid_inputs) at (-4.5, 0.2) {$\y{1:N}, \z{1:N}$};
         \node[signal] (kalman_inputs) at (-4.5, -0.9) {$\y{1:N}$};
         \node[signal] (rrr_inputs) at (-4.5, -2.0) {$\ytilde{1:N|0:N-1}, \ztilde{1:N|0:N-1}$ \\ (prediction residuals)};
    
         \node[io] (psid_output) at (5, 0.2) {$\left\{A, C_y, C_z, K, \CovY\right\}_{forward}$};
         \node[io] (kalman_output) at (5, -0.9) {$\yh{1|0} \dots \yh{N|N-1}, \zh{1|0} \dots \zh{N|N-1}$ \\ (one-step-ahead estimates)};
         \node[io, text width=5.6cm] (rrr_output) at (5.55, -2.0) {$\left\{C_z K_f\right\}_{forward}$ \\ and $\zh{1|1} \dots \zh{N|N}$ (filtered estimates)};
    
          \draw[->, thick] (psid_inputs.east) -- (psid.west);
          \draw[->, thick] (kalman_inputs.east) -- (kalman.west);
          \draw[->, thick] (rrr_inputs.east) -- (rrr.west);
          \draw[->, thick] (psid.east) -- (psid_output.west);
          \draw[->, thick] (kalman.east) -- (kalman_output.west);
          \draw[->, thick] (rrr.east) -- (rrr_output.west);
          
         \draw[->, thick] (psid_output.south) -- (5, -0.35) -- (2.3, -0.35) -- (kalman.north east);

        \end{tikzpicture}
        \label{fig:method_filtering_psid}
    \end{subfigure}
    
    \begin{subfigure}[b]{\textwidth}
        \centering
        \begin{tikzpicture}[
            scale=0.95,
            transform shape,node distance=2.2cm, auto]
            \useasboundingbox (-4, -1.5) rectangle (6.5, 1.6);

            \node at (-5, 1.2) {\textbf{b}};

            \node[outerbox, minimum height=1.0cm] (psid_with_filtering) at (0, 0) {\textbf{PSID with filtering}};

            \node[signal] (psid_inputs) at (-4.5, 0) {$\ytilde{N:1|N:1}, \ztilde{N:1|N:1}$ \\ (time-reversed \\ filtering residuals)};

            \node[io] (psid_output) at (5, 0) {$\left\{A, C_y, C_z, K, \CovY\right\}_{backward}$ \\ \vspace{0.5em} and $\left\{C_z K_f\right\}_{backward}$ \\ \vspace{0.3em} and $\ztildehat{N|N} \dots \ztildehat{1|1}$ (backward \\ filtered estimates of residual)};

            \draw[->, thick] (psid_inputs.east) -- (psid_with_filtering.west);
            \draw[->, thick] (psid_with_filtering.east) -- (psid_output.west);

         \end{tikzpicture}
        \label{fig:method_smoothing_psid}
    \end{subfigure}
    \caption{(\textbf{a}) Diagram of PSID with filtering. The method consists of three main steps: (1) Regular PSID learns the predictor-form forward model parameters (where noise statistics are represented via $K$ and $\CovY$ rather than $\{Q, R, S\}$; Appendix~\ref{app:noise_clarification}) from input signals, (2) a Kalman predictor uses the learned model to make one-step-ahead predictions, and (3) Reduced Rank Regression (RRR) learns updated $C_z K_f$ parameters to produce optimal filtered estimates of the behavior signals. (\textbf{b}) Diagram of PSID with smoothing. The method first applies PSID with filtering as in (\textbf{a}), and obtains the filtered residuals of the primary and secondary signals, i.e., $\ytilde{1:N|1:N}$ and $\ztilde{1:N|1:N}$. Next, these residuals are reversed in time, i.e., $\ytilde{N:1|N:1}$ and $\ztilde{N:1|N:1}$, and passed to PSID with filtering to learn the parameters of the backward model.
    }
    \label{fig:method}
    \vspace{-0.3cm}
\end{figure*}
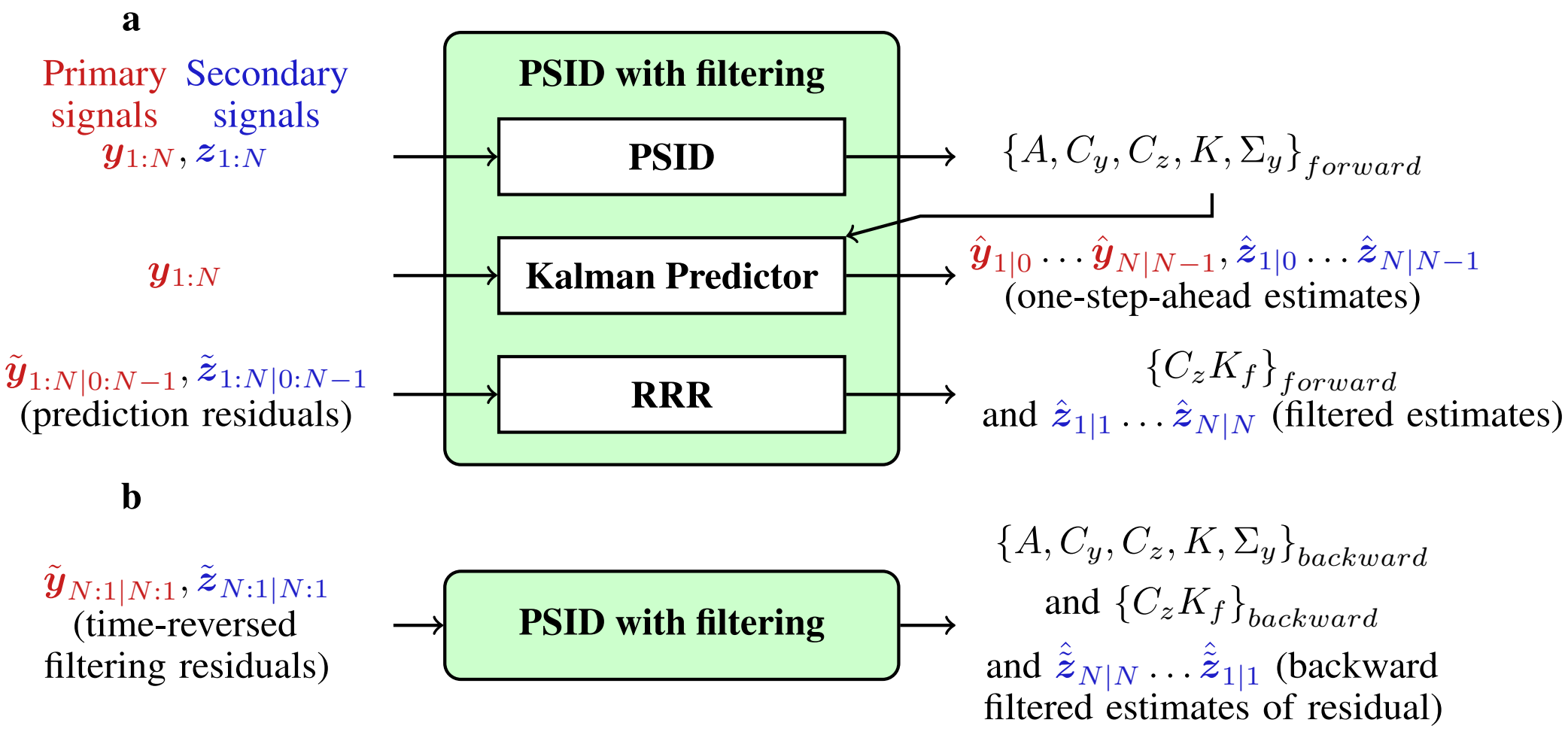

More concretely, PSID with smoothing proceeds as follows (Figure \ref{fig:method}b):

\begin{enumerate}[leftmargin=*,itemsep=0.3ex,topsep=0.3ex]
    \item Apply PSID with filtering, which, as explained in the previous section, consists of PSID for prediction plus reduced rank regression to learn $C_z K_f$.
    
    \item Compute the filtered estimate of the secondary time series $\zh{k|k}$ using this learned model.
    
    \item Subtract $\zh{k|k}$ from the secondary time series to find the residual secondary time series:
    \begin{equation}
        \ztilde{k|k} = \z{k} - \zh{k|k}.
        \label{eq:residual}
    \end{equation}

    \item Similarly, compute $\yh{k|k} = \yh{k|k-1} + C_y K_f (\y{k} - \yh{k|k-1})$ using the forward PSID model's $K_f$ and subtract it from the primary time series to find the residual primary time series (any valid $K_f$ works, since the residual spans the same future-residual subspace; see Appendix~\ref{app:proof_PSID_with_smoothing}):
    \begin{equation}
        \ytilde{k|k} = \y{k} - \yh{k|k}.
        \label{eq:y_residual}
    \end{equation}
    
    \item Apply PSID with filtering in the opposite time direction and on the residual primary and secondary signals $\ytilde{k|k}$ and $\ztilde{k|k}$ as our new primary and secondary signals. This gives us a new model in the reverse time direction.
\end{enumerate}

The final prediction from this smoothing PSID, i.e., $\zh{k|N}$, is the sum of the predictions from the forward and backward filters
\begin{equation}
    \zh{k|N} = \zh{k|k} + \ztildehat{k|k},
    \label{eq:smoothing_prediction}
\end{equation}
where $\zh{k|k}$ and $\ztildehat{k|k}$ are the forward and backward PSID filtered estimates for sample $k$, respectively (Figure \ref{fig:method}b). This formulation resembles the forward-backward Kalman smoothing formulation (equation \ref{eq:forward_backward_smoother}), which, in contrast, combines the forward and backward predictions using a weighted sum. See Appendix \ref{app:proof_PSID_with_smoothing} for the proof that this yields optimal smoothed estimates.

\begin{samepage}
\begin{theorem}[PSID with smoothing]
\label{theorem:PSID_with_smoothing}
Consider the model of equation~\ref{eq:stochastic_form}, and assume that PSID with filtering achieves optimal filtering for both the forward and the time-reversed residual pass. Then equation~\ref{eq:smoothing_prediction} gives the linear minimum variance unbiased smoothed estimate of $\z{k}$ given $\y{0:N}$, where $\ztildehat{k|k}$ is the backward filtered estimate of $\ztilde{k|k}$ obtained from $\ytilde{k:N|k:N}$. If $\epsk{}$ is Gaussian, it is also the minimum variance unbiased estimate.
\end{theorem}
\noindent\textit{Proof sketch.}
The observation space decomposes into two orthogonal subspaces: the past/current observations and the future observations orthogonalized against that past. The forward pass projects onto the first, and the backward residual pass computes the remaining projection under the stated optimality assumption. Summing these projections gives equation~\ref{eq:smoothing_prediction} (Appendix~\ref{app:proof_PSID_with_smoothing}).

\end{samepage}

In standard two-filter Kalman smoothing, the forward and backward filters estimate the same latent state from different portions of the data, requiring an inverse-uncertainty-weighted combination (equation~\ref{eq:forward_backward_smoother_steady_state}). In contrast, under the conditions of Theorem~\ref{theorem:PSID_with_smoothing}, training the backward model on the residuals $\ytilde{k|k}$ and $\ztilde{k|k}$ makes its target orthogonal to the forward estimate, so the two passes estimate orthogonal components of $\z{k}$ and combine as an unweighted sum (Appendix~\ref{app:PSID_with_smoothing_vs_Kalman_smoother}; see Appendix~\ref{sec:appendix_note_alternative_smoothing} and Table~\ref{tab:psid_ablation_decoding} for a non-residual ablation).

\subsection{The Forward-Backward Principle in the Nonlinear Setting} 
\label{subsec:smoothing_dpad}

We apply the forward--backward smoothing principle to DPAD (Dissociative Prioritized Analysis of Dynamics), which is an RNN-based nonlinear two-signal state-space model that is structurally connected to PSID \citep{saniDissociativePrioritizedModeling2024}. Like PSID, DPAD is a state-space model that prioritizes learning behaviorally relevant dynamics, but it does so via numerical optimization, which allows it to learn nonlinear mappings and latent recursions. The forward-pass inference model is given by
\vspace{-0.2em} 
\begin{equation}
\label{eq:dpad_model}
\begin{split}
    \xknext{} &= A'(\x{k}) + K(\y{k}), \\
    \yh{k} &= C_y(\x{k}), \quad \zh{k} = C_z(\x{k}),
\end{split}
\end{equation}
where $A'$, $K$, $C_y$, and $C_z$ are nonlinear mappings implemented as multi-layer perceptrons (MLPs), in contrast to the analogous linear mappings in PSID. Notably, this formulation is a generalized form of the predictor form representation from equation~\ref{eq:predictor_form} (avoiding non-identifiable $(Q,R,S)$ noise parameters) and directly provides an inference model for causal estimation within an observed window, i.e., one-step-ahead prediction \citep{saniDissociativePrioritizedModeling2024}. It learns an input-driven recursion $A'$ that, for fixed model parameters, makes the inferred state a deterministic function of the observed inputs and initialization. In the linear case, $A' \triangleq A-KC_y$, and DPAD can represent the optimal steady-state Kalman predictor underlying PSID (Appendix~\ref{app:dpad_predictor_form}). In the general nonlinear case, however, DPAD does not explicitly learn the autonomous dynamics $A$. Forecasting beyond the observed window requires learning autonomous forward dynamics \citep{vahidi2025braid}.

To incorporate smoothing, we implement a bidirectional RNN architecture, which is the natural analog of the forward-backward construction in PSID, and refer to this as \textit{DPAD with smoothing}. The model consists of a forward and a backward RNN that are trained simultaneously. The forward RNN processes the input time-series $\y{1:N}$. The backward RNN is initialized with the final latent state of the forward RNN and processes the time-reversed input sequence $\y{N:1}$. At each time step $k$, the latent states from the forward pass ($\xkfwd$) and the backward pass ($\xkbwd$) are concatenated to form a smoothed state, $\xksmooth = [\xkfwd ; \xkbwd]$. This concatenated state is then used by readout networks $C_z$ and $C_y$ to predict the secondary or primary time series, respectively:
\begin{equation}
   \label{eq:dpad_bidir_readout}
   \begin{split}
   \zh{k|N}^{\cbehavior{\text{DPAD}}} = C_z\Big([\,\xkfwd,\; \xkbwd\,]\Big), \ \
   \yh{k|N}^{\cneural{\text{DPAD}}} = C_y\Big([\,\xkfwd,\; \xkbwd\,]\Big),
    \end{split}
\end{equation}
Overall, the training and inference procedure is as in the base DPAD, except that the encoder RNNs are bidirectional, the final estimation is non-causal and aware of the complete sequence of primary time series and thus performs smoothing. Similar to our PSID extension, we focus on the first stage of the method, where dynamics relevant to the secondary signal are extracted \citep{saniDissociativePrioritizedModeling2024}. This optimization is performed in two steps: first, learning the bidirectional RNN and readout $C_z$ by predicting $\z{k}$, and second, learning the readout $C_y$ to predict $\y{k}$ from the extracted smoothed states $\xksmooth$. Full model training details, hyperparameter selection, ensemble model details, and the adaptation for held-out neural prediction are reported in Appendix~\ref{app:dpad_hyperparameters}.
After training, we enable forecasting beyond the observed window by freezing DPAD with smoothing and fitting autonomous forward dynamics and forecasting readouts (detailed in Appendix~\ref{app:dpad_forecasting}).
We report DPAD with smoothing results on three NLB datasets \citep{peiNeuralLatentsBenchmark2021}, along with other baselines in Section~\ref{sec:results_dpad_nlb}.

We emphasize three levels of support across our methods (detailed in Appendix~\ref{app:linear_nonlinear_support}): (i) \textit{proved optimality} for linear PSID, where Theorems~\ref{theorem:PSID_with_filtering} and~\ref{theorem:PSID_with_smoothing} establish asymptotic LMVU (and Gaussian MVU) filtering and smoothing; (ii) \textit{representational capacity} for linear DPAD, whose bidirectional readout can represent the steady-state two-filter Kalman smoother (equation~\ref{eq:forward_backward_smoother_steady_state}; Appendices~\ref{app:kalman_smoother_steady_state} and~\ref{app:dpad_predictor_form}), without guaranteeing that numerical optimization recovers it; and (iii) \textit{empirical validation} for general nonlinear DPAD, where no optimality claim is made (Figure~\ref{fig:latent-sweep}; Table~\ref{tab:nlb-leaderboard}).

\subsection{Evaluation metrics}
\label{sec:evaluation_metrics}

To validate our extensions of PSID in simulations, we generate realizations from 50 random models and evaluate performance using two metrics. First, we confirm that the learned model parameters match the optimal parameters known from ground truth simulated models by computing normalized errors as described in Appendix~\ref{app:validation_of_psid_with_filtering}. Second, we confirm that the obtained filtered and smoothed estimates of the secondary signal using the primary signal reach the optimal values that we would obtain from the true model that simulated the data. We use cross-validation and set aside test data distinct from the training data. We then compute the coefficient of determination ($R^2$) between the predicted and true time series of the secondary signal on the test data.

\subsection{Neural datasets  and preprocessing}
\label{sec:real_data_methods}

We also evaluate our extensions of PSID and DPAD on several publicly available datasets: Sabes \citep{odohertyNonhumanPrimateReaching2020} and three motor cortex datasets from the NLB (\textbf{Area2\_Bump}, \textbf{MC\_Maze}, and \textbf{MC\_RTT}) \citep{peiNeuralLatentsBenchmark2021}. For the Sabes dataset, we analyzed smoothed spikes, raw local field potential (LFP) and LFP power bands from 7 sessions. Neural features and behavior are z-scored, and decoding performance is evaluated using session-wise cross-validation on held-out test data. Full dataset and preprocessing details are provided in Appendix~\ref{app:dataset_details}.

\section{Results}

\subsection{Validation of PSID with filtering}
\label{sec:validation_of_psid_with_filtering}

As noted in Section \ref{sec:evaluation_metrics}, we simulated 50 random models and performed PSID with filtering. For all identifiable parameters of PSID with filtering, including the $C_z K_f$ parameter, as the number of training samples increases, the error converges to smaller and smaller values (Figure \ref{fig:czkf_convergence}). Specifically, in this simulation, with a million training samples, the average normalized error for all identifiable parameters converged to below 1\%. $K_f$ is an example of a non-identifiable parameter, for which as expected the error does not converge to zero (Figure \ref{fig:czkf_convergence}, see Appendix \ref{app:validation_of_psid_with_filtering} for more details).

\subsection{Validation of filtering and smoothing PSID in terms of estimating behavior}

\begin{figure*}
    \centering
    \includegraphics[width=0.9\textwidth]{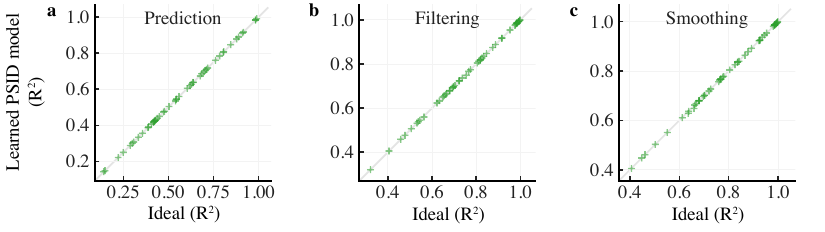}
    \caption{Estimation performance of the secondary signal for (\textbf{a}) One-step-ahead prediction ($k|k-1$), (\textbf{b}) Filtering ($k|k$), and (\textbf{c}) Smoothing ($k|N$), for true models versus the models learned using our extended PSID method. Each point represents one simulated model with random parameters. 
    }
    \vspace{-0.5cm}
    \label{fig:decoding_performance}
\end{figure*}

Next, we compared filtered estimates of the secondary signal $\z{k}$ given by the learned and true models, with the true secondary signal, and quantified each similarity on test data using the coefficient of determination ($R^2$). Figure \ref{fig:decoding_performance}b shows that learned models closely match the filtering performance of the true models, similar to those obtained for the one-step-ahead predictions from PSID (Figure \ref{fig:decoding_performance}a).

Similarly, we used the learned and true models to compute smoothed estimates and compared them with the true secondary signal using $R^2$. The learned models again closely match the true-model performance (Figure \ref{fig:decoding_performance}c), confirming optimal smoothing, while outperforming ablations that use time-shifted training, standard PSID parameters in a Kalman filter or smoother, or a non-residual backward pass (Table~\ref{tab:psid_ablation_decoding}; Appendix~\ref{sec:appendix_note_shifting}).

\subsection{Validation of filtering and smoothing PSID in real neural-behavioral data}
\label{sec:results_sabes_psid}

After establishing the filtering and smoothing capabilities of PSID on simulated linear systems, we validated the approach on real non-human primate neural-behavioral data from the Sabes dataset \citep{odohertyNonhumanPrimateReaching2020}. For each neural modality (spikes, raw LFP, LFP powers), we modeled neural activity and behavior using PSID under prediction, filtering, and smoothing settings.

We compared PSID with linear neural dynamical modeling (NDM), which first fits a linear state-space model to neural activity without considering behavior, and then learns a mapping to behavior. To learn this state-space model, we use the standard subspace identification algorithm (SID) \citep{vanoverscheeSubspaceIdentificationLinear1996}. Since linear NDM does not explicitly use behavior to learn the neural states, it may less accurately learn the behaviorally relevant neural dynamics that PSID explicitly prioritizes. For both PSID and linear NDM, we used a horizon parameter of $i = 15$ for all analyses.

\begin{figure*}[h]
\centering
\captionsetup{aboveskip=2pt, belowskip=0pt} 
\includegraphics[width=0.9\linewidth]{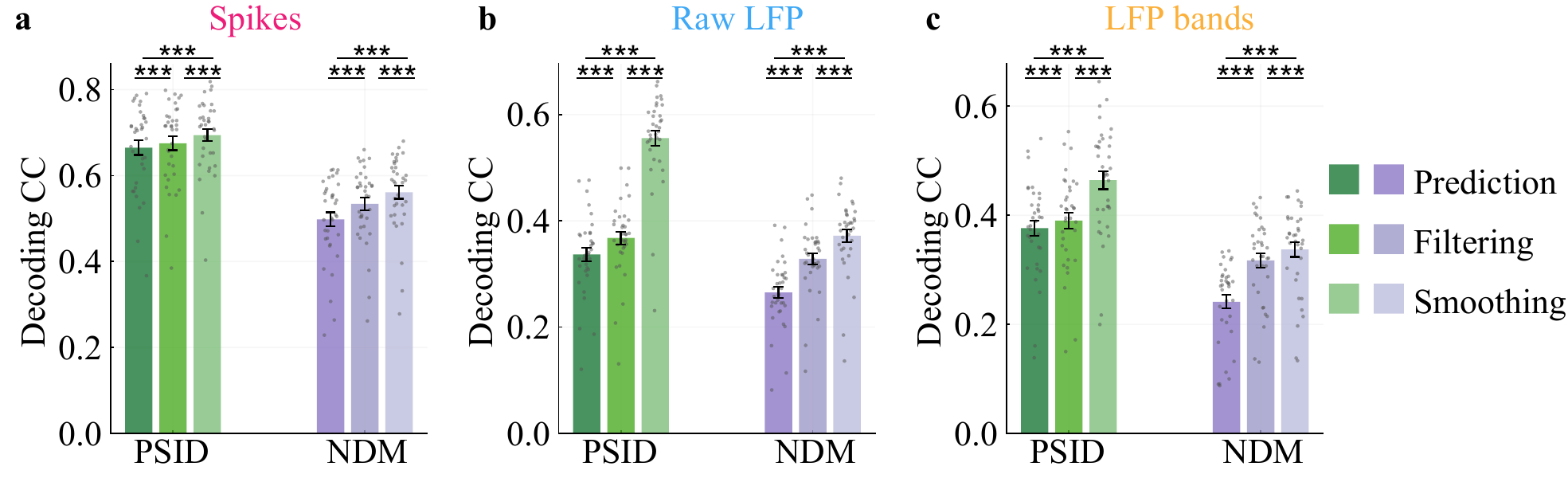} 
\caption{Peak cross-validated decoding correlation coefficient (CC) achieved by PSID and linear NDM for prediction, filtering, and smoothing with (\textbf{a}) spikes, (\textbf{b}) raw LFP, and (\textbf{c}) LFP power band activity. Bars and whiskers show the mean and s.e.m. Asterisks denote significance in one-sided Wilcoxon signed-rank tests ($N = 35$ session-folds; ${}^{*}P < 0.05$, ${}^{**}P < 0.005$, ${}^{***}P < 0.0005$).}
\label{fig:psid_ndm_peak}
\vspace{-.5cm}
\end{figure*}

We first looked at the cross-validated behavior decoding accuracy across state dimensions among powers of 2 up to 16 (Figure \ref{fig:psid_ndm_curves}). Then, we compared the peak accuracy (Figure \ref{fig:psid_ndm_peak}), defined as the decoding accuracy at the latent state dimension where each method reaches within 3\% of its maximum decoding accuracy in the training data across all latent state dimensions.

Across all three modalities and both methods, we found that filtering had significantly higher decoding accuracy than one-step-ahead prediction. Additionally, smoothing had significantly higher decoding accuracy than both one-step-ahead prediction and filtering. Moreover, across all modalities, PSID consistently outperformed its linear NDM counterparts, highlighting the importance of PSID's prioritized modeling of behaviorally relevant neural dynamics. 

\begin{figure*}[h]
\centering
\captionsetup{aboveskip=1pt, belowskip=0pt} 
\includegraphics[width=0.85\linewidth,clip]{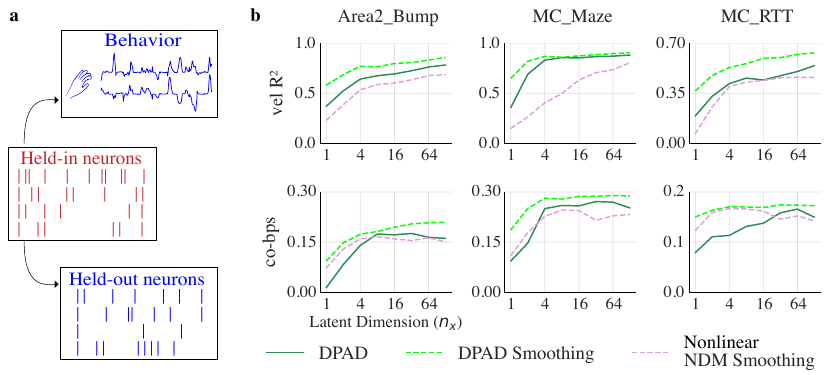} 
\caption{Comparison of DPAD with smoothing, DPAD, and nonlinear NDM with smoothing across the datasets and tasks. 
\textbf{(a)} NLB challenge setup: models use held-in neuronal activity to predict behavior and held-out neural activity.  
\textbf{(b)} Behavior decoding ($R^2$, top panels) and held-out neural prediction (co-bps, bottom panels) performances across datasets. 
Smoothing consistently improves performance, demonstrating the benefit of combining nonlinear modeling with smoothing.}
\label{fig:latent-sweep}
\vspace{-0.5cm}
\end{figure*}

\subsection{Nonlinear Evaluation on the Neural Latents Benchmark}
\label{sec:results_dpad_nlb}
We evaluated our bidirectional adaptation of DPAD, i.e., \textit{DPAD with smoothing}, on the NLB datasets to assess its performance in the nonlinear deep learning setting. We compared DPAD, DPAD with smoothing, and nonlinear NDM with smoothing (same nonlinear architecture as DPAD, without prioritization of the secondary signal) across all three datasets for behavior decoding and held-out neural prediction tasks. Leveraging information from all time points in a trial, DPAD with smoothing consistently outperforms the causal DPAD model across tasks and datasets (Figure \ref{fig:latent-sweep}). In contrast, while nonlinear NDM with smoothing also benefits from smoothing, it lacks prioritized modeling of the secondary signal and is consistently inferior to DPAD with smoothing. These results highlight that smoothing alone is not sufficient—combining smoothing with prioritized modeling, as in DPAD with smoothing, provides the largest performance gains for both behavior decoding and held-out neural prediction.

We next compared DPAD with smoothing against other methods on the official NLB leaderboard. We also evaluated an ensemble version of DPAD with smoothing constructed by averaging the predictions of the top-performing models selected on the validation set (details in Appendix~\ref{app:dpad_hyperparameters}). Table \ref{tab:nlb-leaderboard} shows behavior decoding ($R^2$) and held-out neural prediction (co-smoothing bits per spike, co-bps). As baselines, we include LangevinFlow \citep{songLangevinFlowsModeling2025} and Ctrl-TNDM (BAND), which are the current top-performers on the leaderboard, along with several other methods (see Appendix~\ref{app:baseline_methods} for a summary). Overall, DPAD with smoothing achieves competitive performance: it outperforms all methods in behavior decoding on MC\_RTT, and reaches near-competitive performance on the remaining datasets and tasks. In contrast, averaging predictions across multiple models proved beneficial primarily for the noisier held-out neural prediction task (co-bps). Moreover, motivated by BRAID \citep{vahidi2025braid}, we also fit downstream forecasters on frozen \textit{DPAD with smoothing} states; the validation-selected ensemble achieves the second-highest forecasting performance (fp-bps) among the NLB leaderboard entries on all three datasets (Appendix~\ref{app:nlb_forecasting_results}, Table~\ref{tab:nlb-forecasting}). Together, these results show that combining the forward-backward principle with prioritized nonlinear modeling yields competitive performance in estimation and downstream autonomous forecasting. 


\begin{table*}[htbp]
    \caption{Performance on the Neural Latents Benchmark (NLB). \textbf{Bold}: best result in the table. \underline{Underline}: second best result. Asterisk: top result on NLB leaderboard as of Nov 2026. Parentheses: difference between ensemble DPAD with smoothing and the leaderboard leader.}
    \label{tab:nlb-leaderboard}
    \centering
    \footnotesize
    \begin{tabular*}{\textwidth}{@{\extracolsep{\fill}}lcccccc@{}}
        \toprule
        & \multicolumn{2}{c}{\textbf{Area2\_Bump}} & \multicolumn{2}{c}{\textbf{MC\_Maze}} & \multicolumn{2}{c}{\textbf{MC\_RTT}} \\
        \cmidrule(lr){2-3} \cmidrule(lr){4-5} \cmidrule(lr){6-7}
        \textbf{Method} & vel $R^2\uparrow$ & co-bps$\;\uparrow$ & vel $R^2\uparrow$ & co-bps$\;\uparrow$ & vel $R^2\uparrow$ & co-bps$\;\uparrow$ \\
        \midrule
        GPFA & 0.6094 & 0.1791 & 0.6613 & 0.2463 & 0.5263 & 0.1769 \\	
        SLDS & 0.6967 & 0.1816 & 0.7944
        & 0.2117 & 0.5365 & 0.1662 \\ 
        AutoLFADS & 0.8565 & 0.2542 & 0.8906 & 0.3554 & 0.6105 & 0.1976 \\
        NDT & 0.8623 & 0.2624 & 0.8897 & \underline{0.3597} & 0.6100 & 0.1643 \\
        MINT      & 0.8803 & \underline{0.2718} & 0.9005 & 0.3295 & 0.6547 & \underline{0.2008} \\
        NDT3 & - & - & 0.8065 &0.2775 & 0.5077 & 0.1695 \\
        Ctrl-TNDM (BAND)      & \textbf{0.8892}\sstar & 0.2477 & \textbf{0.9252}\sstar & 0.3537 & \underline{0.6718}\sstar & 0.1920 \\
        LangevinFlow & \underline{0.8810} & \textbf{0.2881}\sstar & 0.9000 & \textbf{0.3650}\sstar & 0.6652 & \textbf{0.2010}\sstar \\
        \midrule
        DPAD Smoothing & 0.8664 & 0.2353 & \underline{0.9230} & 0.3206 & \textbf{0.7101} & 0.1784 \\
        \shortstack[l]{DPAD Smoothing \\ with Ensemble} & \shortstack[c]{0.8664  \\ (-0.0228)}& \shortstack[c]{0.2586 \\ (-0.0295)} & \shortstack[c]{\underline{0.9230} \\ (-0.0022)} & \shortstack[c]{0.3493 \\ (-0.0157)} & \shortstack[c]{\textbf{0.7101} \\ (+0.0383)} & \shortstack[c]{0.1944 \\ (-0.0066)} \\
        \bottomrule
    \end{tabular*}
    \vspace{-0.5cm}
\end{table*}

\section{Discussion}

\paragraph{Summary}
We developed analytical extensions of PSID that enable optimal filtering ($\zh{k|k}$) and optimal smoothing ($\zh{k|N}$) of a secondary signal from a primary time series, and introduced a nonlinear DPAD variant that supports smoothing. Results in simulations and real neural datasets validated our extended methods, providing a comprehensive framework for linear and nonlinear modeling for all three types of estimation: prediction, filtering, and smoothing. 

\paragraph{Identifiability limitations and open questions}
We provided theoretical derivations for our extensions of PSID, including why the two-signal modeling scenario increases identifiability of certain model parameters, leading to optimal filtering/smoothing. However, despite the additional visibility afforded by a secondary time series, not all internal parameters can be learned uniquely because they do not all affect the secondary signal. In cases where they do, we explained how the exact $K_f$ can be identified (Appendix~\ref{app:exact_solution_for_kf}). Identifying the associated ($Q$, $R$, $S$) noise statistics for the stochastic form that give a particular $K_f$ is an interesting follow-up problem. Moreover, our optimality results are confined to the linear setting. While the nonlinear extension is motivated structurally and validated empirically, establishing theoretical guarantees for general nonlinear dynamic modeling remains an open problem. Further directions include learning single models that work across subjects or tasks \citep{ye2023ndt2,hosseini2026crosssubject,azizeddin2026bravista, oganesian2025,erturk2025distillation}, and extending the present filtering and smoothing methods to input-driven settings \citep{vahidi2024modeling,vahidi2025braid,kramer2022reconstructing,sharafi2026population}, to multimodal neural data \citep{abbaspourazad2021multiscale,ahmadipour2024multimodal,erturk2025mrine}, or to switching systems \citep{lindermanBayesianLearningInference2017,song2022modeling,song2023unsupervised}.

\paragraph{Causal versus non-causal use cases}
The three estimation problems differ in the observations used ($\zh{k|k-1}$ uses $\y{0:k-1}$, $\zh{k|k}$ uses $\y{0:k}$, and $\zh{k|N}$ uses $\y{0:N}$): prediction and filtering are causal and can run recursively in real time, whereas smoothing is non-causal and suited for offline processing once complete data (e.g., a trial) has been measured (see Appendix~\ref{app:computational_cost} for computational costs and fixed-lag considerations). For PSID, the forward pass of PSID with smoothing is PSID with filtering (Section~\ref{sec:smoothing_with_psid}), so a single fit provides both the optimal causal filter and the offline smoother. In contrast, DPAD with smoothing jointly trains its forward and backward RNNs with readouts on the concatenated state (equation~\ref{eq:dpad_bidir_readout}); the forward RNN is not optimized as a standalone causal decoder. Instead, the causal counterpart, standard DPAD (Figure~\ref{fig:latent-sweep}), needs to be trained separately.

\section*{Code Availability}
Code for the proposed PSID and DPAD extensions is available at \url{https://github.com/ShanechiLab/PyPSID} and \url{https://github.com/ShanechiLab/DPAD}.

\section*{Author Contributions}
O.G.S. and M.M.S. conceptualized the research. O.G.S. developed the new PSID and DPAD algorithms in this work and performed the simulation analyses. M.H. performed all the analyses on NLB, starting from an NLB analysis codebase by O.G.S. M.H. also implemented a PyTorch version of DPAD. T.J. performed all the PSID analyses in real data. O.G.S., M.H., T.J., and M.M.S. wrote the paper.

\begin{ack}
This work was supported, in part, by National Institutes of Health (NIH) grants R01MH123770, R61MH135407, and RF1DA056402, National Science Foundation (NSF) CRCNS program award IIS-2113271, the One Mind Rising Star Award, and the Foundation for OCD Research (FFOR). Finally, we thank all members of NSEIP Lab for their helpful comments, discussions, and feedback throughout this work.
\end{ack}


\section*{References}
{\small
\renewcommand{\section}[2]{}  
\bibliographystyle{abbrvnat}
\bibliography{references}
}


\newpage
\appendix

\section{Appendix}

\subsection{Background: prediction, filtering, and smoothing}
\label{app:estimation_definitions}

Given a state space model, the problem of \textit{prediction} is finding the optimal estimate of the state $\x{k}$ at a given time sample $k$ given all past samples of $\y{}$. \textit{Filtering} is the problem of estimating $\x{k}$ at a given time step $k$ given all samples of $\y{}$ up to and including the current time step $\y{k}$. Finally, \textit{smoothing} is the problem of estimating $\x{k}$ at a given time step given samples of $\y{}$ up to a future time step after $k$.

For models with directly measurable states, e.g., kinematics of an object, all three problems have unique solutions. For models with latent states, the exact state is ultimately an internal characteristic of the system and its alternative estimates are only preferable insofar as they can be validated against an observable external characteristic of the system \citep{katayamaSubspaceMethodsSystem2006}. For example, an estimation of the observation itself $\y{k}$ based on the estimated latent state gives one measurable way to evaluate the estimated latent state. However, while estimation of $\y{k}$ using its past values, i.e., \textit{prediction}, is non-trivial, the \textit{filtering} and \textit{smoothing} of $\y{k}$ is not. Specifically, the minimum mean squared error estimate of an observed sample $\y{k}$ given observations that already include $\y{k}$ is trivially $\y{k}$ itself (with zero error), whereas any split of $\y{k}$ into an unobserved denoised component $C_y \xs{k}$ and observation noise $\vk{}$ is non-unique from $\y{}$ alone (Appendix~\ref{app:stochastic_vs_predictor}). Thus, in the one-signal setting without additional assumptions, filtering and smoothing of the observed signal $\y{k}$ itself have trivial solutions where the estimate of $\y{k}$ is the measured $\y{k}$.

In contrast, in two-signal identification problems, which is the focus of this work, the objective is to estimate a secondary signal $\z{k}$ from the primary observations $\y{k}$. In this setting, filtering and smoothing of $\z{k}$ are nontrivial and as we show in this work, they can be optimized beyond what an unsupervised one-signal method could achieve.

\subsection{Kalman filter}
\label{app:kalman_filter}
Given observations $\y{0}, \y{1}, \dots, \y{k}$, a Kalman filter gives the optimal (in the sense of having the minimum mean squared error) estimates of the latent states $\xs{k}$ and $\xs{k+1}$ as follows \citep{andersonOptimalFiltering2012,astromComputerControlledSystemsTheory2013}:
\begin{subequations}
\label{eq:Kalman_state}
\begin{equation}
   \label{eq:Kalman_state_update}
   \xh{k|k} = 
   \xh{k|k-1} + K_f (\y{k} - C_y \xh{k|k-1}) = 
   (I - K_f C_y) \xh{k|k-1} + K_f \y{k}
\end{equation}
\begin{equation}
   \label{eq:Kalman_state_prediction}
   \xh{k+1|k} = 
   A \xh{k|k} + \wh{k|k} = A \xh{k|k} + K_v (\y{k} - C_y \xh{k|k-1}) = 
   (A - K C_y) \xh{k|k-1} + K \y{k}
\end{equation}
\end{subequations}
where Kalman gains $K_f$, $K_v$, and $K$ are defined as
\begin{subequations}
\begin{equation}
   \label{eq:Kalman_Kf_def}
   K_f \triangleq \Pxerr{k|k-1} C_y^T (C_y \Pxerr{k|k-1} C_y^T + R)^{-1}
\end{equation}
\begin{equation}
   \label{eq:Kalman_Kv_def}
   K_v \triangleq S (C_y \Pxerr{k|k-1} C_y^T + R)^{-1}
\end{equation}
\begin{equation}
   \label{eq:Kalman_K_def}
   K \triangleq A K_f + K_v = (A \Pxerr{k|k-1} C_y^T + S) (C_y \Pxerr{k|k-1} C_y^T + R)^{-1}
\end{equation}
\label{eq:Kalman_gain_defs}
\end{subequations}
and $\Pxerr{k|k-1}$ represents the error covariance of the estimated state, defined as:
\begin{equation}
   \label{eq:Kalman_P_def}
   \Pxerr{k|k-1} \triangleq \mathbb{E}\left[ (\xh{k|k-1} - \xs{k})(\xh{k|k-1} - \xs{k})^T \right]
\end{equation}
This covariance follows the following recursive Riccati equations:
\begin{subequations}
\label{eq:Kalman_P}
\begin{equation}
   \label{eq:Kalman_P_update}
   \Pxerr{k|k} = 
   \Pxerr{k|k-1} - \Pxerr{k|k-1} C_y^T (C_y \Pxerr{k|k-1} C_y^T + R)^{-1} C_y \Pxerr{k|k-1} = \Pxerr{k|k-1} - K_f C_y \Pxerr{k|k-1}
\end{equation}
\begin{equation}
   \label{eq:Kalman_P_prediction}
   \begin{array}{cl}
   \Pxerr{k+1|k} & = 
   A \Pxerr{k|k-1} A^T + Q - (A \Pxerr{k|k-1} C_y^T + S) (C_y \Pxerr{k|k-1} C_y^T + R)^{-1} (A \Pxerr{k|k-1} C_y^T + S)^T \\ [1em]
   & = A \Pxerr{k|k-1} A^T + Q - K (C_y \Pxerr{k|k-1} C_y^T + R) K^T .
   \end{array}
\end{equation}
\end{subequations}

Initial conditions for the Kalman filter also need to be specified for the above recursive equations to start, but given their limited effect on the steady state performance of stable models, they can usually be chosen as
\begin{equation}
    \xh{0|-1} = \vect{0}, \qquad \Pxerr{0|-1} = I
\end{equation}
where $\xh{0|-1}$ is the initial state estimate and $\Pxerr{0|-1}$ is the initial error covariance.

For the stationary state space model of equation \ref{eq:stochastic_form}, when the Riccati equations have a stable solution, at steady state, $\Pxerr{k+1|k}$ and $\Pxerr{k|k}$ converge to steady state values that we denote by $\Pxerr{p}$ and $\Pxerr{}$, respectively. The steady state version of equations \ref{eq:Kalman_P} is thus
\begin{subequations}
\label{eq:Kalman_P_steady_state}
\begin{equation}
   \label{eq:Kalman_P_steady_state_update}
   \Pxerr{} = 
   \Pxerr{p} - \Pxerr{p} C_y^T (C_y \Pxerr{p} C_y^T + R)^{-1} C_y \Pxerr{p} 
\end{equation}
\begin{equation}
   \label{eq:Kalman_P_steady_state_prediction}
   \begin{array}{cl}
   \Pxerr{p} & = 
   A \Pxerr{p} A^T + Q - (A \Pxerr{p} C_y^T + S) (C_y \Pxerr{p} C_y^T + R)^{-1} (A \Pxerr{p} C_y^T + S)^T 
   \end{array}.
\end{equation}
\end{subequations}

\subsection{Stochastic versus predictor form formulations}
\label{app:stochastic_vs_predictor}

Having reviewed the Kalman filter, we can now discuss an important concept. Equations \ref{eq:stochastic_form}-\ref{eq:def_qrs} are only one of several equivalent ways to formulate the multivariate Gaussian random process $\y{k}$ as a latent state space model. Specifically, this formulation, which is repeated below, is referred to as the forward stochastic model \citep{vanoverscheeSubspaceIdentificationLinear1996}:

\begin{tcolorbox}[title=The stochastic form, halign title=center]
\centering
\begin{subequations}
\label{eq:stochastic_box}
\begin{align}
\xs{k+1} &= A \xs{k} + \wk{} \\
\y{k} &= C_y \xs{k} + \vk{} \\
\mathbb{E}\left(\begin{bmatrix} \w{p} \\ \vt{p} \end{bmatrix} \begin{bmatrix} \w{q} \\ \vt{q} \end{bmatrix}^T\right) &= \begin{pmatrix} Q & S \\ S^T & R \end{pmatrix} \delta_{pq}
\end{align}
\end{subequations}
\begin{subequations}
\label{eq:stochastic_box_covariances}
\begin{align}
\label{eq:lyapunov_eq}
\mathbb{E}[\xs{k} (\xs{k})^T] &\triangleq \CovXs = A \CovXs A^T + Q, \\
\mathbb{E}[\y{k} \y{k}^T] &\triangleq \CovY = C_y \CovXs C_y^T + R, \\
\mathbb{E}[\xs{k+1} \y{k}^T] &\triangleq \CovXsY = A \CovXs C_y^T + S.
\end{align}
\end{subequations}
\end{tcolorbox}

Here, equations \ref{eq:stochastic_box_covariances}a-c are obtained by taking covariances and cross covariances from equations \ref{eq:stochastic_box}a-b. These equations specify the relationship between the $Q$, $R$, and $S$ noise covariances with the latent state and observation covariances $\CovXs$, $\CovY$, and $\CovXsY$. Specifically, to find $\CovXs$, $\CovY$, and $\CovXsY$ based on $Q$, $R$, and $S$, we can solve the Lyapunov equation (equation \ref{eq:stochastic_box_covariances}a) to find $\CovXs$ and then replace that solution in equations \ref{eq:stochastic_box_covariances}b-c to find $\CovY$ and $\CovXsY$, respectively. Conversely, to find $Q$, $R$, and $S$ based on $\CovXs$, $\CovY$, and $\CovXsY$, we can simply use equations \ref{eq:stochastic_box_covariances}a-c directly.

An alternative equivalent formulation that describes the exact same second order statistics for $\y{k}$ is the ``forward predictor form" formulation provided below, where the latent state $\x{k}$ is taken to be the Kalman estimated state, i.e., $\x{k} \triangleq \xh{k|k-1}$:

\begin{tcolorbox}[title=The predictor form, halign title=center]
\centering
\begin{subequations}
\label{eq:predictor_box}
\begin{align}
\x{k+1} &= A \x{k} + K \ek{} \\
\yk &= C_y \x{k} + \ek{}
\end{align}
\end{subequations}
\begin{subequations}
\label{eq:predictor_box_covariances}
\begin{align}
\mathbb{E}[\x{k} (\x{k})^T] &\triangleq \Px{k} \\
\mathbb{E}[\ek{} \ek{}^T] &\triangleq \CovE = \CovY - C_y \Px{k} C_y^T
\end{align}
\begin{align}
\label{eq:cov_of_predicted_kalman_state}
\Px{k} = A \Px{k-1} A^T &+ (\CovXsY - A \Px{k-1} C_y^T)(\CovY - C_y \Px{k-1} C_y^T)^{-1}(\CovXsY - A \Px{k-1} C_y^T)^T \\
K_{k-1} &= (\CovXsY - A \Px{k-1} C_y^T)(\CovY - C_y \Px{k-1} C_y^T)^{-1}
\end{align}
\end{subequations}
\end{tcolorbox}

Here, $\ek{}$ is the part of the observation $\y{k}$ that is not predictable from past observation samples. $\ek{}$ is also known as the innovation, which is why this formulation is known as the innovation form. Notably, simply replacing $\ek{}$ in equation \ref{eq:predictor_box}a with its definition from equation \ref{eq:predictor_box}b (i.e., $\y{k} - C_y \x{k}$) yields the Kalman filter equation \ref{eq:Kalman_state_prediction}. After that replacement, this formulation is known as the predictor form. Hereafter, for simplicity, we refer to both of these closely related formulations (innovation and predictor forms) as the predictor form.

Equation \ref{eq:predictor_box_covariances}a defines the covariance of the Kalman predicted state (i.e., $\x{k}$) itself, which is different from the error covariance of the predicted state (i.e., $\Pxerr{k|k-1}$). The relation of these two covariances can be derived by taking covariance from the relation between the underlying entities \citep{vanoverscheeSubspaceIdentificationLinear1996}:
\begin{subequations}
\begin{equation}
   \xs{k} = \x{k} + (\xs{k} - \x{k}) \\ 
\end{equation}
\begin{equation}
   \CovXs = \Px{k} + \Pxerr{k|k-1}
\end{equation}
\end{subequations}
where we have used the fact that the Kalman prediction error ($\xs{k} - \x{k}$) is orthogonal to Kalman predicted state ($\x{k}$). Equation \ref{eq:predictor_box_covariances}b is obtained by taking covariance from equation \ref{eq:predictor_box}b. Equation \ref{eq:predictor_box_covariances}c is an equivalent formulation of the Riccati equation \ref{eq:Kalman_P_prediction}, related via equation \ref{eq:stochastic_box_covariances}. Finally, equation \ref{eq:predictor_box_covariances}d is an alternative equivalent formulation for the Kalman gain equation \ref{eq:Kalman_K_def}.

While both the stochastic and predictor forms generate the same second-order statistics for the observations $\y{k}$, they use different model parameters. It is straightforward to find the predictor form parameters given the stochastic form parameters by simply computing the Kalman filter parameters for the stochastic model (see equations \ref{eq:Kalman_gain_defs}-\ref{eq:Kalman_P}). This conversion is indeed unique (within a similarity transform; see Appendix \ref{app:similarity_transforms}) because each model has a specific unique Kalman filter associated with it.

The opposite conversion, from predictor form to stochastic form, is not unique and has an infinite number of solutions, even beyond similarity transforms. This is because the stochastic form is a redundant representation with more parameters than needed to describe the second-order statistics of the observations $\y{k}$ \citep{vanoverscheeSubspaceIdentificationLinear1996,katayamaSubspaceMethodsSystem2006}. The family of solutions for this conversion is given by Faurre's theorem \citep{vanoverscheeSubspaceIdentificationLinear1996}.

\textbf{Faurre's Theorem:} 
\label{app:faurres_theorem}
The set of all state covariance matrices $\CovXs$ that generate the same output covariance statistics for $\y{k}$ is a closed, convex, and bounded set characterized by the inequality:
\begin{equation}
   \Px{} \leq \CovXs \leq \PxRev{}^{-1}
\end{equation}
where:
\begin{itemize}
    \item $\Px{}$ is the unique solution to the forward Riccati equation (equation \ref{eq:predictor_box_covariances}c),
    \item $\PxRev{}$ is the unique solution to the backward Riccati equation (see \citet{vanoverscheeSubspaceIdentificationLinear1996}),
    \item $\CovXs$ is the state covariance matrix for the stochastic form.
\end{itemize}

For every $\CovXs$ satisfying this inequality, the noise covariances for the stochastic form can be constructed by replacing $\CovXs$ in equation \ref{eq:stochastic_box_covariances}.

Thus, there are infinitely many stochastic models (with different $Q$, $R$, $S$) that generate the same second-order statistics for $\y{k}$, all parameterized by the choice of $\CovXs$ within the bounds above. 

The redundancy of the stochastic form in terms of model parameters can also be confirmed by simply counting the number of parameters for stochastic and predictor forms. The stochastic and predictor forms can be summarized with the set of parameters $\{A, C_y, Q, R, S\}$ and $\{A, C_y, K, \Sigma_e\}$, respectively. The $A$ and $C_y$ are shared between them, but the noises are described with $(n_x+n_y)(n_x+n_y+1)/2 = n_x^2/2 + n_x/2 + n_x n_y + n_y^2/2 + n_y/2$ (for $Q, R, S$) versus $n_x n_y + n_y^2/2 + n_y/2$ (for $K, \Sigma_e$) independent parameters (i.e., not counting complex conjugate terms), for stochastic versus predictor forms, respectively. As such, the stochastic form uses $n_x(n_x+1)/2$ more parameters to describe the same $\y{k}$.

Critically, as far as the time series $\y{k}$ on its own is concerned, all stochastic representations of the model are equivalent. A key insight presented in this work however is that this is no longer the case in the PSID setting, where a second time series $\z{k}$ is also measured during modeling. Before discussing that however, we will need to also review Kalman smoothing.

\subsection{Backward stochastic model}
\label{sec:appendix_note_backward_stochastic_model}

Equivalent to the stochastic form representation of a model (see Appendix \ref{app:stochastic_vs_predictor}), one can also describe the same second order statistics of the observations in terms of a backward stochastic model where the direction of time is reversed \citep{vanoverscheeSubspaceIdentificationLinear1996}. Specifically, this formulation, which is repeated below, is referred to as the backward stochastic model:

\begin{tcolorbox}[title=The backward stochastic form, halign title=center]
    \centering
    \begin{subequations}
    \label{eq:backward_stochastic_box}
    \begin{align}
    \xb{k-1} &= A^T \xb{k} + \wbk{} \\
    \y{k} &= \CovXsY^T \xb{k} + \vbk{} \\
    \mathbb{E}\left(\begin{bmatrix} \wb{p} \\ \vb{p} \end{bmatrix} \begin{bmatrix} \wb{q} \\ \vb{q} \end{bmatrix}^T\right) &= \begin{pmatrix} Q^b & S^b \\ (S^b)^T & R^b \end{pmatrix} \delta_{pq}
    \end{align}
    \end{subequations}
    \begin{subequations}
    \label{eq:backward_stochastic_box_covariances}
    \begin{align}
    \mathbb{E}[\xb{k} (\xb{k})^T] &\triangleq (\CovXs)^{-1} = A^T (\CovXs)^{-1} A + Q^{b}, \\
    \mathbb{E}[\y{k} \y{k}^T] &\triangleq \CovY = \CovXsY^T (\CovXs)^{-1} \CovXsY + R^{b}, \\
    \mathbb{E}[\xb{k-1} \y{k}^T] &\triangleq (C_y)^T = A^T (\CovXs)^{-1} \CovXsY + S^{b}.
    \end{align}
    \end{subequations}
\end{tcolorbox}
    
Here, the latent state of the backward model $\xb{k}$ is related to that of the forward model, i.e., $\xs{k}$, by the following relationship \citep{vanoverscheeSubspaceIdentificationLinear1996}:
\begin{equation}
    \label{eq:backward_state_relationship}
    \xb{k} \triangleq \CovXs^{-1} \xs{k+1}
\end{equation}

Additional derivations for the other relations between the backward and forward stochastic models are provided in \citet{vanoverscheeSubspaceIdentificationLinear1996}. What we need to add here is the readout equation for the secondary signal $\z{k}$ in the backward model. Before we derive this --- similar to how the primary readout is derived in \citet{vanoverscheeSubspaceIdentificationLinear1996} --- we will recall the readout equation for the secondary signal $\z{k}$ (equation \ref{eq:stochastic_form}) in the forward stochastic model:
\begin{equation}
    \label{eq:secondary_readout}
    \zk{} = C_z \xs{k} + \epsk{} 
    .
\end{equation}
 
We will also need to compute the cross-covariance between the secondary signal $\z{k}$ and the forward latent state $\xs{k+1}$, denoted by $\CovXsZ$, as follows:
\begin{subequations}
    \begin{align}
        \label{eq:secondary_cross_covariance}
        \CovXsZ \triangleq \mathbb{E}[\xs{k+1} \z{k}^T] &= \mathbb{E}[(A \xs{k} + \wk{}) (C_z \xs{k} + \epsk{})^T] \\
        &= A \CovXs C_z^T + S_{xz}
    \end{align}
\end{subequations}
 
where $S_{xz} \triangleq \mathbb{E}[\wk{}\veps{}_k^T]$. Finally, we denote the minimum variance estimate of one random variable given the other as $\Pi(.|.)$. 

We can then derive the readout equation for the secondary signal $\z{k}$ in the backward model as follows:
\begin{subequations}
\begin{align}
    \z{k} &= \Pi(\z{k} \mid \xs{k+1}) + (\z{k} - \Pi(\z{k} \mid \xs{k+1})) \\
          &= \mathbb{E}[\z{k} (\xs{k+1})^T](\mathbb{E}[\xs{k+1}(\xs{k+1})^T])^{-1}\xs{k+1} + (\z{k} - \Pi(\z{k} \mid \xs{k+1})) \\
          &= \mathbb{E}[(C_z \xs{k} + \epsk{})((\xs{k})^T A^T + \wk{}^T)] \, \CovXs^{-1} \xs{k+1} + (\z{k} - \Pi(\z{k} \mid \xs{k+1})) \\
          &= (C_z \CovXs A^T + S_{xz}^T) \, \CovXs^{-1} \, \xs{k+1} + (\z{k} - \Pi(\z{k} \mid \xs{k+1})) \\
          &= \CovXsZ^T \xb{k} + \epsbk{}
    \label{eq:backward_output_derivation}
\end{align}
\end{subequations}
where $\epsbk{} \triangleq \z{k} - \Pi(\z{k} \mid \xs{k+1})$. Notably, because both $\vbk{} = \y{k} - \Pi(\y{k} \mid \xs{k+1})$ and $\epsbk{} = \z{k} - \Pi(\z{k} \mid \xs{k+1})$ are residuals of time-$k$ signals after projecting onto $\xs{k+1}$, both contain the backward state-transition error from $\xs{k+1}$ to $\xs{k}$ (i.e., $\wbk{}$). Consequently, even when the forward secondary noise $\epsk{}$ is uncorrelated with $\wk{}$ and $\vk{}$ ($S_{xz} = 0$ and $S_{yz} \triangleq \mathbb{E}[\vk{}\epsk{}^T] = 0$), the backward secondary noise $\epsbk{}$ is correlated with both $\wbk{}$ and $\vbk{}$, with covariances obtained analogously to equation~\ref{eq:backward_stochastic_box_covariances}:
\begin{subequations}
\label{eq:backward_z_noise_covariances}
\begin{align}
    \mathbb{E}[\z{k} \z{k}^T] &\triangleq \Sigma_z = C_z \CovXs C_z^T + R_z = \CovXsZ^T (\CovXs)^{-1} \CovXsZ + R_z^{b}, \\
    \mathbb{E}[\xb{k-1} \z{k}^T] &\triangleq (C_z)^T = A^T (\CovXs)^{-1} \CovXsZ + S_{xz}^{b}, \\
    \mathbb{E}[\y{k} \z{k}^T] &\triangleq \Sigma_{yz} = C_y \CovXs C_z^T + S_{yz} = \CovXsY^T (\CovXs)^{-1} \CovXsZ + S_{yz}^{b},
\end{align}
\end{subequations}
where $R_z^b \triangleq \mathbb{E}[\epsbk{}(\epsbk{})^T]$, $S_{xz}^b \triangleq \mathbb{E}[\wbk{}(\epsbk{})^T]$, and $S_{yz}^b \triangleq \mathbb{E}[\vbk{}(\epsbk{})^T]$.

For simplicity in presenting metrics for the learning of the backward model parameters in Appendix \ref{sec:appendix_note_alternative_smoothing}, we will denote each parameter of the backward stochastic model as the same symbol as in the forward stochastic model, but in curly braces with a \textit{bw} subscript:

\begin{subequations}
    \begin{alignat}{3}
        \label{eq:backward_parameters}
        \{A\}_{bw} &\triangleq A^T, \qquad & 
        \{C_y\}_{bw} &\triangleq \CovXsY^T, \qquad & 
        \{C_z\}_{bw} &\triangleq \CovXsZ^T, \\
        \{\CovXsY\}_{bw} &\triangleq C_y^T, \qquad & 
        \{\CovY\}_{bw} &\triangleq \CovY, \qquad & 
        \{S_{yz}\}_{bw} &\triangleq S_{yz}^b,
    \end{alignat}
\end{subequations}

and the Kalman gain parameters $\{K\}_{bw}$, $\{K_f\}_{bw}$, and $\{K_v\}_{bw}$ are computed per equation \ref{eq:Kalman_gain_defs}, but based on the above backwards parameters. Because the backward measurement noises $\vbk{}$ and $\epsbk{}$ have non-zero cross-covariance $S_{yz}^b$ (equation~\ref{eq:backward_z_noise_covariances}c), the cross-covariance between the backward prediction residuals $\ztilde{k|k+1} = \{C_z\}_{bw}\xtilde{k|k+1}^b + \epsbk{}$ and $\ytilde{k|k+1} = \{C_y\}_{bw}\xtilde{k|k+1}^b + \vbk{}$ includes $(S_{yz}^b)^T$, so the effective backward filtering gain (learned via equation~\ref{eq:CzKf_solution}, Theorem~\ref{theorem:optimal_z_filt_given_parameters}) is given by:
\begin{equation}
    \label{eq:backward_czkf_effective}
    \{C_z K_f\}_{bw} \triangleq \mathbb{E}\!\left[\ztilde{k|k+1} \ytilde{k|k+1}^T\right] (\{\CovE\}_{bw})^{-1} = \{C_z\}_{bw} \{K_f\}_{bw} + (S_{yz}^b)^T (\{\CovE\}_{bw})^{-1},
\end{equation}
which, if $S_{xz} = 0$ and $S_{yz} = 0$ (so that $(S_{yz}^b)^T = C_z \CovXs S^b$), simplifies to $C_z \CovXs (\{A\}_{bw}\{K_f\}_{bw} + \{K_v\}_{bw}) = C_z \CovXs \{K\}_{bw} = \{C_z\}_{bw}\{A\}_{bw}^{-1}\{K\}_{bw}$.

\subsection{Kalman smoother}
\label{app:kalman_smoother}

Kalman smoothing provides the optimal estimate of the latent state $\xs{k}$ at time $k$ given \textit{all} observations up to the final time $N$, i.e., $\xh{k|N}$. This is in contrast to the Kalman filter, which provides the optimal estimate of $\xs{k}$ at time $k$ given observations up to $k$ ($\xh{k|k}$), and Kalman prediction, which estimates the next state $\xs{k+1}$ given observations up to $k$ ($\xh{k+1|k}$). One widely used formulation for smoothing is the Rauch-Tung-Striebel (RTS) smoother, which we describe below.

\paragraph{RTS Smoother (Rauch-Tung-Striebel)}
In the RTS smoother \citep{rauchMaximumLikelihoodEstimates1965}, after the Kalman filter runs in the forward direction, a second estimation step runs in the reverse time direction on the data to update the Kalman filter state estimations based on all the observed future data. The backward estimation is also recursive and can be formulated as follows:
\begin{subequations}
\label{eq:RTS_smoother}
\begin{align}
    L_k &= \Pxerr{k|k} A^T (\Pxerr{k+1|k})^{-1} \\
    \Pxerr{k|N} &= \Pxerr{k|k} + L_k (\Pxerr{k+1|N} - \Pxerr{k+1|k}) L_k^T \\
    \xh{k|N} &= \xh{k|k} + L_k (\xh{k+1|N} - A \xh{k|k})
\end{align}
\end{subequations}
where $\xh{k|N}$ and $\Pxerr{k|N}$ are the smoothed state estimate and covariance, respectively. Note that the ``initial'' state of this reverse estimation, i.e., $\xh{N|N}$, is the last filtered state from the forward pass so it is known when the backwards estimation starts. Note also that equation~\ref{eq:RTS_smoother} assumes uncorrelated state and observation noises ($S = 0$, so $K_v = 0$ and $\xh{k+1|k} = A \xh{k|k}$); in the general case where $S \neq 0$, the error cross-covariance between $\xh{k|k}$ and $\xh{k+1|k}$ is $\Pxerr{k|k} A^T - K_f S^T = \Pxerr{k|k} (A - S R^{-1} C_y)^T$, so the smoother gain becomes $L_k = (\Pxerr{k|k} A^T - K_f S^T)(\Pxerr{k+1|k})^{-1}$ and $A \xh{k|k}$ in equation~\ref{eq:RTS_smoother}c is replaced by $\xh{k+1|k}$ from equation~\ref{eq:Kalman_state_prediction} \citep{andersonOptimalFiltering2012}, i.e.:
\begin{subequations}
\label{eq:RTS_smoother_general}
\begin{align}
    L_k &= (\Pxerr{k|k} A^T - K_f S^T) (\Pxerr{k+1|k})^{-1} \\
    \Pxerr{k|N} &= \Pxerr{k|k} + L_k (\Pxerr{k+1|N} - \Pxerr{k+1|k}) L_k^T \\
    \xh{k|N} &= \xh{k|k} + L_k (\xh{k+1|N} - \xh{k+1|k})
\end{align}
\end{subequations}

A useful interpretation of the RTS smoother is that the smoothed state is a weighted average of the forward (filtered) and backward (smoothed) estimates:
\begin{equation}
    \label{eq:RTS_smoother_final_state}
    \xh{k|N} = (I - L_k A) \xh{k|k} + L_k \xh{k+1|N}
\end{equation}

Importantly, the backward recursive steps in the RTS formulation (equation \ref{eq:RTS_smoother}c) look like a filter, except they are not applied on observed data, $\y{k}$; rather, they are applied on the Kalman filter states, $\xh{k|k}$, which are the pseudo-observations of this backward filter. Is it possible to reformulate the Kalman smoothing problem as a forward and backward filtering problem where both filters are applied on the observed data, $\y{k}$? The answer is yes \citep{fraserOptimumLinearSmoother1969}.

\paragraph{Forward-backward (two-filter) smoother}

The same smoothed state estimates as the RTS smoother can also be obtained by combining a forward filter with a backward filter, in an approach called the two-filter or forward-backward smoother \citep{fraserOptimumLinearSmoother1969, kitagawaNoteRelationBalenzelas2023}. Importantly, the backward filter here is not the same as the backward recursion in the RTS smoother: it uses different state and covariance variables, which we denote with a superscript $b$.

\paragraph{Backward filter} As in the RTS formulation, the forward filter is a Kalman filter. The backward filter proceeds from $N$ to $1$ and is defined as follows:

\subparagraph{Initial condition:}
\begin{equation}
\label{eq:two-filter_backwards_init}
   \xhb{N|N+1} = \vect{0}, \qquad P_{N|N+1}^b = 0
\end{equation}

\subparagraph{Update step:}
\begin{subequations}
\label{eq:backward_update}
\begin{align}
    \xhb{k|k} &= \xhb{k|k+1} + C_y^T R^{-1} \y{k} \\
    \label{eq:bw_pred_Pb}
    P_{k|k}^b &= P_{k|k+1}^b + C_y^T R^{-1} C_y
\end{align}
\end{subequations}

\subparagraph{Prediction step:}
\begin{subequations}
\label{eq:backward_prediction}
\begin{align}
    J_k &= P_{k|k}^b (P_{k|k}^b + Q^{-1})^{-1} \\
    \xhb{k-1|k} &= A^T (I - J_k) \xhb{k|k} \\
    \label{eq:bw_pred_Ppb}
    P_{k-1|k}^b &= A^T (I - J_k) P_{k|k}^b A
\end{align}
\end{subequations}
Note that this formulation from \citep{kitagawaNoteRelationBalenzelas2023} assumes that there is no cross-correlation between the state and observation noises (i.e., $S = 0$). 


\subparagraph{Forward-backward weighted average smoother}
After running both the forward (Kalman) and backward filters, the smoothed state and covariance at each time $k$ can be computed as a weighted average:
\begin{subequations}
\label{eq:forward_backward_smoother}
\begin{align}
    \Pxerr{k|N} &= \left( \Pxerr{k|k}^{-1} + P_{k|k+1}^b \right)^{-1} \\
    \xh{k|N} &= \Pxerr{k|N} \Pxerr{k|k}^{-1} \xh{k|k} + \Pxerr{k|N} \xhb{k|k+1}
\end{align}
\end{subequations}
where $\xhb{k|k+1}$ and $P_{k|k+1}^b$ are the backward filter state and covariance, and $\xh{k|k}$ and $\Pxerr{k|k}$ are the forward (Kalman) filter state and covariance. Note that the backward filter is distinct from the RTS smoother variables, but yields the same optimal smoothed estimate $\xh{k|N}$.

Also note that although we use the notation $P_{k|k+1}^b$, this quantity is not the covariance of any quantity, rather it is the \textit{inverse} covariance of the backward filter, which is why it is initialized with $\vect{0}$ in equation \ref{eq:two-filter_backwards_init}. This alternative formulation for a Kalman filter that is based on inverse covariances is known as the \textit{information filter} \citep{andersonOptimalFiltering2012}. Nevertheless, unlike in the RTS formulation, in the two-filter formulation, the backward pass is applied to the observations, just like the forward pass. Finally, it is also worth noting that the backward filter in the forward-backward smoother formulation is different from the filter associated with the backward stochastic model \citep{vanoverscheeSubspaceIdentificationLinear1996} that is equivalent to equation \ref{eq:stochastic_form} (i.e., the backward system is a different model).

The forward-backward smoother formulation is notable because it is closely related to the method we develop in this work. Briefly, in the forward-backward smoother literature, the backward filter parameters are based on the state-space model parameters (as shown in equations \ref{eq:backward_update}-\ref{eq:backward_prediction}). In contrast, in this work, we learn both the forward and backward filter parameters from the data.

\subsubsection{Steady-state two-filter Kalman smoother}
\label{app:kalman_smoother_steady_state}
It is helpful for our discussion in Appendix \ref{app:PSID_with_smoothing_vs_Kalman_smoother} to establish the steady-state behavior, i.e., not close to the beginning or end of the data, for the Kalman smoother. We will do so based on the two-filter formulation in equations~\ref{eq:two-filter_backwards_init}-\ref{eq:forward_backward_smoother}.

For the forward filter, which is the standard Kalman filter, the steady-state behavior is given in equation \ref{eq:Kalman_P_steady_state}.

To describe the backward filter, we next find the steady-state values for $P_{k|k+1}^b$ and $P_{k|k}^b$, which we denote as $P^b_p$ and $P^b$, respectively. Substituting the definitions of terms from other equations into equation \ref{eq:bw_pred_Ppb}, we get
\begin{align}
    P_{k-1|k-1}^b &= P_{k-1|k}^b + C_y^T R^{-1} C_y \\
    P_{k-1|k-1}^b &= A^T (I - J_k) P_{k|k}^b A + C_y^T R^{-1} C_y \\
    P_{k-1|k-1}^b &= A^T (I - P_{k|k}^b (P_{k|k}^b + Q^{-1})^{-1}) P_{k|k}^b A + C_y^T R^{-1} C_y.
\end{align}
Substituting $P_{k-1|k-1}^b$ and $P_{k|k}^b$ with $P^b$, we get
\begin{align}
    \label{eq:bw_pred_Pb_riccati}
    P^b &= A^T (I - P^b (P^b + Q^{-1})^{-1}) P^b A + C_y^T R^{-1} C_y \\
    &= A^T P^b A - A^T P^b (P^b + Q^{-1})^{-1} P^b A + C_y^T R^{-1} C_y.
\end{align}

Equation \ref{eq:bw_pred_Pb_riccati} is a discrete-time Riccati equation, which has a solution under the usual conditions. Based on equation \ref{eq:bw_pred_Ppb}, we can also write the steady-state expression for $P^b_p$ in terms of $P^b$ as

\begin{align}
    P^b_p &= A^T (I - J) P^b A \\
    &= A^T (I - P^b (P^b + Q^{-1})^{-1}) P^b A,
\end{align}
where $J \triangleq P^b (P^b + Q^{-1})^{-1}$ is the steady-state value of $J_k$.

The above gives the steady-state (far from the beginning) behavior for the forward and backward filters in the two-filter Kalman smoother. Replacing these values into equation \ref{eq:forward_backward_smoother} gives
\begin{subequations}
\label{eq:forward_backward_smoother_steady_state}
\begin{align}
    P_s &= \left( P^{-1} + P^b_p \right)^{-1} \\
    \xh{k|N} &= P_s P^{-1} \xh{k|k} + P_s \xhb{k|k+1}.
\end{align}
\end{subequations}
This means that after convergence in each direction, i.e., when we are not very close to the beginning or end of the data, the optimal Kalman smoothed state is a weighted average, \textit{with a fixed weight}, of the states of a forward and a backward Kalman filter. In Appendix \ref{app:PSID_with_smoothing_vs_Kalman_smoother}, we explain how our PSID with smoothing training leverages this steady-state behavior for learning.

\subsection{Similarity transforms and equivalent models beyond them}
\label{app:similarity_transforms}
Latent state space models are a fundamentally redundant representation, in the sense that one could write infinitely many different state space equations like equation \ref{eq:stochastic_form} that have different parameters but are equivalent and describe the exact same second order statistics for observation time series $\y{k}$ and $\z{k}$ \citep{vanoverscheeSubspaceIdentificationLinear1996,katayamaSubspaceMethodsSystem2006}.

Since the latent state $\x{k}$ is by definition not measured and does not correspond to any physical quantity all latent state space models that describe the statistics of the observed data (e.g., $\y{k}$) are equally valid, regardless of their exact latent state. In the one-signal setting, only $\y{k}$ is observed and thus all models that describe the same second-order statistics of $\y{k}$ (per Faurre's theorem) are equally valid. In the two-signal setting of PSID, only models are equally valid that further produce the same cross-correlative statistics for the two signals, which would mean that they yield similar conditional probability for $\z{k}$ given $\y{1:N}$. As we show in this work, this allows us to narrow down the parameter space and find models that are optimal in the prediction of $\z{k}$ using $\y{k}$.

\subsection{System identification and internal versus external characteristics of the model}
\label{app:system_identification}
System identification or model fitting is the problem of finding a set of model parameters that represent given training data well. As explained in Appendix \ref{app:stochastic_vs_predictor}, certain model representations are more redundant than others, meaning that there are more ways to describe the same data statistics using them. Specifically, the stochastic form latent state space model (equation \ref{eq:stochastic_box}) is a redundant representation, with infinitely many sets of $\{Q,R,S\}$ parameters giving the same second order statistics of $\y{k}$ (see Faurre's theorem). For this reason, the $\{Q,R,S\}$ parameters are not uniquely identifiable regardless of the method used for learning the model and the available training data. In other words, these parameters are internal characteristics of the stochastic form model and thus do not have a one-to-one manifestation on any measurable property of the system \citep{katayamaSubspaceMethodsSystem2006}. In contrast, the Kalman predictor that is optimal for any stable Gaussian random process $\y{k}$ can be uniquely estimated, which is why the predictor form parameters are all external characteristics of the system and are thus uniquely identifiable (within a similarity transform).

Examples of uniquely identifiable (within a similarity transform) model parameters include $\CovY$, $\Sigma_e$, $K$, $C_y$, and $A$. Notably, unlike the total Kalman gain $K$, its components $K_f$ and $K_v$ (equation \ref{eq:Kalman_K_def}) are \textit{not} uniquely identifiable. This has an important ramification for Kalman prediction versus Kalman filtering. While the Kalman prediction (\ref{eq:Kalman_state_prediction}) only relies on uniquely identifiable parameters (i.e., $\{A, C_y, K\}$), the update step needed for Kalman filtering (\ref{eq:Kalman_state_update}) relies on $K_f$, which is not uniquely identifiable. This means that given time series ${\y{k}}$ from a system with latent states, the optimal Kalman predictor is uniquely identifiable, whereas there are infinitely many Kalman filters associated with that unique Kalman predictor that are equivalent in terms of how they describe $\y{k}$. This is also intuitively clear: when only $\y{k}$ is observed, estimating $\y{k}$ itself given observations up to $k$ (filtering) or $N$ (smoothing) is trivial because $\y{k}$ is already observed (yielding zero error without a filter), while the unobserved denoised component $C_y \xs{k}$ depends on the internal split between state uncertainty and observation noise $\vk{}$, which is not uniquely determined by the statistics of $\y{}$ alone (per Faurre's theorem). We emphasize that this triviality of estimating the observed signal and the non-identifiability of an optimal filter/smoother hold only for systems with \textit{latent} states, not those with directly measurable states. 

The above is only true when only one time series is available. In the PSID setting, where a second time series $\z{k}$ is available, the joint second order statistics of the two time series are the objective of identification, and this expanded scope disambiguates the identification problem compared with the one-signal cases. In the PSID setting, we further assume that the secondary signal is only measured during training, and only the primary signal is measured during inference. In this setting, non-trivial filtering and smoothing problems can be defined as follows: the optimal filtering is the best estimate of $\z{k}$ given all samples of $\y{k}$ up to $k$. The optimal smoothing is the best estimate of $\z{k}$ given all samples of $\y{k}$ up to $N$. In other words, in the PSID setting, the presence of a secondary time series $\z{k}$ during system identification creates a non-trivial filtering and smoothing problem for that secondary time series. As we will show here, this means that otherwise unidentifiable parameters such as $K_f$ become partially identifiable (to the extent that they are related to $\z{k}$). 

\subsection{PSID}
\label{app:psid_main}

Preferential Subspace Identification (PSID) is a system identification method designed to model the dynamics of two time series, $\yk{} \in \mathbb{R}^{n_y}$ and $\zk{} \in \mathbb{R}^{n_z}$, the latter of which is not expected to be measured during inference. A key use-case for PSID is modeling neural-behavioral data for use in brain-machine interfaces, where the behavior signal is often a target for decoding and is not measured during inference. However, the method is general and can be applied to any pair of time series.

The key insight of PSID is to identify the dynamics of the primary signal $\yk{}$ while dissociating dynamics that are relevant to the secondary signal $\zk{}$ from those that are unrelated to $\zk{}$. PSID further prioritizes learning the dynamics that are shared between the two time series.

PSID operates in two stages. In the first stage, dynamics that are shared between the two time series are extracted via a projection of future behavior $\z{k}$ onto corresponding past neural activity $\y{k}$. In the second stage, any residual dynamics in neural activity that are not explained by the latent states extracted in the first stage are explained using additional latent states. The second stage identifies these additional states by projecting future residual activity onto past neural activity.

In the first stage, a pre-specified number of latent states, denoted by $n_1$, are extracted. In the second stage, an additional pre-specified number of latent states, denoted by $n_x - n_1$, are extracted. After all parameters are learned, the overall model takes the form of equation \ref{eq:model_psid}, which is equivalent to equation \ref{eq:stochastic_form}.

\begin{equation}
   \label{eq:model_psid}
   \left\{
   \begin{array}{cccccc}
       \begin{bmatrix} \xknextsup{1} \\ \xknextsup{2} \end{bmatrix} &=& 
       \begin{bmatrix} A_{11} & A_{12} \\ A_{21} & A_{22} \end{bmatrix} &
       \begin{bmatrix} \xksup{1} \\ \xksup{2} \end{bmatrix} &+&
       \begin{bmatrix} \wksup{1} \\ \wksup{2} \end{bmatrix}
       \\[1em]
       \yk &=& 
       \begin{bmatrix} C_y^{(1)} & C_y^{(2)} \end{bmatrix} &
       \begin{bmatrix} \xksup{1} \\ \xksup{2} \end{bmatrix} &+&
       \vk
       \\[1em]
       \zk &=& 
       \begin{bmatrix} C_z^{(1)} & C_z^{(2)} \end{bmatrix} &
       \begin{bmatrix} \xksup{1} \\ \xksup{2} \end{bmatrix} &+&
       \epsk
   \end{array}
   \right.
\end{equation}

Once the PSID model parameters are learned, at inference time, a Kalman filter per equation \ref{eq:Kalman_state_prediction} can be used to extract the latent states from the neural activity and in turn predict behavior from the latent states. The latent states can simply be multiplied by the parameter $C_z$ to obtain behavior predictions:
\begin{equation}
   \label{eq:z_prediction}
   \zh{k} = C_z \xh{k}. 
\end{equation}

\subsubsection{One-step-ahead prediction versus filtering versus smoothing in the PSID setting}
\label{app:psid_filtering_vs_smoothing}

As described in Appendix \ref{app:system_identification}, not all model parameters are uniquely identifiable, because for some of them, there are infinitely many equivalent solutions. In the context of prediction, similar to one-signal system identification, all PSID parameters are uniquely identifiable. However, in the context of filtering in the PSID setting, there is a fundamental difference compared to the normal one-signal system identification. The difference is that, given the existence of the second time series $\z{k}$, and the fact that in the first stage of PSID we are optimizing for dynamics of $\y{k}$ that are relevant to that second time series, there is now a meaningful distinction between all the equivalent models (unlike in Appendix \ref{app:faurres_theorem}).

These alternative models correspond to different stochastic form models, each with their own Kalman filter and predictor. While the Kalman predictor parameter $K$ is uniquely identifiable even in the one-signal setting, the Kalman filter parameter $K_f$ is not uniquely identifiable (Appendix \ref{app:system_identification}). In other words, all alternative stochastic form models have the same $K$ (within a similarity transform), while they do not have the same $K_f$. Moreover, these models are not all identical in terms of behavior prediction. Unlike the one-signal setting, in the PSID setting, we can identify the model(s) that are most predictive of behavior because (during training) we have access to the secondary time series $\z{k}$. Indeed, the objective of the PSID algorithm is to optimize the prediction of this secondary time series. In the case of filtering and smoothing, the objective of the extended PSID algorithm we develop in this work is to estimate the secondary signal using the primary signal samples up to the same sample (filtering) or up to the final sample number $N$ (smoothing).

\subsubsection{The more general solution for \texorpdfstring{$C_z K_f$}{Cz Kf} in PSID with filtering}
\label{app:general_solution_for_czkf}

Here, we will first review the simpler approach explained in Section \ref{sec:extending_psid}, before explaining a more general version. As noted in Section \ref{sec:extending_psid}, the optimization that we want to solve is that of equation \ref{eq:filtering_optimization}. Replacing $\xh{k|k}$ from equation \ref{eq:Kalman_state_update} gives:

\begin{equation}
\label{eq:filtering_optimization_expanded}
\begin{array}{rl}
   & \arg\min_{K_f} \sum_{k} \| \zk{} - C_z \xh{k|k} \|_2^2 \\
   = & \arg\min_{K_f} \sum_{k} \| \zk{} - C_z (\xh{k|k-1} + K_f (\y{k} - C_y \xh{k|k-1})) \|_2^2 \\
   = & \arg\min_{K_f} \sum_{k} \| \zk{} - \zh{k|k-1} - C_z K_f (\y{k} - \yh{k|k-1}) \|_2^2 \\
   = & \arg\min_{K_f} \sum_{k} \| \ztilde{k|k-1} - C_z K_f \ytilde{k|k-1} \|_2^2 .
\end{array}
\end{equation}

As explained in Section \ref{sec:extending_psid}, learning $C_z K_f$ directly is sufficient as far as optimal filtered (i.e., $k|k$) estimation of $\zk{}$ from $\yk{}$ is of interest. As such, we can solve the optimization in equation \ref{eq:filtering_optimization_expanded} for $C_z K_f$ instead of $K_f$. Indeed, the linear minimum mean squared error estimate for this optimization has a closed-form solution that gives us the optimal $C_z K_f$ as follows:
\begin{equation}
\label{eq:CzKf_solution}
C_z K_f = \arg\min_{M} \| \Ztilde{} - M \Ytilde{} \|_F^2 = \Ztilde{} \Ytilde{}^T (\Ytilde{} \Ytilde{}^T)^{-1}
\end{equation}
where $\Ztilde{}$ and $\Ytilde{}$ are wide matrices, the columns of which consist of $\ztilde{k|k-1}$ and $\ytilde{k|k-1}$, respectively, for all training samples. 

One critical point is that the linear minimum mean squared estimate noted in the equation above may not be correct if $n_y > n_x$ and $n_z > n_x$, in the sense that it may have a rank larger than $n_x$, whereas we expect the rank of $C_z K_f$ to be at most equal to $n_x$, or more precisely at most $\min(n_x, n_y, n_z)$. Therefore, as noted in Section \ref{sec:extending_psid}, instead of using the linear minimum mean squared estimate, we use a reduced-rank regression (RRR) solution to enforce the rank of $C_z K_f$ to be at most $n_x$ (Figure \ref{fig:method}a).

Finally, we can use a more general version of equation \ref{eq:filtering_optimization_expanded} where we learn $\Gamma_z K_f$, where $\Gamma_z$ is the extended observability matrix for the pair $(C_z, A)$, instead of learning $C_z K_f$:

\begin{equation}
   \label{eq:filtering_optimization_expanded_observability}
   \begin{array}{rl}
      & \arg\min_{K_f} \sum_{k} \sum_{l=0}^{i-1} \| \z{k+l} - C_z A^l \xh{k|k} \|_2^2 \\
      = & \arg\min_{K_f} \sum_{k} \sum_{l=0}^{i-1} \| \z{k+l} - C_z (A^l\xh{k|k-1} + A^l K_f (\y{k} - C_y \xh{k|k-1})) \|_2^2 \\
      = & \arg\min_{K_f} \sum_{k} \sum_{l=0}^{i-1} \| \z{k+l} - \zh{k+l|k-1} - C_z A^l K_f (\y{k} - \yh{k|k-1}) \|_2^2 \\
      = & \arg\min_{K_f} \sum_{k} \sum_{l=0}^{i-1} \| \ztilde{k+l|k-1} - C_z A^l K_f \ytilde{k|k-1} \|_2^2 \\
      = & \arg\min_{K_f} \sum_{k} \| \underbrace{ \begin{bmatrix} \ztilde{k|k-1} \\ \ztilde{k+1|k-1} \\ \vdots \\ \ztilde{k+i-1|k-1} \end{bmatrix} }_{\triangleq \ztilde{k|k-1,i}} - \Gamma_z K_f \ytilde{k|k-1} \|_2^2 .
   \end{array}
\end{equation}
Here, $i$ is the PSID hyperparameter called the horizon \citep{saniModelingBehaviorallyRelevant2021}, and $\Gamma_z$, i.e., the extended observability matrix for the pair $(C_z, A)$, is defined as:
\begin{equation}
\label{eq:gamma_z}
\Gamma_z = \begin{bmatrix} C_z \\ C_z A \\ \vdots \\ C_z A^{i-1} \end{bmatrix}.
\end{equation}

This more general optimization can be converted to matrix form as

\begin{equation}
\label{eq:GammazKf_solution}
\Gamma_z K_f = \arg\min_{M} \| \Ztilde{0:i} - M \Ytilde{} \|_F^2 = \Ztilde{0:i} \Ytilde{}^T (\Ytilde{} \Ytilde{}^T)^{-1}
\end{equation}
where $\Ztilde{0:i}$ and $\Ytilde{}$ are wide matrices, with $\Ytilde{}$ defined as in equation \ref{eq:CzKf_solution} and $\Ztilde{0:i}$ defined similarly with its columns consisting of the tall vector $\ztilde{k|k-1,i}$, for all training samples. In other words, block row number $l+1$ in $\Ztilde{0:i}$, which we denote as $\Ztilde{l:l+1}$, consists of samples of $\ztilde{k+l|k-1}$ in its columns. Note that here, both $\Ztilde{0:i}$ and $\Ytilde{}$ would have $N-i+1$ columns, since we can't form $\ztilde{k|k-1,i}$ for the last $i-1$ samples of the training data.

Of note, in equations \ref{eq:filtering_optimization_expanded_observability} and \ref{eq:GammazKf_solution}, writing the $l \ge 1$ terms as $C_z A^l \xh{k|k}$ omits the correlated process-noise update $\wh{k|k} = K_v \ytilde{k|k-1}$ from equation \ref{eq:Kalman_state_prediction} (whereas for $l = 0$, $\xh{k|k}$ has no $\wh{k|k}$ term). Consequently, when $S \neq 0$ (so $K_v \neq 0$), the right-hand side of equation \ref{eq:GammazKf_solution} is not strictly $\Gamma_z K_f$: while its first ($l = 0$) block row is always $C_z K_f$, each $l \ge 1$ block row converges to $C_z A^l K_f + C_z A^{l-1} K_v = C_z A^{l-1} K$ (Theorem \ref{theorem:optimal_z_forward_pred_given_parameters}), which reduces to $C_z A^l K_f$ (making the full matrix equal $\Gamma_z K_f$) when $S = 0$. Crucially, this difference in the $l \ge 1$ rows does not require assuming $S = 0$ for our method, because filtering and smoothing of $\z{k}$ only require the first ($l = 0$) block row $C_z K_f$, which has no $K_v$ term and is recovered for any $S$ (equations \ref{eq:filtering_optimization_expanded_RRR} and \ref{eq:CzKf_solution}). Rather, the extra $C_z A^{l-1} K_v$ term in the $l \ge 1$ rows is only relevant if one seeks to identify the full $K_f$ matrix itself when $n_z < n_x$ (Appendix \ref{app:exact_solution_for_kf}): because the $l \ge 1$ block rows equal $C_z A^{l-1} K$ and thus depend only on the predictor-form parameters $(C_z, A, K)$, future lags $l \ge 1$ carry no information about $K_f$ separately from $K = A K_f + K_v$ when $S$ is unconstrained, so recovering $K_f$ via $\Gamma_z^{\dagger}$ when $n_z < n_x$ requires $S = 0$.

Rather than using the unconstrained solution given in equation \ref{eq:GammazKf_solution} for illustration, when $S = 0$ we can solve for $\Gamma_z K_f$ using RRR as before to enforce the rank constraint, and then take the first $n_z$ rows of the learned $\Gamma_z K_f$ as the final learned $C_z K_f$. This more general approach has the benefit that with a large enough $i$, the rank of $\Gamma_z K_f$ is not limited by $n_z$, but rather can be as large as $\min(n_x, n_y)$, accommodating the full rank of $K_f$, the identification of which we will discuss next in Appendix \ref{app:exact_solution_for_kf}.

\subsubsection{Formal proofs for PSID with filtering}
\label{app:proof_PSID_with_filtering}
In our results (Figure \ref{fig:decoding_performance}b), we empirically validated that PSID with filtering reaches the performance of ideal filtering (i.e., with true model parameters). Here, we provide a formal proof that the filtered estimates given in PSID with filtering are optimal in the sense of being the \textit{linear} minimum variance unbiased estimates of the secondary signal $\zk{}$, given the primary signal observations $\y{0}, \y{1}, \ldots, \y{k}$. Moreover, since for jointly Gaussian variables the \textit{linear} minimum variance estimate coincides with the minimum variance estimate \citep{andersonOptimalFiltering2012}, if we assume that $\epsk{}$ and thus $\zk{}$ are Gaussian, then our estimates will also be the overall minimum variance estimates. However, we will not make that assumption to keep our definition of $\epsk{}$ general, as in \citep{saniModelingBehaviorallyRelevant2021}.

In our proofs, we will use the following lemmas:

\begin{lemma}
\label{lemma:linear_min_variance_estimate}
For random vectors $\veca{}$ and $\vecb{}$, with the mean and covariance
\begin{equation}
    \E{\abvec} \triangleq \muabvec, \quad \E{(\abvec - \muabvec)(\abvec - \muabvec)^T} \triangleq \begin{bmatrix}
        \Sigma_{aa} & \Sigma_{ab} \\ \Sigma_{ba} & \Sigma_{bb}
    \end{bmatrix},
\end{equation}
the linear minimum variance unbiased estimate of $\vecb{}$ given $\veca{}$ is:
\begin{equation}
\label{eq:linear_min_variance_estimate}
\ELin{\vecb{} | \veca{}} = \vmub{} + \Sigma_{ba} \Sigma_{aa}^{-1} (\veca{} - \vmua{}).
\end{equation}
\end{lemma}
If $\Sigma_{aa}$ is not invertible, $\Sigma_{ba} \Sigma_{aa}^{-1}$ is replaced with $\Sigma_{ba} \Sigma_{aa}^{\dagger} + \bar{\Sigma}$, for any $\bar{\Sigma}$ with $\bar{\Sigma}\Sigma_{aa}=\vect{0}$.

Lemma \ref{lemma:linear_min_variance_estimate} is proved in \cite{andersonOptimalFiltering2012} as \textit{Theorems 2.1 and 2.3 of Chapter 5}. The fact that the minimum variance unbiased estimator is the conditional mean is proved as \textit{Theorem 3.1 of Chapter 2} in \cite{andersonOptimalFiltering2012}.

\begin{lemma}
    \label{lemma:z_conditional_independence_given_x}
    Given the state-space model of equation \ref{eq:stochastic_form} and the associated Kalman filter equations \ref{eq:Kalman_state}-\ref{eq:Kalman_P_steady_state}, we have:
    \begin{equation}
        \label{eq:z_conditional_independence_given_x}
        \ELin{\xs{k} \mid \y{0} \dots \y{k-1}} = \ELin{\xs{k} \mid \xh{k|k-1}} = \xh{k|k-1}.
    \end{equation}
\end{lemma}
\begin{proof}
    The proof is evident based on the Kalman filter recursions. The linear minimum variance unbiased estimate on the left hand side (which also coincides with the conditional expectation $\E{\xs{k} \mid \y{0} \dots \y{k-1}}$ since $\xs{k}$ and $\y{0:k-1}$ are jointly Gaussian) is equal to $\xh{k|k-1}$, as defined by the Kalman filter recursions of equations \ref{eq:Kalman_state}. Defining the state prediction error as $\xtilde{k|k-1} \triangleq \xs{k} - \xh{k|k-1}$, replacing $\xs{k}=\xh{k|k-1}+\xtilde{k|k-1}$ in the middle term, and noticing that $\xtilde{k|k-1}$ is zero mean and orthogonal to the state estimate $\xh{k|k-1}$ gives $\ELin{\xs{k} \mid \xh{k|k-1}} = \ELin{\xh{k|k-1} \mid \xh{k|k-1}} = \xh{k|k-1}$ by Lemma \ref{lemma:linear_min_variance_estimate}. This completes the proof.
\end{proof}

Equipped with these Lemmas, we will first prove the relationship for the optimal one-step-ahead prediction of $\zk{}$ given past observations $\y{0}, \dots, \y{k-1}$:
\begin{theorem}
\label{theorem:optimal_z_pred_given_parameters}
Given the state-space model of equation \ref{eq:stochastic_form} and the associated Kalman filter equations \ref{eq:Kalman_state}-\ref{eq:Kalman_P_steady_state}, the linear minimum variance estimate of $\zk{}$ given past observations $\y{0}, \dots, \y{k-1}$ is given by 
\begin{equation}
    \zh{k|k-1} \triangleq \ELin{\zk{} \mid \y{0}, \dots, \y{k-1}} = \ELin{\zk{} \mid \xh{k|k-1}} = C_z \xh{k|k-1}.
\end{equation}
\end{theorem}

\begin{proof}
Replacing $\z{k}=C_z \xs{k} + \epsk{}$ gives
\begin{subequations}
\begin{align}
    \ELin{\zk{} \mid \y{0}, \dots, \y{k-1}} &= C_z \ELin{\xs{k} \mid \y{0}, \dots, \y{k-1}} + \ELin{\epsk{} \mid \y{0}, \dots, \y{k-1}} \\
    &= C_z \ELin{\xs{k} \mid \xh{k|k-1}} + \ELin{\epsk{} \mid \y{0}, \dots, \y{k-1}},
\end{align}
\end{subequations}
where we have used Lemma \ref{lemma:z_conditional_independence_given_x} to get the second line. Further, $\epsk{}$ is independent of all past observations and noises, thus its expected value is the same when conditioned on $\xh{k|k-1}$ instead of $\y{0}, \dots, \y{k-1}$, giving
\begin{subequations}
\begin{align}
    \label{eq:theorem_proof_first_line}
    \ELin{\zk{} \mid \y{0}, \dots, \y{k-1}} &= C_z \ELin{\xs{k} \mid \xh{k|k-1}} + \ELin{\epsk{} \mid \xh{k|k-1}} \\
    &= \ELin{C_z \xs{k} + \epsk{} \mid \xh{k|k-1}} = \ELin{\zk{} \mid \xh{k|k-1}}.
\end{align}
\end{subequations}
This proves the first equality in the theorem. Instead, using Lemma \ref{lemma:z_conditional_independence_given_x} on the first line of equation \ref{eq:theorem_proof_first_line}, and replacing  $\ELin{\epsk{} \mid \xh{k|k-1}}=\vect{0}$, we get the second equality, completing the proof.
\end{proof}

Equipped with Theorem \ref{theorem:optimal_z_pred_given_parameters}, we will next prove the relation for the optimal filtered estimation of $\zk{}$ (i.e., $\zh{k|k}$):

\begin{theorem}
\label{theorem:optimal_z_filt_given_parameters}
Given the state-space model of equation \ref{eq:stochastic_form} and the associated Kalman filter equations \ref{eq:Kalman_state}-\ref{eq:Kalman_P_steady_state}, the linear minimum variance unbiased prediction of $\zk{}$ given $\y{0} \dots \yk{}$ is given by 
\begin{equation}
\label{eq:optimal_zhat_filt}
\zh{k|k} = \zh{k|k-1} + \E{ \ztilde{k|k-1} \ytilde{k|k-1}^T } \E{ \ytilde{k|k-1} \ytilde{k|k-1}^T }^{-1} \ytilde{k|k-1}.
\end{equation}
\end{theorem}

\begin{proof}
Again, based on Lemma \ref{lemma:linear_min_variance_estimate}, the linear minimum variance unbiased estimate of $\zk{}$ given $\y{0} \dots \y{k}$ is given by
\begin{equation}
    \zh{k|k} = \ELin{\zk{} \mid \y{0} \dots \y{k-1}, \y{k}}.
\end{equation}
Writing $\y{k}$ as $C_y \xh{k|k-1} + \ytilde{k|k-1}$ (where $\xh{k|k-1}$ is a linear function of $\y{0} \dots \y{k-1}$), we have $\zh{k|k} = \ELin{\zk{} \mid \y{0} \dots \y{k-1}, \ytilde{k|k-1}}$. Given that the Kalman innovation $\ytilde{k|k-1}$ is uncorrelated with all past observations $\y{0} \dots \y{k-1}$ and states $\xh{k|k-1}$ \citep{katayamaSubspaceMethodsSystem2006}, \textit{Lemma 5.4} from \cite{katayamaSubspaceMethodsSystem2006} decomposes this joint projection into the sum of projections onto $\y{0} \dots \y{k-1}$ and $\ytilde{k|k-1}$:
\begin{equation}
    \zh{k|k} = \ELin{\zk{} \mid \y{0} \dots \y{k-1}} + \ELin{\zk{} \mid \ytilde{k|k-1}} = \ELin{\zk{} \mid \xh{k|k-1}} + \ELin{\zk{} \mid \ytilde{k|k-1}},
\end{equation}
where the second equality replaces $\ELin{\zk{} \mid \y{0} \dots \y{k-1}}$ with $\ELin{\zk{} \mid \xh{k|k-1}}$ by Theorem \ref{theorem:optimal_z_pred_given_parameters} (or equivalently, $\zh{k|k} = \ELin{\zk{} \mid \xh{k|k-1}, \ytilde{k|k-1}}$).
Substituting the first term from Theorem \ref{theorem:optimal_z_pred_given_parameters} and expanding $\z{k}$ in the second term gives
\begin{equation}
    \zh{k|k} = \zh{k|k-1} + \ELin{ (C_z \xh{k|k-1} + \ztilde{k|k-1}) \mid \ytilde{k|k-1}}.
\end{equation}
Again, given that the innovation $\ytilde{k|k-1}$ is uncorrelated with the latent state estimate $\xh{k|k-1}$, we get
\begin{subequations}
\begin{align}
    \zh{k|k} &= \zh{k|k-1} + \ELin{ \ztilde{k|k-1} \mid \ytilde{k|k-1}} \\
    &= \zh{k|k-1} + \E{ \ztilde{k|k-1} \ytilde{k|k-1}^T } \E{ \ytilde{k|k-1} \ytilde{k|k-1}^T }^{-1} \ytilde{k|k-1}.
\end{align}
\end{subequations}

\end{proof}

\begin{theorem}
\label{theorem:optimal_z_forward_pred_given_parameters}
Given the state-space model of equation \ref{eq:stochastic_form} and the associated Kalman filter equations \ref{eq:Kalman_state}-\ref{eq:Kalman_P_steady_state}, the linear minimum variance unbiased prediction of $\z{k+l}$, for $l \ge 1$, given $\y{0} \dots \yk{}$ is given by 
\begin{subequations}
\label{eq:optimal_zhat_k_plus_l}
\begin{align}
\zh{k+l|k} &\triangleq \ELin{\z{k+l} \mid \y{0} \dots \y{k-1}, \yk{}} \\
&= C_z A^l \xh{k|k-1} + \E{ \ztilde{k+l|k-1} \ytilde{k|k-1}^T } \E{ \ytilde{k|k-1} \ytilde{k|k-1}^T }^{-1} \ytilde{k|k-1}.
\end{align}
\end{subequations}
\end{theorem}

\begin{proof}
By recursively replacing $\xs{k}$ from the first equation in equation \ref{eq:stochastic_form}, we can rewrite $\z{k+l}$ as
\begin{subequations}
\label{eq:z_k_plus_l_expansion}
    \begin{align}
        \z{k+l} &= C_z \xs{k+l} + \epst{k+l} \\
        &= C_z (A \xs{k+l-1} + \w{k+l-1}) + \epst{k+l} \\
        &= C_z (A (A\xs{k+l-2} + \w{k+l-2}) + \w{k+l-1}) + \epst{k+l} \\
        &= \dots \\
        &= C_z (A^l \xs{k} + A^{l-1} \w{k} + \dots + A \w{k+l-2} + \w{k+l-1} ) + \epst{k+l} \\        
        &= C_z (A^l \xh{k|k-1} + A^l \xtilde{k|k-1} + A^{l-1} \w{k} + \dots + A \w{k+l-2} + \w{k+l-1} ) + \epst{k+l} \\        
        &= C_z A^l \xh{k|k-1} + \underbrace{ C_z (A^l \xtilde{k|k-1} + A^{l-1} \w{k} + \dots + A \w{k+l-2} + \w{k+l-1} ) + \epst{k+l} }_{ = \ztilde{k+l|k-1} }.    
    \end{align}
\end{subequations}
Writing $\y{k} = C_y \xh{k|k-1} + \ytilde{k|k-1}$ and using the fact that $\ytilde{k|k-1}$ is uncorrelated with $\y{0} \dots \y{k-1}$ (and $\xh{k|k-1}$), \textit{Lemma 5.4} from \cite{katayamaSubspaceMethodsSystem2006} decomposes the projection onto $\y{0} \dots \y{k-1}$ and $\ytilde{k|k-1}$ as
\begin{subequations}
\begin{align}
    \zh{k+l|k} &= \ELin{ \z{k+l} \mid \y{0} \dots \y{k-1}, \y{k}} = \ELin{ \z{k+l} \mid \y{0} \dots \y{k-1}, \ytilde{k|k-1}} \\
    &= \ELin{ \z{k+l} \mid \y{0} \dots \y{k-1}} + \ELin{ \z{k+l} \mid \ytilde{k|k-1}} \\
    &= \ELin{ \z{k+l} \mid \xh{k|k-1}} + \ELin{ \z{k+l} \mid \ytilde{k|k-1}},
\end{align}
\end{subequations}
where the last line follows because $\ztilde{k+l|k-1}$ in equation \ref{eq:z_k_plus_l_expansion} is uncorrelated with both $\y{0} \dots \y{k-1}$ and $\xh{k|k-1}$ (so $\ELin{ \z{k+l} \mid \y{0} \dots \y{k-1}} = C_z A^l \xh{k|k-1} = \ELin{ \z{k+l} \mid \xh{k|k-1}}$, or equivalently $\zh{k+l|k} = \ELin{ \z{k+l} \mid \xh{k|k-1}, \ytilde{k|k-1}}$).
Expanding $\z{k+l} = C_z A^l \xh{k|k-1} + \ztilde{k+l|k-1}$ in both terms gives the linear minimum variance unbiased estimate of $\z{k+l}$ given $\y{0} \dots \y{k}$ as
\begin{subequations}
\begin{align}
    \zh{k+l|k} &= \ELin{ C_z A^l \xh{k|k-1} + \ztilde{k+l|k-1} \mid \xh{k|k-1}} \\ 
    &+ \ELin{ C_z A^l \xh{k|k-1} + \ztilde{k+l|k-1} \mid \ytilde{k|k-1}}
\end{align}
\end{subequations}
where we have used the same simplification techniques as in Theorems \ref{theorem:optimal_z_pred_given_parameters}-\ref{theorem:optimal_z_filt_given_parameters}. Given that $\ztilde{k+l|k-1}$ is uncorrelated with $\xh{k|k-1}$, and $\xh{k|k-1}$ is uncorrelated with $\ytilde{k|k-1}$, we have 
\begin{subequations}
\begin{align}
    \zh{k+l|k} &= C_z A^l \xh{k|k-1} + \ELin{ \ztilde{k+l|k-1} \mid \ytilde{k|k-1}} \\
    &= C_z A^l \xh{k|k-1} + \E{ \ztilde{k+l|k-1} \ytilde{k|k-1}^T } \E{ \ytilde{k|k-1} \ytilde{k|k-1}^T }^{-1} \ytilde{k|k-1}.
\end{align}
\end{subequations}
\end{proof}

Theorems \ref{theorem:optimal_z_filt_given_parameters}-\ref{theorem:optimal_z_forward_pred_given_parameters} derive the optimal linear minimum variance unbiased filtered and forward predicted estimates of $\z{}$ in terms of the second order statistics of the data residuals. We will next show that these second order statistics can be obtained in an asymptotically unbiased manner using the solution to equation \ref{eq:GammazKf_solution}.

Theorem~\ref{theorem:PSID_with_filtering} is stated in the main text. We provide its full proof below using the general regression in equation~\ref{eq:GammazKf_solution}.

\begin{proof}
    Looking at the right hand side of equation \ref{eq:GammazKf_solution}, we first note that each term corresponds to a sample covariance. First, columns of $\Ytilde{}$ consist of samples of the innovation sequence $\ytilde{k|k-1}$, thus $\frac{1}{N} \Ytilde{} \Ytilde{}^T$ asymptotically converges to the covariance of the innovation sequence:
    \begin{equation}
    \label{eq:sample_cov_Ytilde}
        \lim_{N\to\infty} \frac{1}{N} \Ytilde{} \Ytilde{}^T = \E{ \ytilde{k|k-1} \ytilde{k|k-1}^T }.
    \end{equation}

    Similarly, block row number $l+1$ (i.e., rows $ln_z+1$ to $ln_z+n_z$) in $\Ztilde{0:i}$, which is denoted by $\Ztilde{l:l+1}$, consists of samples of the residual secondary signal predictions $\ztilde{k+l|k-1}$. Thus the associated block row of $\frac{1}{N} \Ztilde{l:l+1} \Ytilde{}^T$ asymptotically converges to the following cross covariance:
    \begin{equation}
    \label{eq:sample_cov_Ztilde_Ytilde_general}
        \lim_{N\to\infty} \frac{1}{N} \Ztilde{l:l+1} \Ytilde{}^T = \E{ \ztilde{k+l|k-1} \ytilde{k|k-1}^T }.
    \end{equation}
    Specifically, the first $n_z$ rows of this matrix converge to 
    \begin{equation}
    \label{eq:sample_cov_Ztilde_Ytilde}
        \lim_{N\to\infty} \frac{1}{N} \Ztilde{0:1} \Ytilde{}^T = \lim_{N\to\infty} \frac{1}{N} \Ztilde{} \Ytilde{}^T = \E{ \ztilde{k|k-1} \ytilde{k|k-1}^T }.
    \end{equation}
    Moreover, since $\ztilde{k|k-1} = C_z \xtilde{k|k-1} + \epsk{}$ and $\ytilde{k|k-1} = C_y \xtilde{k|k-1} + \vk{}$ with $\epsk{}$ uncorrelated with $\xtilde{k|k-1}$ and $\vk{}$ (equation \ref{eq:def_qrs}), we have $\E{ \ztilde{k|k-1} \ytilde{k|k-1}^T } = C_z \Pxerr{k|k-1} C_y^T$ and $\E{ \ytilde{k|k-1} \ytilde{k|k-1}^T } = C_y \Pxerr{k|k-1} C_y^T + R$, so that
    \begin{subequations}
    \begin{align}
        \E{ \ztilde{k|k-1} \ytilde{k|k-1}^T } \E{ \ytilde{k|k-1} \ytilde{k|k-1}^T }^{-1} &= C_z \Pxerr{k|k-1} C_y^T (C_y \Pxerr{k|k-1} C_y^T + R)^{-1} \\
        &= C_z K_f
    \end{align}
    \end{subequations}
    by the definition of $K_f$ in equation \ref{eq:Kalman_Kf_def} (for any noise cross-covariance $S$).
    Replacing equations \ref{eq:sample_cov_Ytilde}-\ref{eq:sample_cov_Ztilde_Ytilde} in equation \ref{eq:GammazKf_solution} and comparing against the optimal estimation equation \ref{eq:optimal_zhat_filt} (and \ref{eq:optimal_zhat_k_plus_l}) establishes that the $C_z K_f$ learned asymptotically via equation \ref{eq:GammazKf_solution} (or equation \ref{eq:CzKf_solution}) equals the true $C_z K_f$. Furthermore, since the true matrix $C_z K_f$ is the product of $C_z \in \mathbb{R}^{n_z \times n_x}$ and $K_f \in \mathbb{R}^{n_x \times n_y}$, it satisfies $\operatorname{rank}(C_z K_f) \le \min(n_x, n_y, n_z)$ (and similarly $\operatorname{rank}(\Gamma_z K_f) \le \min(n_x, n_y, i n_z)$), so enforcing the rank constraint via RRR in equation \ref{eq:filtering_optimization_expanded_RRR} preserves this exact asymptotic limit and yields the linear minimum variance unbiased filtered estimate of $\zk{}$.
\end{proof}

\subsubsection{Solving for the exact solution for $K_f$}
\label{app:exact_solution_for_kf}

Previously, we showed how $C_z K_f$ can be identified, and that solution is always available. We also explained why as far as the practical problem of predicting/filtering behavior is concerned, identifying $C_z K_f$ is sufficient and we do not need to identify $K_f$ separately. Here, we will discuss the conditions under which $K_f$ itself is also identifiable, which is not always the case. This is fundamentally because not all latent states are always directly observed in behavior. First, the pair $(C_z, A)$ is not always observable, which means that even when we observe the secondary signal $\z{k}$, the latent states $\x{k}$ are not always fully observable from $\z{k}$. For example, when some latent states do not contribute to $\z{k}$ (or in the extreme case where $C_z = 0$), PSID models those behaviorally irrelevant states using regular subspace identification on $\y{k}$ alone (i.e., stage 2), from which $K_f$ cannot be uniquely separated from $K_v$ (i.e., from $S$). Second, even when $(C_z, A)$ is observable, if $n_z < n_x$ and $S \neq 0$ is unconstrained, the components of $K_f$ in the nullspace of $C_z$ cannot be separated from $K_v = K - A K_f$ using future lags $l \ge 1$ because, as noted in Section \ref{app:general_solution_for_czkf}, the $l \ge 1$ cross-covariances only depend on $K$.

However, whenever $C_z$ itself has full column rank $n_x$ (which requires $n_z \ge n_x$), $C_z$ has a left pseudo-inverse $C_z^{\dagger}$, and multiplying the computed $C_z K_f$ by $C_z^{\dagger}$ gives the exact solution $K_f = C_z^{\dagger} (C_z K_f)$ for any $S$. Moreover, in the special case where $S = 0$ (so $K_v = 0$), observability of $(C_z, A)$ alone is sufficient even when $n_z < n_x$: for $i$ large enough that $\Gamma_z$ has full column rank $n_x$ and thus a left pseudo-inverse $\Gamma_z^{\dagger}$, multiplying the computed $\Gamma_z K_f$ from equation \ref{eq:GammazKf_solution} by $\Gamma_z^{\dagger}$ gives the exact solution for $K_f$.

Since in general this solution is not available, in this new method, which we call \textit{PSID with filtering}, we always only learn $C_z K_f$ from the data and use that in generating our filtered estimate of the secondary signal.

\subsubsection{Formal proof for PSID with smoothing}
\label{app:proof_PSID_with_smoothing}
In our results (Figure \ref{fig:decoding_performance}c), we empirically validated that PSID with smoothing reaches the performance of ideal smoothing (i.e., with true model parameters). Here, we provide a formal proof for why PSID with smoothing gives optimal (in the sense of minimum variance unbiased) smoothed estimates of $\z{k}$ given $\y{0} \dots \y{N}$.

Theorem~\ref{theorem:PSID_with_smoothing} is stated in the main text, with optimal filtering assumed for both the forward and the time-reversed residual pass. Its proof follows.

\begin{proof}
The optimal smoothed estimate of $\z{k}$ given all data is equivalent to the orthogonal projection of $\z{k}$ onto the linear subspace spanned by all observations, i.e.,
\begin{equation}
\zh{k|N} = \Pi_{\ySpan{0:N}}(\z{k}),
\end{equation}
where $\ySpan{0:N} \triangleq \text{span}(\y{0} \dots \y{N})$ and $\Pi_{\mathcal{S}}(v)$ denotes the orthogonal projection of a vector $v$ onto the linear subspace $\mathcal{S}$.

We can orthogonally decompose the complete data space $\ySpan{0:N}$ into two mutually orthogonal subspaces: the past/current observations, and the future residuals. 
Let $\ySpan{0:k} = \text{span}(\y{0} \dots \y{k})$ be the subspace of data up to time $k$. 
Let $\yTildeSpan{k+1:N|k}$ be the subspace spanned by the future observations orthogonalized against the past (i.e., where each future observation $\y{l}$ for $l>k$ has its projection onto $\ySpan{0:k}$ subtracted). By sequential Gram--Schmidt orthogonalization, $\yTildeSpan{k+1:N|k}$ is equivalently spanned by the Kalman innovations $\ytilde{l|l-1} = \y{l} - \yh{l|l-1}$ across $l>k$, and hence (whenever $I - C_y K_f = R(C_y \Pxerr{l|l-1} C_y^T + R)^{-1}$ is nonsingular, e.g., for $R \succ 0$) by the filtered residuals $\ytilde{l|l} = \y{l} - \yh{l|l} = (I - C_y K_f)\ytilde{l|l-1}$ across all $l>k$. By construction, $\ySpan{0:k} \perp \yTildeSpan{k+1:N|k}$, and their direct sum spans the entire data space:
$$\ySpan{0:N} = \ySpan{0:k} \oplus \yTildeSpan{k+1:N|k}$$

By the orthogonal projection theorem for direct sums \citep{andersonOptimalFiltering2012,katayamaSubspaceMethodsSystem2006}, the projection of $\z{k}$ onto the full space is the sum of its projections onto these two orthogonal subspaces:
$$\Pi_{\ySpan{0:N}}(\z{k}) = \Pi_{\ySpan{0:k}}(\z{k}) + \Pi_{\yTildeSpan{k+1:N|k}}(\z{k})$$

The PSID with smoothing algorithm evaluates these two terms sequentially.

First, assuming PSID with filtering asymptotically (i.e., in terms of training data length) achieves optimal filtering, the forward pass computes the first term of the joint projection:
$$\zh{k|k} = \Pi_{\ySpan{0:k}}(\z{k})$$
We then compute the residual of the secondary signal, $\ztilde{k|k} = \z{k} - \zh{k|k}$. By the definition of orthogonal projections, this residual is strictly orthogonal to the past: $\ztilde{k|k} \perp \ySpan{0:k}$.

Second, to evaluate the remaining term of the joint projection, we substitute $\z{k} = \zh{k|k} + \ztilde{k|k}$:
$$\Pi_{\yTildeSpan{k+1:N|k}}(\z{k}) = \Pi_{\yTildeSpan{k+1:N|k}}(\zh{k|k} + \ztilde{k|k})$$
Because the forward estimate $\zh{k|k}$ lies entirely in $\ySpan{0:k}$, and $\ySpan{0:k}$ is orthogonal to $\yTildeSpan{k+1:N|k}$, the projection of $\zh{k|k}$ onto the future residuals is exactly zero. The equation therefore simplifies to:
$$\Pi_{\yTildeSpan{k+1:N|k}}(\z{k}) = \Pi_{\yTildeSpan{k+1:N|k}}(\ztilde{k|k})$$
This is exactly the operation performed by the backward pass: since $\ytilde{k|k} \in \ySpan{0:k}$ is orthogonal to both $\yTildeSpan{k+1:N|k}$ and $\ztilde{k|k}$, projecting $\ztilde{k|k}$ onto $\text{span}(\ytilde{k:N|k:N})$ equals $\Pi_{\yTildeSpan{k+1:N|k}}(\ztilde{k|k})$. By training the backward PSID model to predict the $\z{}$-residuals ($\ztilde{k|k}$) using the time-reversed sequence of $\y{}$-residuals, we compute this exact projection, which we denote as $\ztildehat{k|k}$.

Therefore, the final smoothed estimate is the sum of the two passes
$$\zh{k|N} = \zh{k|k} + \ztildehat{k|k}, $$
which exactly equals $\Pi_{\ySpan{0:N}}(\z{k})$. Assuming joint Gaussian distributions for the underlying processes, this linear minimum variance estimate will also coincide with the overall minimum variance unbiased estimate given $\y{0} \dots \y{N}$.
\end{proof}

Of note, since $\ztilde{k|k}$ is orthogonal to all observations $\y{0}, \dots, \y{k}$ (and hence to $\ytilde{k|k} \in \ySpan{0:k}$) by the optimality of the forward filter, observing $\ytilde{k|k}$ in the backward pass---while harmless---carries no additional information about $\ztilde{k|k}$. As such, instead of a filter, a one-step ahead predictor that only takes $\ytilde{N|N} \dots \ytilde{k+1|k+1}$ would also suffice for the backward pass; nevertheless, for simplicity of exposition and implementation, in both directions we apply \textit{PSID with filtering}. 

This proof also clarifies the choice of $K_f$ in step 4 listed for PSID with smoothing in Section~\ref{sec:smoothing_with_psid}: it only relies on the filtered residuals $\ytilde{l|l}$ ($l > k$) spanning the same future-residual subspace $\yTildeSpan{k+1:N|k}$ as the Kalman innovations $\ytilde{l|l-1}$, while $\ytilde{k|k} \in \ySpan{0:k}$. Consequently, any gain $K_f$ with nonsingular $I - C_y K_f$ (including $K_f = 0$, i.e., using the innovation $\ytilde{l|l-1}$ directly) can be used to compute the primary residual for the backward pass.

\subsubsection{Relationship of PSID with smoothing and the Kalman smoother}
\label{app:PSID_with_smoothing_vs_Kalman_smoother}
Our inspiration for the smoothing architecture was the forward-backward two-filter formulation for the Kalman smoother (equations~\ref{eq:two-filter_backwards_init}-\ref{eq:forward_backward_smoother}), which consists of two Kalman filters running in the forward and backward directions \citep{fraserOptimumLinearSmoother1969,kitagawaNoteRelationBalenzelas2023}, in a manner akin to PSID with smoothing. Here, we discuss the relationship between these two smoothers. While the learned forward and backward models in PSID with smoothing can be used to run non-steady-state Kalman filters in forward and backward directions, to establish the relationship with the Kalman smoother, we will start from the steady-state formulation. 

We showed in Appendix \ref{app:kalman_smoother_steady_state} that the steady state optimal Kalman smoothed state is a fixed weighted average between the forward and backward filters, per equation \ref{eq:forward_backward_smoother_steady_state}. Multiplying both sides of equation \ref{eq:forward_backward_smoother_steady_state} by $C_z$, we can conclude that the optimal Kalman smoothed estimate of the secondary signal $\zk{}$ at steady-state is 
\begin{align}
    \label{eq:kalman_cz_smoothed}
    \zh{k|N} = C_z P_s P^{-1} \xh{k|k} + C_z P_s \xhb{k|k+1}.
\end{align}


While the forward-backward two-filter formulation of the Kalman smoother serves as our inspiration, our proposed PSID with smoothing has a fundamental structural distinction in how the backward filter operates. In the classic two-filter Kalman smoother, both the forward and backward filters independently estimate the \textit{same} latent state $\x{k}$ from different portions of the data. Because these are two separate estimates of the same quantity with different uncertainties, combining them optimally requires a precision-weighted (inverse-variance-weighted) fusion via the covariance weighting matrix, e.g., $P_s P^{-1}$ in equation \ref{eq:kalman_cz_smoothed} \citep{kitagawaNoteRelationBalenzelas2023}.

In contrast, our proposed approach structurally avoids this need for weighting through a sequential residual-fitting process. In PSID with smoothing, the backward model is trained to take the residuals of the primary signal as input and predict the residuals of the secondary signal, i.e., predict $\ztilde{k|k}$ from $\ytilde{k|k}$ \dots $\ytilde{N|N}$. Under the conditions of Theorem~\ref{theorem:PSID_with_smoothing}, its target is orthogonal to everything the forward pass has already explained, so the two passes estimate orthogonal components of $\z{k}$ rather than the same quantity twice. As established by the Orthogonal Projection Theorem in Appendix \ref{app:proof_PSID_with_smoothing}, this explicit orthogonalization of the backward inputs against the forward inputs strictly decouples the forward and backward predictions. This sequential orthogonal design allows us to use a simple unweighted sum (equation \ref{eq:smoothing_prediction}) to combine the estimates at inference.

An alternative approach could be to learn the backward model from the time-reversed version of $\z{k}$ itself (rather than the residual). However, as Appendix~\ref{sec:appendix_note_alternative_smoothing} shows, that indeed learns a different backward model, namely the backward stochastic form, which if combined with a simple sum is slightly suboptimal in smoothing (Table~\ref{tab:psid_ablation_decoding}).

\subsection{DPAD predictor form formulation}
\label{app:dpad_predictor_form}
In the special case of all DPAD parameters being linear matrix multiplications, the DPAD model (equation \ref{eq:dpad_model}) reduces to the predictor form representation of a linear state space model (equation \ref{eq:predictor_form}). As explained in Section \ref{sec:kalman_filter_and_predictor_form}, the predictor form is indeed based on the Kalman filter; that is, the predictor form is the representation of the system that takes the Kalman predicted latent states as the latent states. In other words, in the special case of linear modeling, DPAD can numerically learn and implement an optimal Kalman predictor. \cite{saniDissociativePrioritizedModeling2024} indeed show in their \textit{Extended Data Fig. 1} that in this linear case, DPAD reaches the same performance as an ideal Kalman filter with true model parameters. 

The linear setting is a great example of how DPAD could implicitly handle noise covariances, etc. in the data to achieve optimal prediction. Note that the steady state Kalman filter recursions can be written as equation \ref{eq:Kalman_state_prediction_compact}, which we repeat below for easier exposition:
\begin{equation}
\xh{k+1|k} = (A - K C_y) \xh{k|k-1} + K \y{k}.
\end{equation}
This simple equation considers uncertainties in observations and state estimates optimally and aggregates all of that information into the fixed matrix $K$, which is the steady state Kalman gain. DPAD can implement an optimal Kalman filter at steady-state by learning the final steady state Kalman gain $K$, along with the other parameters of the above equation, numerically via gradient descent. In other words, DPAD can implicitly track uncertainty at steady-state as is, by directly learning (via numerical optimization) the inference recursions that yield the best prediction (lower MSE) in the training data. A similar argument can be made to see how DPAD with smoothing could implement the steady-state behavior of a Kalman smoother (Appendix \ref{app:kalman_smoother_steady_state}) via its bidirectional RNN. 

Beyond steady-state, given additional latent states, the RNN architecture of DPAD is also capable of modeling some time-varying system dynamics, by learning to track the time-varying system parameters via the additional latent states. This is because RNNs are universal approximators that can implement any state-space dynamics, under mild conditions \citep{schaferRecurrentNeuralNetworks2006}. For example, if the $A$ parameter itself evolves as a random walk or some other recursive evolution in the form of equation \ref{eq:stochastic_form}, then a \textit{nonlinear} RNN with additional states can learn the dynamics of $A$ via a subset of states and apply the current estimated $A$ onto the other latent states via its overall nonlinear state transition function. This capacity could, for example, allow the RNN to \textit{approximate} the time-varying Kalman gain in a Kalman filter \textit{before} it reaches steady state. Specifically, as long as the optimal time-varying Kalman gain can be written as, or approximated as, a recursive state-space model by an RNN, DPAD should be able to learn to implement that time-varying Kalman filter by including additional latent states that track the time-varying Kalman gain. However, the model learned by the RNN may still only approximate a time-varying Kalman filter, because it is not clear if neural networks can learn an accurate solution for the matrix inversion required in the optimal time-varying Kalman gain equation \ref{eq:Kalman_K_def}; rather, the model may learn something akin to a Taylor series expansion of the matrix inversion. Finally, it is important to note that given the numerical nature of the learning in DPAD, additional dynamics such as time-varying model parameters would only be learned if they meaningfully reduce the optimization loss (i.e., improve the prediction accuracy) in a meaningful part of the training data. The time-varying Kalman filter, for example, would likely only have a meaningful advantage over the steady-state version if the data consists of many short sequences, where the state estimation repeatedly restarts from the initial state. The setup of the Neural Latents Benchmark is one such example; in contrast, modeling a complete recording session as a single continuous segment (as we do for the Sabes data) is unlikely to benefit from time-varying Kalman filtering.

\subsection{Noise representation and the uncorrelated special case}
\label{app:noise_clarification}

The stochastic form represents noise via $(Q,R,S)$, whereas the predictor form uses the gain and covariance parameters described in Appendix~\ref{app:stochastic_vs_predictor}. The stochastic-to-predictor conversion uses the steady-state Kalman filter; the reverse conversion is not unique. If $S=0$, then $K_v=0$ and $K=A K_f$, so $K_f=A^{-1}K$ whenever $A$ is invertible. Our formulation allows correlated state-observation noise and includes $S=0$ as a special case. The standard PSID fit does not enforce $S=0$, so its returned stochastic representation need not satisfy that constraint even when an equivalent representation does.

\subsection{Theoretical support for linear PSID and nonlinear DPAD}
\label{app:linear_nonlinear_support}

Here we summarize the different levels of support behind our linear and nonlinear results. For linear PSID, filtering and smoothing are proved optimal: Theorems~\ref{theorem:PSID_with_filtering} and~\ref{theorem:PSID_with_smoothing} prove that the proposed PSID with filtering and PSID with smoothing give the linear minimum variance unbiased estimates of $z_k$ given $y_{0:k}$ and $y_{0:N}$, respectively, and under joint Gaussianity these coincide with the minimum variance estimates. These guarantees are asymptotic in the number of training samples and assume the model of Eq.~\ref{eq:stochastic_form}.

For DPAD, no analogous proof is available in general. When all mappings are linear, the DPAD model (Eq.~\ref{eq:dpad_model}) reduces to the predictor form (Eq.~\ref{eq:predictor_form}), and our bidirectional variant of DPAD can represent the steady-state two-filter Kalman smoother (Eq.~\ref{eq:forward_backward_smoother_steady_state}; Appendices~\ref{app:kalman_smoother_steady_state} and~\ref{app:dpad_predictor_form}). Critically, this is a statement about representational capacity and, while it motivates the formulation, it does not guarantee that numerical optimization recovers that solution. For general nonlinear DPAD, we make no optimality claim, and its support is empirical (Figure~\ref{fig:latent-sweep} and Table~\ref{tab:nlb-leaderboard}). This reflects the model class rather than a gap specific to our extension: due to theoretical intractability and lack of global optimality guarantees in numerical optimization, empirical validation is standard practice for such nonlinear models, as in the original DPAD work \citep{saniDissociativePrioritizedModeling2024}.

In DPAD with smoothing, the forward and backward RNNs are trained jointly, their states are concatenated, and the readout $C_z$ acts on $[x_k^f;x_k^b]$ (Eq.~\ref{eq:dpad_bidir_readout}). The readout therefore learns a combination of the forward and backward states, which in the linear case is more akin to the weighted approach of a Kalman smoother than to the residual-based approach we use for PSID with smoothing. Given the corresponding forward and backward states, a linear readout on their concatenation can realize both terms in Eq.~\ref{eq:kalman_cz_smoothed}. This capacity does not establish that training recovers those states or weights.

One reason we did not transfer the residual construction itself is that it requires the forward model to be optimal before the backward model is trained, which is natural in the sequential analytical procedure of PSID but not necessary for DPAD since both directions of the bidirectional RNN can be learned jointly in a single optimization. A residual-based version of DPAD with smoothing that separates the training of the forward and backward RNN directions is a reasonable alternative design for future work.

\subsection{Sabes and NLB dataset details}
\label{app:dataset_details}

\subsubsection{Sabes dataset}
\label{app:sabes_task}

The Sabes dataset consisted of recordings from a non-human primate controlling a cursor based on  fingertip position on a 2D surface in a 3D virtual reality environment. The behavior signal was the 2D cursor position and velocity. Neural activity from M1 was recorded using a 96-electrode microelectrode array. We selected a random subset of 30 of these electrodes for our analysis.

We extracted three neural modalities: spikes, raw local field potential (LFP), and local field potential power bands. For spikes, we counted spikes in non-overlapping 10-ms bins, smoothed with a Gaussian kernel with standard deviation 50 ms, and then downsampled to a 50-ms time-step. The LFP features were extracted from these same 30 electrodes. We modeled both raw LFP and LFP log-powers using the processing as described in \cite{saniDissociativePrioritizedModeling2024}. We analyzed data from seven sessions (20160622/01 through 20160921/01). 

All neural features and behavior are z-scored using training statistics. For cross-validation, we use session-wise folds; unless otherwise noted, decoding metrics are computed on held-out test segments with no temporal overlap. We report causal (prediction, filtering) and smoothed decoding using identical splits and hyperparameters across conditions.

\subsubsection{NLB datasets}
\label{app:nlb_task}

For the NLB evaluation, we evaluated using the versions of datasets with spikes binned at 20~ms. For DPAD with smoothing and other DPAD baselines, we applied a Gaussian smoothing filter to the raw spike counts of held-in neurons to obtain smoothed neural activity used as model input. These smoothed spike counts (model inputs) as well as the target behaviors were z-scored using training statistics. For held-out neural prediction, raw (un-normalized) spike counts were used as targets to correctly compute the Poisson negative log-likelihood.

We evaluate fp-bps on the NLB test splits for all three datasets. In the fp-bps task, the post-trial data for each trial is predicted with multi-step-ahead prediction, without the model observing any of the post-trial samples. The neural targets include both held-in and held-out neurons, unlike co-bps, which evaluates held-out neural activity within the observed window. Post-window samples are used only as forecasting targets, not as encoder or forecasting inputs. The downstream forecasting model is described in Appendix~\ref{app:dpad_forecasting}.

The original results in Table~\ref{tab:nlb-leaderboard} were evaluated by the official EvalAI servers\footnote{\url{https://eval.ai/web/challenges/challenge-page/1256/overview}} before the test targets were publicly released. Because EvalAI stopped accepting submissions in January 2026, the additional fp-bps results in Table~\ref{tab:nlb-forecasting} were computed locally on the released test splits. Model selection and ensemble fitting were performed using validation data only.

\subsection{Other baseline methods from the NLB}
\label{app:baseline_methods}

The following is a brief summary about the methods from the NLB leaderboard that we include in Table \ref{tab:nlb-leaderboard} but were not discussed in the main text:

\textbf{MINT} \citep{perkinsEmergingViewNeural2024}: an interpretable decoder that represents neural activity via a library of canonical neural trajectories and interpolates within this mesh to decode behavior. 

\textbf{LangevinFlow} \citep{songLangevinFlowsModeling2025}: a sequential VAE whose latent dynamics follow underdamped Langevin equations, combining RNN encoders and Transformer decoders to capture oscillatory, flow-like neural population dynamics. 

\textbf{GPFA} \citep{yuGaussianProcessFactorAnalysis2009}: extracts smooth, low-dimensional latent trajectories from neural population activity by combining the smoothing and dimensionality reduction operations in a common probabilistic framework. 

\textbf{SLDS} \citep{lindermanBayesianLearningInference2017}: models neural data using switching linear dynamical systems, where latent dynamics transition between multiple linear regimes, enabling segmentation of nonlinear activity into interpretable dynamical modes.

\textbf{NDT} \citep{yeRepresentationLearningNeural2021}: adapts the Transformer architecture to neural population data, replacing recurrent architectures and modeling temporal dependencies in spiking activity without explicit latent state assumptions.  

\textbf{NDT3} \citep{yeGeneralistIntracorticalMotor2024}: a foundation model for motor decoding, and a scaled-up version of NDT, pretrained on data from multiple labs, enabling strong generalization across tasks and neural distribution shifts.

\subsection{Model Training and Hyperparameter Selection for DPAD with Smoothing}
\label{app:dpad_hyperparameters}

For our submissions to the NLB, we performed a comprehensive hyperparameter search for DPAD with smoothing and DPAD with smoothing with ensemble. All choices were made based on performance on the provided validation splits for each dataset and task.

Architectural and optimization choices largely follow \citet{saniDissociativePrioritizedModeling2024}, with a small number of modifications for the smoothing setting. First, we use bidirectional RNNs to incorporate forward and backward temporal context. Second, for held-out neural prediction, which has a different target distribution than behavior decoding, we treat held-out neural activity as the secondary signal $\z{k}$ and optimize a Poisson negative log-likelihood objective with an exponential readout. In contrast, for behavior prediction a Gaussian negative log-likelihood objective with a linear readout is used. Third, we additionally evaluate an ensemble variant, constructed by averaging predictions from top-performing models selected on the validation set.

\paragraph{Hyperparameter search space} We searched over key parameters that control model capacity, architecture, and optimization. The primary recurrent neural network used for the state recursion ($A$) was a long short-term memory (LSTM). For the behavior decoding readout ($C_z$), we tested MLPs with one or two hidden layers. For the held-out neural prediction task (co-smoothing), the readout network ($C_z$) was an MLP with an exponential output activation to model firing rates. Table \ref{tab:hp_search_space} summarizes the search space.

\begin{table}[htbp]
    \caption{Hyperparameter search space used on the validation  split of NLB datasets for DPAD variants.}
    \label{tab:hp_search_space}
    \centering
    \begin{tabular}{lll}
        \toprule
        \textbf{Component} & \textbf{Hyperparameter} & \textbf{Values Searched} \\
        \midrule
        \multirow{3}{*}{Optimization} &  Learning Rate & \{1e-4, 1e-3\} \\
        & Weight Decay (AdamW) & \{1, 1e-1, 1e-2, 1e-3\} \\
        & Optimizer & AdamW \\
        \midrule
        \multirow{2}{*}{Architecture} & Latent Dimension ($n_x$) & \{64, 256, 512, 1024\} \\
        &State Recursion ($A$) & LSTM \\
        & Behavior Readout ($C_z$) & 1 or 2 hidden layers; \{256, 512\} units \\
        \bottomrule
    \end{tabular}
\end{table}

\paragraph{Within-window ensemble selection} For the ensembled DPAD with smoothing models, we followed a two-stage validation procedure. First, we trained a pool of models by sampling from the hyperparameter space outlined in Table \ref{tab:hp_search_space}. Second, we used the validation set to determine the optimal number of models to include in the ensemble. We iteratively created ensembles of increasing size by averaging the predictions of the top-performing models, and selected the ensemble size that maximized validation performance. This process was performed independently for the behavior decoding and held-out neural prediction tasks for each dataset. Interestingly, for behavior decoding, this validation process consistently found that an ensemble size of one (i.e., the single best-performing model) yielded the highest accuracy. As a result, the behavior decoding scores for the single model and the ensemble variant are identical in Table~\ref{tab:nlb-leaderboard}. In contrast, averaging predictions across multiple models proved beneficial primarily for the noisier held-out neural prediction task (co-bps).

\paragraph{Downstream forecasting optimization}
\label{app:dpad_forecasting_training}
For the downstream forecasting model in Appendix~\ref{app:dpad_forecasting}, we fit the transition $A_{fw}$ and the separate readouts $C_{y,fw}$ and $C_{z,fw}$ using AdamW and Poisson negative log-likelihood, averaged across all timesteps in the NLB fp-bps forecasting window and all held-in and held-out neurons. The underlying DPAD with smoothing model is frozen and is not retrained during this phase.

\paragraph{Forecasting ensemble selection}
\label{app:dpad_forecasting_ensemble}
For each dataset, the forecasting ensemble combines firing-rate predictions from separately trained models using nonnegative weights that sum to one. The weights are learned by minimizing Poisson negative log-likelihood on validation future spike counts using L-BFGS-B, a numerical optimizer for bound-constrained optimization \citep{byrd1995limited}, then fixed for test evaluation. Model selection and ensemble fitting use the NLB validation splits only. This weighted ensemble is used for the fp-bps results in Table~\ref{tab:nlb-forecasting}, whereas Table~\ref{tab:nlb-leaderboard} uses the within-window averaging procedure described above.

\subsection{Downstream forward prediction from frozen DPAD with smoothing states}
\label{app:dpad_forecasting}

\paragraph{Prediction versus autonomous forecasting}
In DPAD the state dynamics are learned in predictor form, as $A'$ (equation~\ref{eq:dpad_model}), which is distinct from the stochastic-form state dynamics denoted by $A$. In the special case of a linear model, these are related via $A'=A-KC_y$. For linear state-space models, the Kalman prediction satisfies $\hat x_{k+l|k}=A^{l-1}\hat x_{k+1|k}$. Linear PSID already learns the quantities needed for optimal multi-step prediction (Theorem~\ref{theorem:optimal_z_forward_pred_given_parameters}). In contrast, base nonlinear DPAD learns an input-driven inference recursion, not an explicit autonomous transition for recursive state updates without new observations, and as such it can't perform multi-step prediction. This shortcoming is addressed by BRAID \citep{vahidi2025braid}. Here, we explain how using a variation of the key idea from BRAID, we enable autonomous multi-step prediction at the end of a window of data observed by DPAD with smoothing. This is the setup for the NLB forward-prediction task, which is described in Appendix~\ref{app:dataset_details}.

\paragraph{Frozen representation}
We start from DPAD with smoothing trained for held-out neural prediction and freeze its parameters. The forward prediction recursion is initialized from the resulting $\x{N}^{fwd}$, i.e., the forward state of DPAD with smoothing after the last observed bin. 

\paragraph{Downstream forecasting model}
Motivated by BRAID \citep{vahidi2025braid}, we implemented a similar $m$-step-ahead forecasting objective to learn generative-form dynamics $A_{fw}$. Unlike $A'$, $A_{fw}$ propagates the latent state forward without taking neural observations as input. Unlike BRAID, which combines the forecasting objective with the original training loss in a single optimization, we freeze DPAD with smoothing and fit the forecasting components as a downstream optimization step:
\begin{align}
    \x{N+l}^{fwd} &= A_{fw}(\x{N+l-1}^{fwd}), \qquad l=1,\ldots,H, \\
    \yh{N+l|N} &= C_{y,fw}(\x{N+l}^{fwd}), \qquad
    \zh{N+l|N} = C_{z,fw}(\x{N+l}^{fwd}),
    \label{eq:dpad_downstream_forecast}
\end{align}
where $H$ is the number of time steps in the forecasting window. The separate readouts $C_{y,fw}$ and $C_{z,fw}$ predict held-in and held-out firing rates, respectively. Optimization and ensemble selection are described with the other DPAD training details in Appendix~\ref{app:dpad_hyperparameters}.

\subsubsection{NLB forward-prediction results}
\label{app:nlb_forecasting_results}
We report both ensemble and non-ensemble results in Table~\ref{tab:nlb-forecasting}. Model selection and ensemble fitting use the NLB validation splits only; the table reports NLB test-split scores. These forecasting results are separate from the within-window results in Table~\ref{tab:nlb-leaderboard}.

\begin{table}[htbp]
    \centering
    \caption{fp-bps performance on the NLB test datasets. Bold denotes the best result and underlining the second-best among the displayed comparisons. Baseline scores correspond to the NLB leaderboard values reported as of Nov 2026.}
    \label{tab:nlb-forecasting}
    \small
    \begin{tabular}{lccc}
        \toprule
        Model & Area2\_Bump & MC\_Maze & MC\_RTT \\
        \midrule
        DPAD with smoothing & 0.1311 & 0.2192 & 0.1231 \\
        DPAD with smoothing + ensemble & \underline{0.1604} & \underline{0.2572} & \underline{0.1353} \\
        LangevinFlow & \textbf{0.1647} & \textbf{0.2579} & \textbf{0.1389} \\
        MINT & 0.1489 & 0.2076 & 0.1099 \\
        NDT & 0.1459 & 0.2442 & 0.1200 \\
        \bottomrule
    \end{tabular}
\end{table}

The ensemble DPAD result ranks second among the NLB leaderboard entries on all three datasets. These results show that the terminal forward states learned by DPAD with smoothing contain information about future network activity and can be reused to initialize a downstream causal multi-step-ahead forecaster without retraining the underlying smoothing model. They do not show that the original smoothing readout or input-driven recurrence itself performs autonomous forecasting.

\subsection{Computational Cost and Real-Time Considerations}
\label{app:computational_cost}

In this subsection, we provide a discussion of the real-time applicability and the computational cost associated with both training and inference for the proposed filtering and smoothing methods.

\paragraph{Inference cost}
For both PSID and DPAD, the inference cost of the smoothing variants introduced in this work is higher than that of their causal (forward-only) counterparts, since smoothing performs a full latent-state inference pass twice: once in the forward direction and once in the backward direction. As a numerical example, on a desktop computer with an Intel Core i7-9700K @ $3.60\, \text{GHz}$ CPU, with a latent state dimension of $n_x = 32$ on the NLB data, causal PSID takes $0.0061\, \text{ms}$ per time-step, PSID with Smoothing takes $0.0124\, \text{ms}$ per time-step, while causal DPAD takes $0.210\, \text{ms}$ per time-step, and DPAD with smoothing takes $0.254\, \text{ms}$ per time-step.

\paragraph{Training cost}
For PSID, the training cost of the smoothing variant is slightly more than doubled relative to causal PSID, since smoothing applies PSID in both the forward and backward directions and includes an additional reduced-rank regression step. For DPAD, the training cost is not deterministic, as the model is learned via numerical optimization. Empirically, however, under identical settings (dataset size, latent dimension, number of epochs, etc.), we observed that the average training time of DPAD with smoothing is 1.32 times that of DPAD. For instance, on the MC\_Maze dataset with latent dimension $n_x = 32$, training DPAD with smoothing for 100 epochs required 107.33 seconds. When searching over different sets of hyperparameters and nonlinearities, all options can be trained in parallel, so the order of magnitude of the time required does not change. 

\paragraph{Real-time applicability}
PSID and DPAD both perform inference through recurrent latent-state updates, making their forward (causal) inference computationally efficient and suitable for real-time deployment. The smoothing extensions inherit this computational efficiency. However, these smoothing versions are inherently offline methods. This is not due to computational cost, but because, by definition, smoothing requires access to future data.

Nevertheless, in real-time applications where some fixed delay of $d$ samples is acceptable, one could still use these computationally efficient smoothing methods by processing the data in a sliding window and always returning the smoothed estimates from $d$ samples before the latest sample in the window – this is because even smoothing is highly computationally efficient, for example, PSID takes $0.0124\, \text{ms}$ per time-step and DPAD takes $0.254\, \text{ms}$ per time-step, which is much shorter than typical bins used to process neural data in brain-computer interfaces ($\sim10$-$50\, \text{ms}$ bins).

\subsection{Validation of PSID with filtering}
\label{app:validation_of_psid_with_filtering}

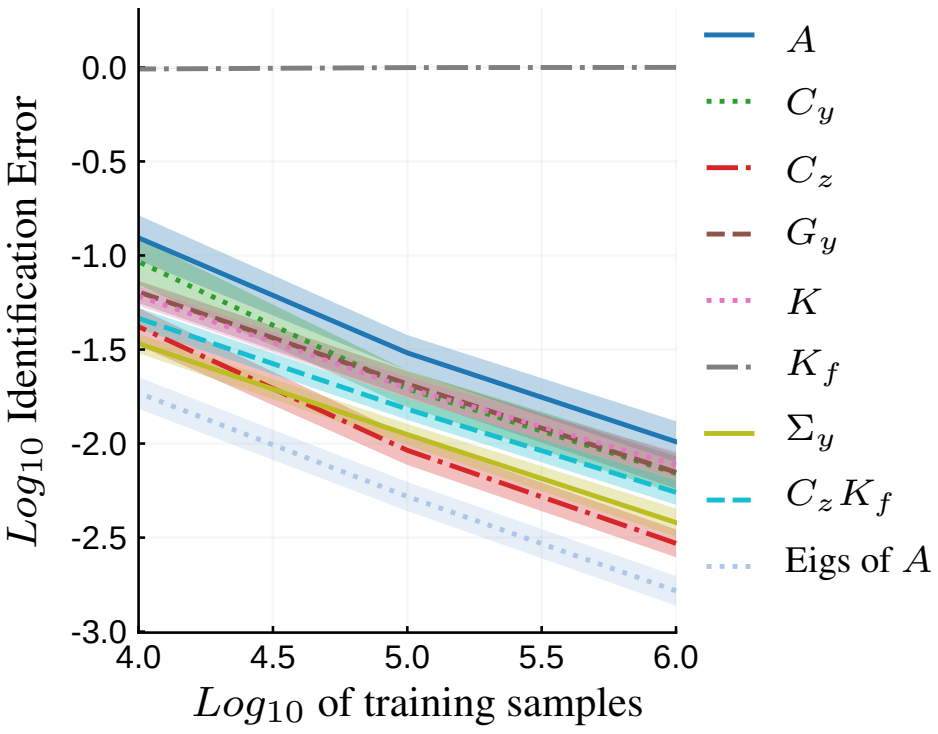
\begin{figure}[ht]
    \centering
    \begin{tikzpicture}[every node/.style={font=\scriptsize}]
        \node[anchor=south west,inner sep=0] (image) at (0,0) {\includegraphics[width=0.37\linewidth, trim={2.35cm 1cm 7cm 1.39cm},clip]{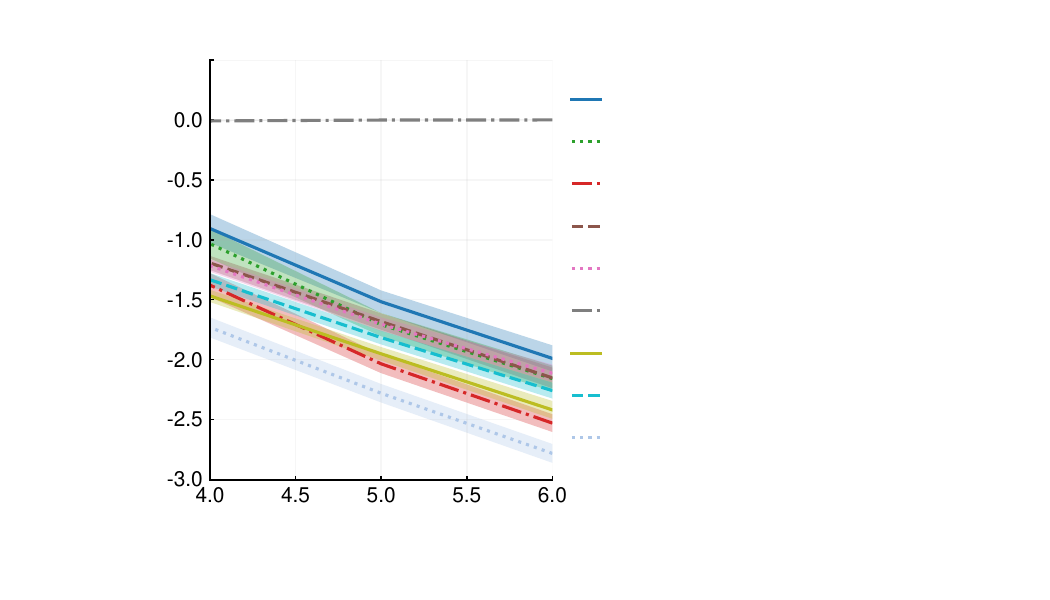}};
        \node[fill=white, text=black, anchor=south, yshift=-1mm, font=\footnotesize] at (image.south) {$Log_{10}$ of training samples};
        \node[fill=white, text=black, anchor=center, rotate=90, xshift=3mm, font=\footnotesize] at (image.west) {$Log_{10}$ Identification Error};
        \node[fill=white, anchor=west, font=\scriptsize] at (4.9, 4.55) {$A_{}$};
        \node[fill=white, anchor=west, font=\scriptsize] at (4.9, 4.12) {$C_y$};
        \node[fill=white, anchor=west, font=\scriptsize] at (4.9, 3.69) {$C_z$};
        \node[fill=white, anchor=west, font=\scriptsize] at (4.9, 3.26) {$\CovXsY$};
        \node[fill=white, anchor=west, font=\scriptsize] at (4.9, 2.83) {$K$};
        \node[fill=white, anchor=west, font=\scriptsize] at (4.9, 2.39) {$K_f$};
        \node[fill=white, anchor=west, font=\scriptsize] at (4.9, 1.96) {$\CovY$};
        \node[fill=white, anchor=west, font=\scriptsize] at (4.9, 1.53) {$C_z K_f$};
        \node[fill=white, anchor=west, font=\scriptsize] at (4.9, 1.10) {Eigs of $A$};
    \end{tikzpicture}
    \caption{The learned parameters, including the $C_z K_f$ learned for filtering, converge to the ground truth values with increasing training samples. The error for each parameter is computed as the Frobenius norm of the difference between the learned and true value, normalized by the Frobenius norm of the true value of that parameter matrix. Solid lines show the mean error across the 50 simulated models, and shaded areas show the standard error of the mean (s.e.m.). For all identifiable parameters, the mean error converges to below 1\% with 1 million training samples.}
    \label{fig:czkf_convergence}
\end{figure}

As discussed in Section \ref{sec:validation_of_psid_with_filtering}, Figure \ref{fig:czkf_convergence} shows the error of PSID with filtering in learning the model parameters as the number of training samples increases. To compare learned parameters with ground truth parameters for a given model, we first use the method presented in \citep{saniModelingBehaviorallyRelevant2021} to change the basis of the learned model via a similarity transform to one that is aligned with that of the true model. This does not change the learned model, but makes the learned parameters comparable to the true parameters. We then compute the Frobenius norm of the difference between the learned and true parameters, normalized by the Frobenius norm of the true parameters. We compute this metric for all main model parameters learned by the original PSID method (i.e., $A$, $C_y$, $C_z$, $K$, $\CovY$), as well as the additional $C_z K_f$ parameter learned in this work for PSID with filtering. 

$K_f$ is an example of a non-identifiable parameter, for which as expected the error does not converge to zero (Figure \ref{fig:czkf_convergence}). For the random models in this simulation, state and observation dimensions were chosen randomly, so for many systems $n_z < n_x$ and the pair $(C_z, A)$ was not observable, which means that $K_f$ was not uniquely identifiable (see Appendix \ref{app:exact_solution_for_kf}). Note that even though $K_f$ is an internal characteristic and not in general learnable (Appendix \ref{app:exact_solution_for_kf}), $C_z K_f$ which is relevant for filtering is accurately learned (Figure \ref{fig:czkf_convergence}). 

\subsection{Filtering and smoothing ablations}

\subsubsection{Using standard PSID parameters in Kalman filter and smoother}
As an initial baseline, one can use the parameters learned by standard PSID in a Kalman filter and a Kalman smoother. Doing so did not improve performance over Kalman prediction with the PSID parameters, and significantly underperformed ideal filtering and smoothing (Table~\ref{tab:psid_ablation_decoding}).

\begin{table}[htbp]
    \centering
\caption{Ablation results for one-step-ahead prediction, filtering, and smoothing, including the comparisons shown in Figure~\ref{fig:supp_shift}.}    \label{tab:psid_ablation_decoding}
    \small
    \begin{tabular}{@{}p{0.80\linewidth}r@{}}
        \toprule
        Model & Mean decoding $R^2$ \\
        \midrule
        \multicolumn{2}{@{}l}{\textit{One-step-ahead prediction}} \\
        Standard PSID, used as a Kalman predictor & 0.57 \\
        Ideal prediction (true model parameters) & 0.57 \\
        \midrule
        \multicolumn{2}{@{}l}{\textit{Filtering}} \\
        Standard PSID's parameters, used in a Kalman filter & 0.57 \\
        Prediction with time-shifted data & 0.68 \\
        \textbf{PSID with filtering (ours)} & 0.76 \\
        Ideal filtering (true model parameters) & 0.76 \\
        \midrule
        \multicolumn{2}{@{}l}{\textit{Smoothing}} \\
        Standard PSID's parameters, used in a Kalman smoother & 0.57 \\
        PSID with smoothing, backward pass on $z$ itself
        (non-residual) & 0.76 \\
        \textbf{PSID with smoothing (ours, residual backward pass)}
        & 0.79 \\
        Ideal smoothing (true model parameters) & 0.79 \\
        \bottomrule
    \end{tabular}
\end{table}

\subsubsection{PSID cannot be extended to filtering by just shifting the training behavior data}
\label{sec:appendix_note_shifting}

Ultimately, PSID optimizes the one-step-ahead prediction of the secondary signal using the primary signal. One might ask: if we shift the behavior signal one step forward in time during training, wouldn't that simply result in optimal filtering of the secondary signal? This is an interesting idea, and indeed it improves the filtering performance of the secondary signal using PSID. However, as we show in this section, the optimal filter in the general case where state and observation noises are correlated (that is, $S \neq 0$ in equation~\ref{eq:def_qrs}) is not a simple shifted predictor and requires a two-step prediction and update procedure during filtering.

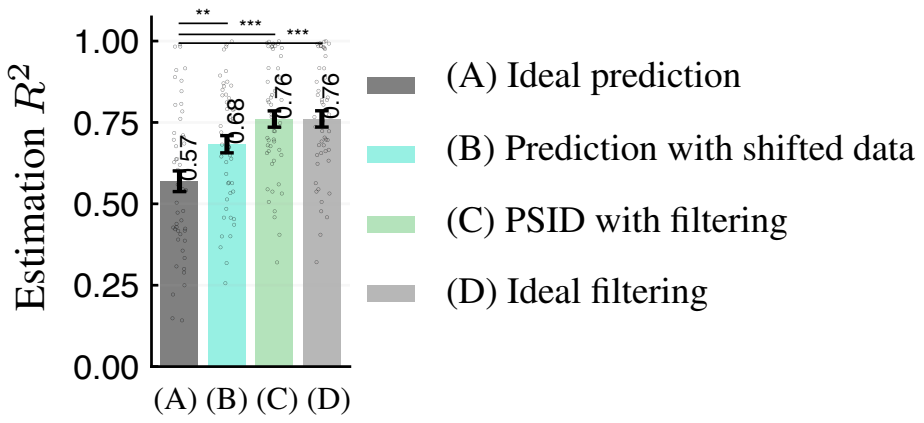
\begin{figure}[h]
    \centering
    \begin{tikzpicture}[every node/.style={font=\scriptsize}]
        \node[anchor=south west,inner sep=0] (image) at (0.2,0) {\includegraphics[width=0.32\textwidth, trim={0.9cm 6.1cm 10cm 1cm}, clip]{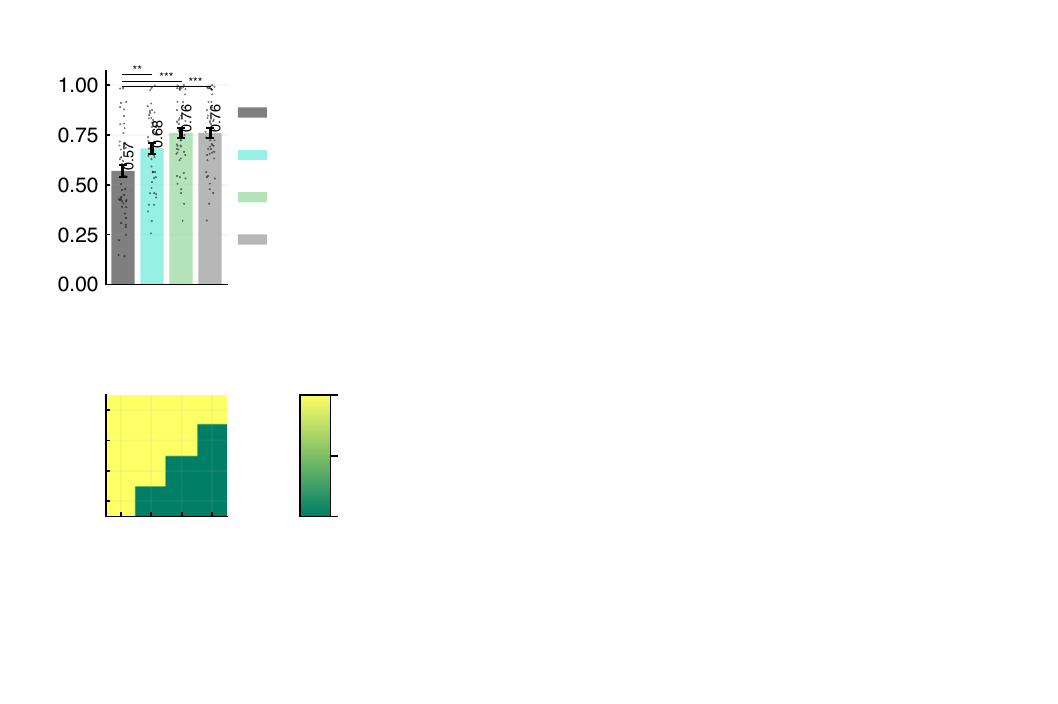}};
        \node[fill=white, text=black, anchor=south, xshift=-1.0cm, yshift=2mm, font=\tiny, inner xsep=1pt] at (image.south) {(A) (B) (C) (D)};
        \node[fill=white, text=black, anchor=center, rotate=90, xshift=3mm, yshift=0.25cm, font=\footnotesize] at (image.west) {Estimation $R^2$};
        \node[fill=white, anchor=west] at (2.6, 2.55) {(A) Ideal prediction};
        \node[fill=white, anchor=west] at (2.6, 2.07) {(B) Prediction with shifted data};
        \node[fill=white, anchor=west] at (2.6, 1.59) {(C) PSID with filtering};
        \node[fill=white, anchor=west, minimum width=3cm, align=left] at (2.6, 1.12) {(D) Ideal filtering\hspace{1.5cm}};
    \end{tikzpicture}
    \caption{Comparison of the performance of the shifted PSID and PSID with filtering. While PSID with shifted data outperforms even an ideal (ground truth) 1-step ahead prediction, it does not reach ideal filtering accuracy, whereas the new PSID with filtering method reaches ideal filtering accuracy.}
    \label{fig:supp_shift}
\end{figure}

We also empirically compare the decoding performance ($R^2$) for the shifted PSID as a baseline and show that while this baseline does improve the estimation accuracy over ideal one-step-ahead prediction, it does not reach the filtering performance of the true models, whereas PSID with filtering does achieve optimal performance (Figure~\ref{fig:supp_shift}).

\subsubsection{Non-residual forward-backward PSID}

As another ablation, we considered forward-backward PSID, where the backward pass is trained on the original secondary signal, rather than the residual of the secondary signal that was not predicted by the forward model. Results of this ablation, which removes the residual aspect of the backward pass from PSID with smoothing, are again shown in Table~\ref{tab:psid_ablation_decoding}. While the non-residual forward-backward PSID gets very close to ideal smoothing performance, it does not reach it. 

We detect no significant difference between PSID with smoothing and ideal smoothing (Wilcoxon signed-rank, $P = 0.58$), which is consistent with the optimality established in Theorem~\ref{theorem:PSID_with_smoothing}, whereas removing the residual aspect of the backward pass causes a small but systematic loss in accuracy ($P < 0.001$).

\subsubsection{Interpretation of ablations}

We can see why this shifted-data PSID approach cannot reach optimal filtering by inspecting the Kalman filter equations (Appendix~\ref{app:kalman_filter}). The original PSID method identifies the parameters of the predictor form of a state-space model, including the predictor gain $K$ (equation~\ref{eq:Kalman_K_def}). This is sufficient for one-step-ahead prediction (equation~\ref{eq:Kalman_state_prediction}). However, optimal filtering requires the update step in equation~\ref{eq:Kalman_state_update}, which uses the filter gain $K_f$. As shown in equation~\ref{eq:Kalman_K_def}, the total gain is $K = A K_f + K_v$. When $S \neq 0$, $K_v$ (equation~\ref{eq:Kalman_Kv_def}) is non-zero, and thus $K_f$ cannot be uniquely determined from the predictor parameters $A$ and $K$. 
The $K_f$ returned by standard PSID is one member of the family of models that are equivalent for one-step-ahead prediction of $z$ given $y$ (see Faurre's theorem in Appendix~\ref{app:stochastic_vs_predictor}). This is why the $K_f$ returned by standard PSID is not expected to be optimal for filtering or smoothing, as demonstrated by the comparisons using standard PSID's parameters in a Kalman filter and a Kalman smoother (Table~\ref{tab:psid_ablation_decoding}).

\subsection{Alternative backward model for PSID smoothing}
\label{sec:appendix_note_alternative_smoothing}

As noted in the main text, the backward model learned for smoothing in our proposed method is different from the backward representation of the underlying stochastic model as formulated in Figure 3.5 of \citet{vanoverscheeSubspaceIdentificationLinear1996} and Appendix \ref{sec:appendix_note_backward_stochastic_model}. 
We empirically demonstrate this distinction here. The primary difference lies in the data used to train the backward model. In our proposed PSID smoothing approach, the backward model is learned using the \textit{residuals} of the primary and secondary signal $\ytilde{k}$ and $\ztilde{k}$, i.e., the portion of the primary and secondary signal not explained by the forward PSID model. An alternative approach would be to train the backward model on the time-reversed secondary signal $\z{k}$ itself (see Section \ref{sec:smoothing_with_psid}). As we validate here, this alternative procedure indeed learns the backward stochastic model from \citet{vanoverscheeSubspaceIdentificationLinear1996} (see Appendix \ref{sec:appendix_note_backward_stochastic_model}).

\begin{figure}[ht]
    \centering
    \begin{subfigure}[b]{0.44\textwidth}
        \centering
        \begin{tikzpicture}[scale=0.90,transform shape]
            \node[anchor=south west,inner sep=0] (image) at (0,0)
                {\includegraphics[width=0.83\linewidth,
                 trim={2.35cm 1cm 7cm 1.39cm},clip]
                 {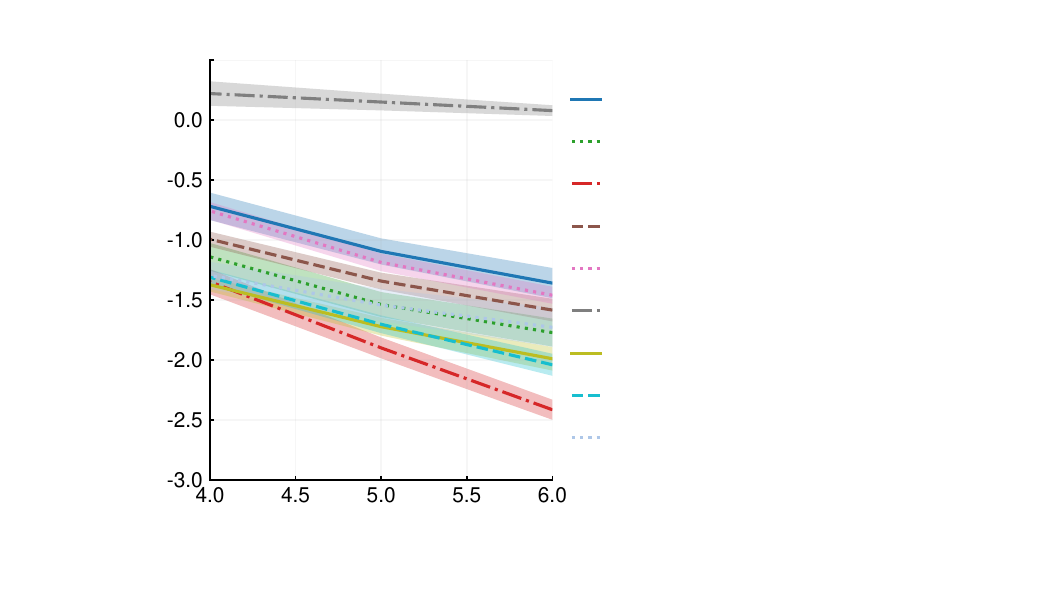}};
            \node[fill=white, text=black, anchor=south, yshift=-1mm,
                  font=\scriptsize] at (image.south)
                  {$Log_{10}$ of training samples};
            \node[fill=white, text=black, anchor=center, rotate=90,
                  xshift=3mm, font=\scriptsize] at (image.west)
                  {$Log_{10}$ Identification Error};
            \node[fill=white, anchor=west, font=\scriptsize] at (4.8,  4.550) {$\{A\}_{bw}$};
            \node[fill=white, anchor=west, font=\scriptsize] at (4.8,  4.118) {$\{C_y\}_{bw}$};
            \node[fill=white, anchor=west, font=\scriptsize] at (4.8,  3.686) {$\{C_z\}_{bw}$};
            \node[fill=white, anchor=west, font=\scriptsize] at (4.8,  3.254) {$\{\CovXsY\}_{bw}$};
            \node[fill=white, anchor=west, font=\scriptsize] at (4.8,  2.822) {$\{K\}_{bw}$};
            \node[fill=white, anchor=west, font=\scriptsize] at (4.8,  2.390) {$\{K_f\}_{bw}$};
            \node[fill=white, anchor=west, font=\scriptsize] at (4.8,  1.958) {$\{\CovY\}_{bw}$};
            \node[fill=white, anchor=west, font=\scriptsize] at (4.8,  1.526) {$\{C_z K_f\}_{bw}$};
            \node[fill=white, anchor=west, font=\scriptsize] at (4.8,  1.094) {Eigs of $\{A\}_{bw}$};
        \end{tikzpicture}
        \caption{Secondary signal itself}
        \label{fig:supp_secondary_signal}
    \end{subfigure}
    \hspace{4mm}
    \begin{subfigure}[b]{0.35\textwidth}
        \centering
        \begin{tikzpicture}[scale=0.90,transform shape]
            \node[anchor=south west,inner sep=0] (image) at (0,0)
                {\includegraphics[width=0.90\linewidth,
                 trim={2.35cm 1cm 8.15cm 1.39cm},clip]
                 {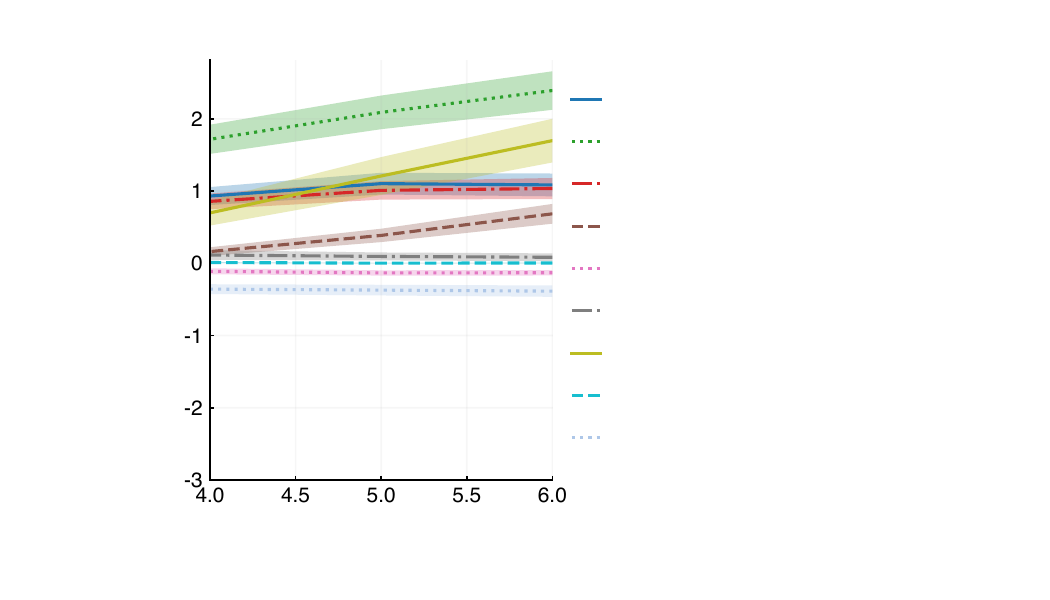}};
            \node[fill=white, text=black, anchor=south, xshift=2.8mm, yshift=-1mm,
                  font=\scriptsize] at (image.south)
                  {$Log_{10}$ of training samples};
            \node[fill=white, text=black, anchor=center, xshift=2.2mm, yshift=3mm,
                  rotate=90, inner sep=3pt, font=\scriptsize] at (image.west)
                  {$Log_{10}$ Identification Error};
        \end{tikzpicture}
        
        \caption{Residual secondary signal}
        \label{fig:supp_residual_signal}
    \end{subfigure}
    \caption{The relation between the learned backward PSID model and the backward stochastic form of the state space model. The normalized difference between the learned parameters of the backward model and the backward stochastic form when (\textbf{a}) the secondary signal itself is used to learn the backward model, or (\textbf{b}) the residual primary and secondary signals are used to learn the backward model. The latter case as expected is not going to learn the backward stochastic form of the original state space model since its observation is the residual $\ytilde{}$ rather than $\y{}$ itself.
    }
    \label{fig:supplementary_smoothing_backward_methods}
\end{figure}
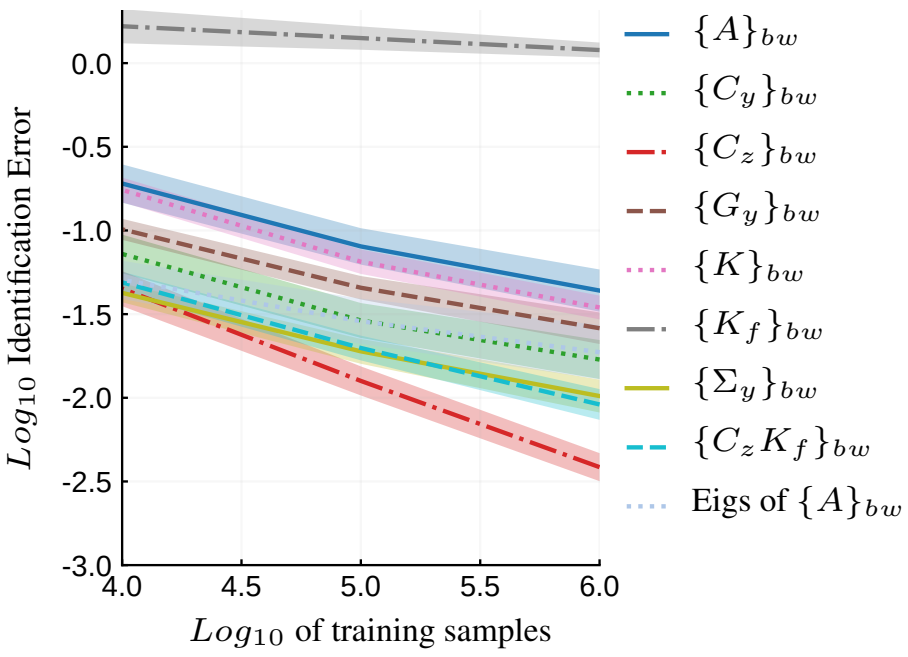
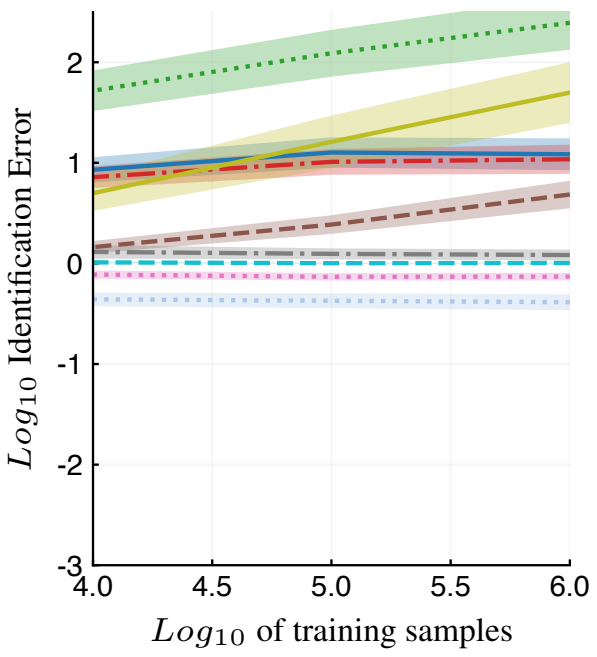

Figure~\ref{fig:supplementary_smoothing_backward_methods} presents an empirical comparison of these two alternative backward passes. We simulated data from models with random parameters, and compared the learned parameters for the backward PSID model with the parameters of the backward stochastic form representation of the true model. Figure~\ref{fig:supp_secondary_signal} shows the difference between the parameters learned with the alternative method (using secondary signal itself in the backward pass) with the parameters of the backward stochastic form. The identified parameters indeed converge increasingly closer to the parameters of the backward stochastic form. In contrast, as shown in Figure~\ref{fig:supp_residual_signal}, our proposed method, which uses the residuals of the forward filter, learns a different backward model (as expected) that is further away from the backward stochastic form. This model is tailored to explaining the errors of the forward pass, leading to superior (as high as ideal) smoothing performance as shown in the main text (Figure \ref{fig:decoding_performance}c).

\subsection{Linear behavior decoding across state dimensions}

\begin{figure}[h]
\begin{center}
\includegraphics[width=\linewidth]{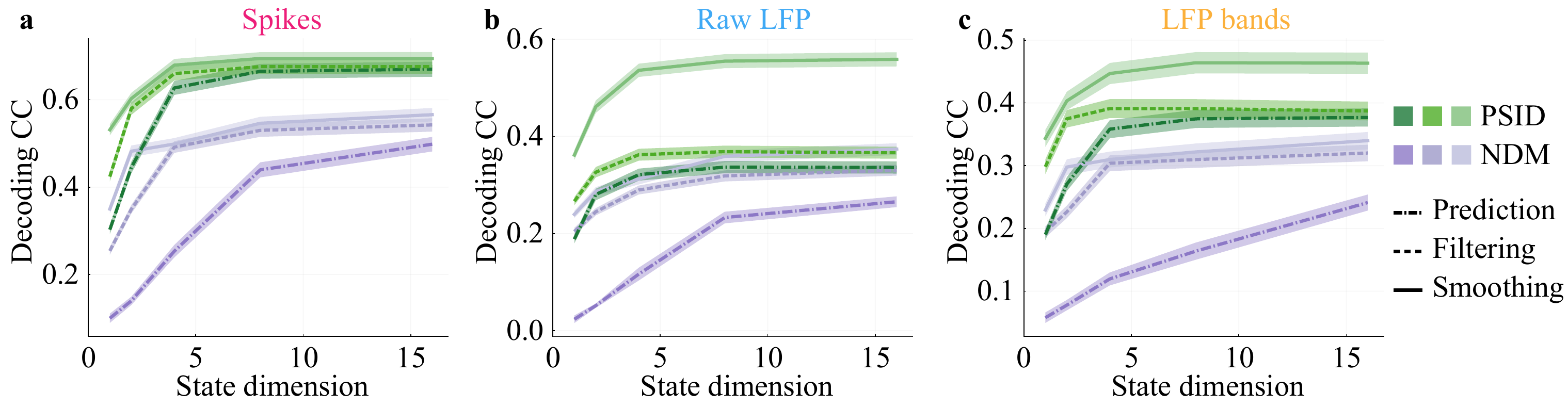} 
\caption{\textbf{(a)} Cross-validated decoding correlation coefficient (CC) achieved by PSID and NDM for prediction, filtering, and smoothing across different latent state dimensions. Lines show the average across sessions and folds ($N = 35$ session-folds), and the shaded areas show the s.e.m. The neural modality is population spiking activity. \textbf{(b)} Same as \textbf{(a)} but for raw LFP activity. \textbf{(c)} Same as \textbf{(a)} but for  LFP power band activity.}
\label{fig:psid_ndm_curves}
\end{center}
\end{figure}

As reported in Section \ref{sec:results_sabes_psid}, we found that smoothing achieved higher accuracy than filtering, which achieved higher accuracy than one-step-ahead prediction for both PSID and NDM across state dimensions (Figure \ref{fig:psid_ndm_curves}). Additionally, across state dimensions, PSID outperformed its NDM counterparts. 

\end{document}